\documentclass[journal]{IEEEtran}
\IEEEoverridecommandlockouts

\usepackage{graphics}
\usepackage{fontenc}
\usepackage{multirow}
\usepackage{multicol}
\usepackage{graphicx}
\makeatletter\@ifundefined{Gread@transgrouptrue}{}{\let\Gread@transgrouptrue\Gread@transgroupfalse}\makeatother
\usepackage{subcaption}
\usepackage{tikz}
\usetikzlibrary{intersections}
\usepackage[dvipsnames]{xcolor}
\usepackage{pgfplots}
\usepackage{amsfonts}
\usepackage{amsmath}
\usepackage{tikz-3dplot}
\usepackage{gensymb}
\usepackage{pifont}

\title{ROLLER: Unlocking 3D SLAM for Underwater Robots with a Rotating Forward Looking Sonar
}

\author{S. Archieri$^{1}$, A. F. Cinar$^{2}$, S. Pan$^{1}$, J. Scharff Willners$^{2}$, M. Grimaldi$^{1}$, I. Carlucho$^{1}$, Y. R. Petillot$^{1}$%
\thanks{$^{1}$School of Engineering and Physical Sciences, Heriot-Watt University, Edinburgh, UK}%
\thanks{$^{2}$Frontier Robotics, The National Robotarium, Edinburgh, UK}%
}

\begin{document}

\maketitle

\begin{abstract}

This paper presents ROLLER, an accurate and efficient method for 3D Simultaneous Localisation and Mapping (SLAM) using a Forward-looking Sonar (FLS). We introduce an active roll-based reconstruction strategy, akin to tomography, to recover the scatterer elevation angle from 2D FLS images. ROLLER uses controlled roll motion to generate complementary elevation-arc constraints, compensates the residual vehicle motion during each sweep, filters weakly constrained voxels using projection-angle diversity, and extracts pseudo-front-view sub-maps that can be registered for drift correction. The resulting sub-maps are incorporated into a pose graph and a TSDF map representation for online SLAM. We evaluated ROLLER's performance in simulation, inside a test tank with access to ground truth data, and in an outdoor flooded quarry. Comparisons to reference trajectories and maps obtained from an underwater motion tracking system and visual Structure From Motion (SFM) demonstrate that ROLLER efficiently corrects the Inertial Navigation System (INS) drift. Trajectory errors are at most 11 cm after alignment, and below 0.6 m in absolute terms, in our field experiments, enabling safe inspection of natural or artificial underwater structures. This demonstrates a novel approach to 3D mapping using a single FLS.

\end{abstract}


\section{INTRODUCTION}
Underwater 3D perception is an essential component of safe navigation in an unknown environment for Autonomous Underwater Vehicles (AUVs), and critical for many tasks from underwater mapping to offshore asset inspection. Most existing approaches use optical solutions with a single or multiple cameras \cite{ORBSLAM3_TRO} or based on lidar \cite{filisetti2018developments}. Although these solutions are effective, they are very dependent on water conditions and work only at short ranges, generally less than a few meters. Acoustic solutions, such as Forward Looking Sonar (FLS), on the other hand, are less dependent on water conditions and can operate at much larger ranges (tens of meters). However, their signal-to-noise ratio and spatial resolution are inferior to those of an optical-based system. Acoustic imaging is also subject to a wide variety of complex noise and multipaths, which makes automatic processing very challenging. FLS cover a fan-shaped Field of View  (FOV), typically of 120 degrees horizontally and 20 degrees vertically, enabling them to cover a very large volume of water. These sonars return 2D images that capture a projection of the volume of water observed, where the elevation angle is lost. Resolving this elevation ambiguity is very challenging and is the main reason why most FLS perception solutions have been limited to 2D \cite{bslam}.

\begin{figure}[t]
    \centering
    \includegraphics[width=1\linewidth]{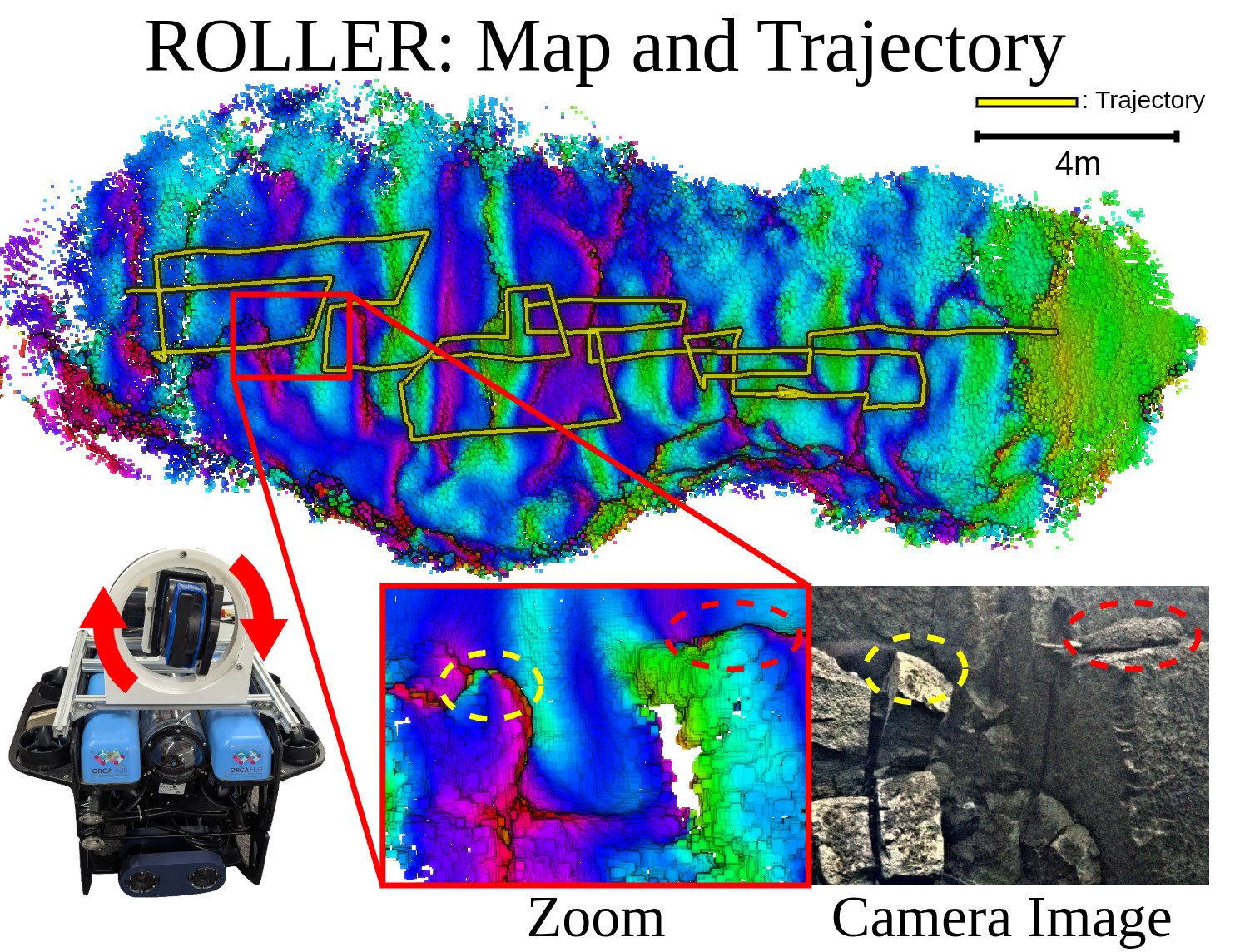}
    \caption{ROLLER uses the sonar under rotation and navigation sensors to estimate the robot's position and generate a 3D map of its environment.}
    \label{fig:example}
\end{figure}

\begin{figure*}[t]
    \centering
    \includegraphics[width=1\linewidth]{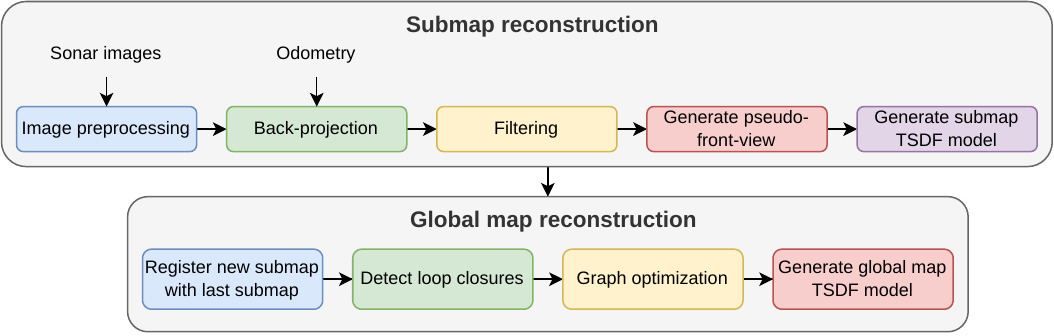}
    \caption{ROLLER algorithm overview. Sonar images acquired during the rotation are pre-processed, back-projected into a dense 3D reconstruction, and filtered. A point cloud of the observed surfaces, the pseudo-front-view, is then extracted and used to generate the sub-map TSDF, to register the sub-map to the previous one, and to detect loop closures with older sub-maps before adding them to the factor graph. Finally, the global map TSDF is generated from the sub-map TSDFs and the poses optimised by the factor graph.}
    \label{fig:roller_principle}
\end{figure*}

{In this article, we address the challenge of solving the elevation ambiguity, as well as online localisation and 3D mapping using a forward-looking sonar. We present ROLLER, a method that converts ambiguous 2D FLS roll sequences into locally consistent 3D sub-maps and then registers those sub-maps to correct navigation drift. Local sub-maps are obtained by actively rolling the sonar, so that the same volume is observed by complementary elevation arcs, and by using a motion-compensated tomographic reconstruction to estimate the observed 3D structure as shown in Fig. \ref{fig:example}. To achieve this, ROLLER relies solely on an FLS and navigation sensors such as: a Doppler Velocity Log (DVL), an Attitude and Heading Reference System (AHRS) and a pressure sensor. An overview of the method can be seen in Fig. \ref{fig:roller_principle}.}

With the vehicle stationary, the mechanical rolling of the FLS enables the acquisition of 2D FLS scans of the same scene from many orientations, each corresponding to a 3D frustum compressed along the elevation axis.
We use the INS data to project each scan into a common reference frame. We then employ a back-projection algorithm to reconstruct a 3D voxel-based likelihood map, where the intensity at a location indicates the probability of the acoustic signal originating from that 3D point. The 3D likelihood map also contains information about the diversity of projection angles, which allows  filtering of unconstrained voxels from the model.
This process enables the generation of a pseudo-front-view 3D point cloud for each sonar rotation. We refer to this process as sub-map generation.
Once the vehicle moves to a new pose, another pseudo-front view is generated. The vehicle's navigation sensors provide a prior estimate of the transform between sequential sub-map scans, which are refined using a robust and noise-resistant matching method. The resulting pose information is incorporated into a factor graph supporting both sequential and non-sequential scan matching (loop-closures), enabling simultaneous localisation and 3D mapping.

We evaluated ROLLER in both simulation and real-world experiments by comparing its results to photogrammetry data obtained from a stereo camera in outdoor settings, ground truth in simulation, and a motion tracking system in the tank experiments. Trajectory errors relative to the reference are at most $11cm$ after alignment (only a few centimetres in some cases) and below $0.6$m in absolute terms during our field experiments, demonstrating its effectiveness in reducing INS drift. Furthermore, ROLLER reconstructs a $20m\times10m$ environment with an average map error of $10cm$ compared to the photogrammetry map during our longest field experiments.

These results demonstrate ROLLER's capability for accurate SLAM, representing the best performance for 2D FLS-based underwater SLAM reported in the literature. {The key methodological contributions enabling this performance are:}
\begin{itemize}
    \item {An active roll-based elevation-constraint sweep strategy to solve the elevation ambiguity of FLS, enabling real-time 3D reconstruction and 6-DoF localization using single-FLS.}
    \item {A filtered back-projection formulation designed for a free-floating vehicle, compensating for residual motion during the sonar sweep and reconstructing local 3D likelihood volumes from 2D sonar images.}
    \item {A projection-angle diversity filter to reduce ambiguous back-projection artefacts by rejecting insufficiently constrained voxels during back-projection, improving reconstruction stability and accuracy.}
    \item {A pseudo-front-view extraction method that converts dense acoustic volumes into stable surface point clouds for registration, loop closure detection, and global alignment.}
    \item {Comprehensive validation in both simulation and real-world underwater environments.}
\end{itemize}
Our method offers a novel solution to the elevation ambiguity, leveraging well-constrained voxels to address the SLAM problem for complex scenes using a single sonar mounted on a free-floating vehicle, without requiring prior scene knowledge or a predefined flight path.

\section{RELATED WORK}
A central challenge in underwater perception with imaging sonars is the elevation ambiguity problem: Each pixel in a sonar image encodes the range ($r$) and horizontal azimuth angle ($\theta$)  to a reflective target, but lacks explicit information about elevation ($\varphi$). This means each pixel does not correspond to a unique point in 3D space but to a locus of possible points along an elevation arc, making 3D reconstruction an under-constrained non-bijective 2D-3D correspondence problem. Addressing this ambiguity is critical for building accurate 3D representations required for robust navigation, mapping, and interaction in underwater environments.

\subsection{Ignoring the Elevation Ambiguity Problem}
Early works have largely sidestepped elevation ambiguity by projecting detected acoustic pings onto a 2D horizontal plane, thus restricting mapping and localisation to planar motion ~\cite{xu2024diso, bslam, mu2024auv, pan2025russo, oliveira2024sonar, hurtos_fourrier}. Other methods have projected the 2D detected features along the 3D elevation arc to help improve the 2D localisation~\cite{bai2025sio, archieri20253dssdf}.
Although 2D approaches can be effective when the environment is relatively homogeneous along the vertical axis, they fail to represent the true spatial structure in more complex scenes. Even for planar trajectories, changes in distance to 3D objects reveal additional vertical structure, and feature appearance in sonar images varies drastically with viewing direction.
As a result, scan matching in 2D projections is fundamentally limited, often leading to large errors in environments with strong elevation variations.

\subsection{Solving the Elevation Ambiguity with Multiple Sonars}
A classical solution to the elevation ambiguity problem is the use of multiple orthogonal imaging sonars. This is done typically with one oriented horizontally and the other vertically~\cite{liu2024target, mcconnell2020fusing, sadjoli2023pcd, mcconnell2024large}, which enables direct triangulation of reflective targets in 3D space, similar to how scale ambiguity is solved in optical stereo. This approach was first demonstrated by McConnell et al. \cite{mcconnell2020fusing}. Corresponding features that are detected in both sensors can be matched, enabling explicit estimation of elevation and overcoming the fundamental limitation of single-sonar systems. Sensor fusion techniques such as factor-graph optimization~\cite{mcconnell2024large} and probabilistic ICP \cite{mcconnell2021predictive} further improve accuracy and robustness.
Recent work has also explored the fusion of FLS and Profiling Sonar (PS) for 3D reconstruction~\cite{joe2022probabilistic} and optimal scan path planning of AUVs, demonstrating that careful multi-sonar integration can further reduce vertical ambiguity and improve mapping accuracy \cite{rho2025multi}.
However, the practical deployment of orthogonal sonar configurations faces several challenges. The overlapping field of view between sensors is often limited, resulting in sparse coverage and incomplete reconstructions. Additionally, the increased size, complexity, and cost associated with multiple sonars may be prohibitive, particularly for smaller or resource-constrained platforms.
These limitations have driven significant interest in methods that can recover 3D structure using only a single moving sonar.
Such methods are either model-based or learning-based.

\subsection{Model-based Approaches}\label{section:rw:model}
Model-based approaches address the elevation ambiguity problem primarily through geometric modelling and multi-view integration. As the sonar-equipped vehicle moves, measurements from different poses are associated using precise navigation data to enable triangulation~\cite{mai20173}, factor graph~\cite{teixeira2019dense, huang2015towards} and volumetric integration~\cite{guerneve2018three, archieri20253dssdf, wang2020acoustic,tang2025multiangle}. Volumetric methods such as probabilistic occupancy fusion iteratively update a 3D map as new measurements are acquired from different viewpoints~\cite{guerneve2018three,archieri20253dssdf, westman2020volumetric, westman2019wide}. These approaches can provide accurate reconstructions when vehicle motion is well-constrained and navigation data is reliable.

A prominent family of model-based methods rely on \emph{space carving}, where each 2D forward-scan sonar image is treated as a constraint over a 3D volume and a shape is recovered by accumulating evidence across multiple views and carving away inconsistent regions~\cite{guerneve2018three, aykin20153, aykin2016three, archieri20253dssdf}.
Negahdaripour et al.~\cite{negahdaripour2017refining} further refined space-carved reconstructions by enforcing consistency between measured intensities and backscatter predicted by an image-formation model, highlighting sensitivity to speckle/noise and optimisation non-convexity.

Sub-map based probabilistic volumetric mapping has been used to improve robustness to outliers and correct navigation drift via factor-graph constraints, enabling centimetre-scale inspection reconstructions in real ship-hull experiments~\cite{teixeira2016underwater}.
Complementary occupancy mapping frameworks tailored to forward-looking sonars handle missing elevation by combining inverse sensor models with scene priors (e.g., locally flat seabeds and cast shadows) and probabilistic fusion, and have been validated on sea-trial AUV data~\cite{franchi2020probabilistic}.

However, a persistent challenge is the accumulation of drift in INS-based navigation, especially over longer missions or in complex environments where external corrections (i.e. acoustic beacon) are unavailable. Drift can lead to errors in pose estimation, which propagate through the 3D reconstruction pipeline and degrade the accuracy of the map. Moreover, model-based methods are highly sensitive to degenerate motion cases such as pure translation or pure rotation, where elevation ambiguity cannot be resolved~\cite{huang2015towards, hinduja2019degeneracy}. This requirement for well-constrained motion makes piloting and trajectory planning more challenging in practice. Performance also depends on robust data association, calibration, and the ability to distinguish true surface acoustic responses from noise or multipath.

In near-surface operation, air--water interface multipath can corrupt the direct-target return with ghost and mirror components; explicitly identifying corrupted regions and exploiting mirror cues when visible has been shown to prevent systematic 3D shape distortions in multi-view optimisation pipelines~\cite{liu2024object}.

In practice, these limitations can lead to significant degradation in the reconstructed 3D scene, particularly in large-scale or long-duration missions where navigation errors accumulate.

\subsection{Learning Based Approaches}
The last decade has seen rapid progress in learning-based approaches for 3D reconstruction and the elevation ambiguity problem in sonar imaging. These methods leverage neural networks and/or data-driven priors to extract 3D information directly from acoustic images, often overcoming limitations inherent to model-based geometric or volumetric techniques.
Early works applied supervised convolutional neural networks (CNNs) to regress depth or elevation angle from sonar images e.g., ElevateNet~\cite{debortoli2019elevatenet} and Sonar2Depth~\cite{jaber2023sonar2depth}. While capable of dense reconstruction, such methods depend on large labelled datasets, which are costly to collect underwater. Domain gaps between synthetic and real data often necessitate sim-to-real adaptation, limiting scalability and generalisation, especially in cluttered scenes. Bai et al. introduced a GAN-based approach~\cite{bai2025semi} to help reduce reliance on full supervision and show improved performance with limited ground truth datasets, but still face challenges in generalising to concave or complex scenes.
To address data scarcity, self-supervised frameworks have emerged, leveraging paired sonar images with known poses to enforce multi-view consistency~\cite{wang2022learning} often via pseudo-front-view depth regression and with geometric alignment losses across all frames. However, their effectiveness is strongly tied to the motion profile of the sonar: constrained motion profiles (i.e., z-translation, x-rotation (roll)) provide useful training signals, while other motions can induce degeneracy, similar to model-based methods.

A major leap in sonar 3D reconstruction has come from neural implicit and neural rendering methods, inspired by Neural Radiance Fields (NeRF) \cite{mildenhall2021nerf}. Unlike model-based volumetric methods that discretise 3D space into voxels, neural implicit representations parameterise 3D surfaces as continuous functions (i,e, zero-level set of neural networks or occupancy fields learned by Multilayered Perceptron). Physics-based renderers optimise the implicit surface so synthetic renderings match observed sonar images, requiring no ground truth labels, and naturally fusing arbitrary trajectories. Neural rendering frameworks, inspired by NeRF, further extend these ideas by integrating differentiable rendering pipelines, enabling optimisation of both scene geometry and sensor pose through gradient-based loss functions.

NeuSIS~\cite{qadri2022neural} represents sonar-observed surfaces as neural zero-level sets and reports improved unsupervised object-scale reconstructions over voxel-based methods, while enabling direct surface extraction from the implicit representation.

Differentiable Space Carving (DSC)~\cite{feng2024dsc} combines carving-style constraints with modern neural encodings by rendering echo probability (rather than intensity), improving reconstruction detail and reducing optimisation time from hours to minutes, but requires known poses and offline processing.

Recent works, such as Lambertian-TRF~\cite{gao2025lambertian} and Xie et al.~\cite{xie2024bathymetric} have further improved the efficiency and realism of neural rendering by modelling acoustic propagation and leveraging tensor representations.
NFFLS~\cite{huang2025nffls} improves speed and robustness through combined hash and frequency encodings, sonar-aware sampling, and structural intensity constraints, achieving better error metrics across simulated and real datasets while remaining short of real-time performance on embedded AUV hardware.
Other supervised pipelines such as MV3D~\cite{jaber2025mv3d} learn from batches of sonar images to predict multi-view depthmaps, using style-transferred synthetic training data to improve sim-to-real generalisation and obtain more complete object reconstructions than single-view predictors.

However, most neural implicit approaches are computationally intensive, typically requiring minutes to hours for reconstruction, and are suited for offline processing. Moreover, they remain sensitive to pose accuracy; uncorrected navigation drift can degrade reconstruction quality.

\subsection{Rolling the Sonar in Prior Work}

A recurring theme in single-sonar 3D reconstruction is to \emph{create non-degenerate viewing constraints} rather than relying on unconstrained vehicle motion. Changing the sonar's \emph{orientation} (e.g., through roll/tilt) is attractive because it modifies the elevation-arc geometry while keeping the sensor approximately co-located, producing complementary constraints without large translations or full target circumnavigation.

This idea is closely connected to the space-carving formulations discussed in Sec.~\ref{section:rw:model}~\cite{aykin20153,aykin2016three,negahdaripour2017refining}. Although they apply to arbitrary pose sequences, their observability benefits from viewpoint diversity, from either translation around the target or by changes in sensor orientation (including roll), since both alter the elevation-arc intersections that drive carving.

{In parallel to space-carving, probabilistic occupancy mapping with acoustic cameras has exploited controlled roll scans to build dense local volumetric reconstructions~\cite{wang20183d}, and later combined roll-derived local maps with graph optimisation to improve pose estimates and global consistency~\cite{wang2019three}.
However, much of the roll-/scan-based literature is demonstrated under controlled conditions and/or with offline optimisation. For example, Wang et al.~\cite{wang2020acoustic} demonstrate dense mapping with a rolling sonar in a laboratory setting using a rigid, stationary base, which simplifies motion compensation and registration but does not directly address free-floating vehicle effects (e.g., residual motion during station-keeping) or drift accumulation across submaps.
More recently, Radon/CT-inspired back-projection techniques~\cite{park20233d} provide an efficient, training-free route to reconstruction from roll sequences, but only focus on single reconstruction from a fixed rotative base.}

\subsection{Rolling the Sonar (Our Approach)}

ROLLER adopts rolling as an \emph{active constraint-generation} for online SLAM: during each station-keeping interval, we perform a full roll sweep to acquire multiple frusta of the same scene from complementary orientations, which forces elevation arcs to intersect and yields a well-constrained 3D likelihood volume. This design reduces dependence on pilot-selected trajectories and makes reconstruction quality mainly a function of submap overlap rather than global path shape.

Unlike roll-based mapping that assumes a rigid base or negligible motion, ROLLER is built for a DVL-equipped, free-floating ROV: residual motion during the sweep is compensated using navigation priors, and drift across submaps is corrected by robust submap registration and graph optimisation.

We further exploit the known roll geometry to filter voxels that remain weakly constrained (e.g., supported by too few arc intersections), producing pseudo-front-view sub-maps that are more stable for registration than raw volumetric likelihoods.

\section{METHOD}

{The objective of ROLLER is to recover locally consistent 3D sub-maps from ambiguous 2D FLS images, then register those sub-maps to correct the drift of the INS and build a globally consistent map. The method therefore has two coupled estimation stages, as shown in Fig. \ref{fig:roller_principle}. First, a roll sweep actively generates complementary elevation-arc constraints and a motion-compensated filtered back-projection reconstructs a dense local likelihood volume. This volume is filtered using projection-angle diversity and converted into a pseudo-front-view surface representation. Second, these sub-map representations are registered, loop closures are detected, and the resulting constraints are optimised in a pose graph before updating the global TSDF map.}

\subsection{{Active Elevation-Constraint Generation}}\label{section:platform}

\begin{figure}[t]
    \centering
    \begin{subfigure}{0.46\columnwidth}
        \centering
        \includegraphics[width=\linewidth]{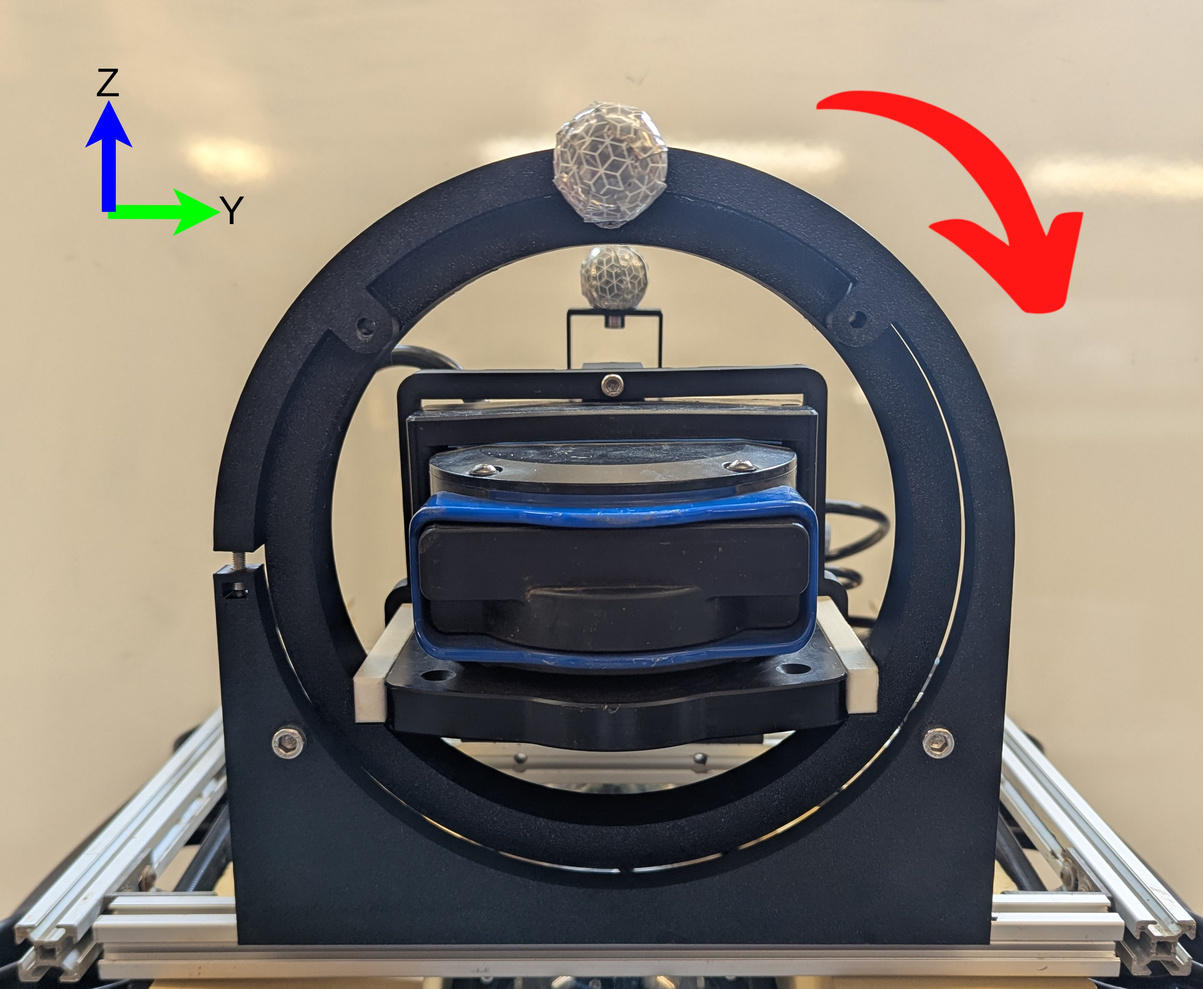}
        \caption{Front view}
    \end{subfigure}
    \begin{subfigure}{0.52\columnwidth}
        \centering
        \includegraphics[width=\linewidth]{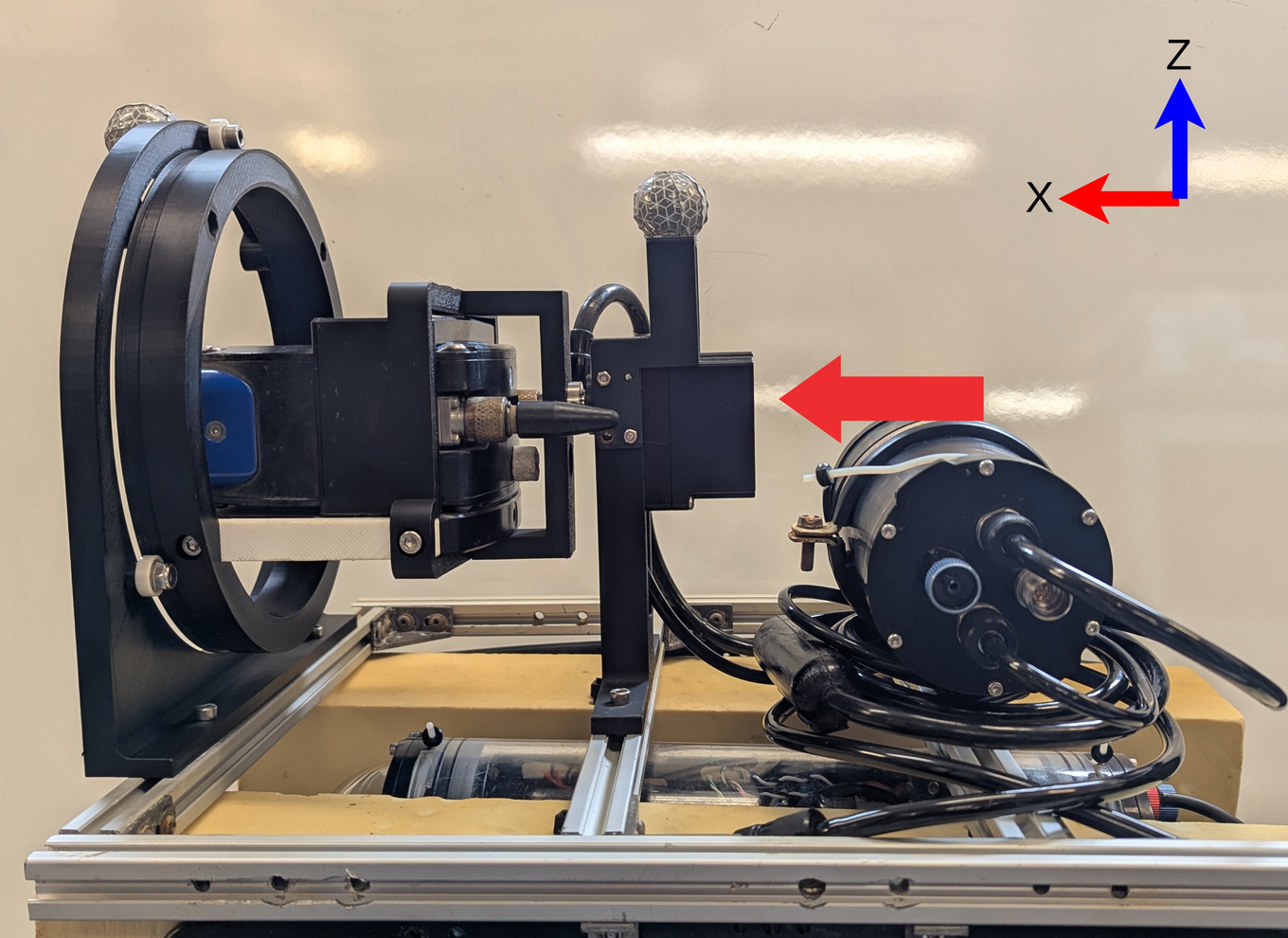}
        \caption{Side view}
    \end{subfigure}
    \caption{Sonar mounted on its rolling rig. The rotation axis is indicated by the red arrow, and the orientation of $\mathcal{F}_{se}$ and $\mathcal{F}_{so}$ are indicated by the coordinate system.}
    \label{fig:roller_rig}
\end{figure}

\begin{figure}[t]
    \centering
    \begin{subfigure}{0.49\columnwidth}
        \centering
        \includegraphics[width=\linewidth]{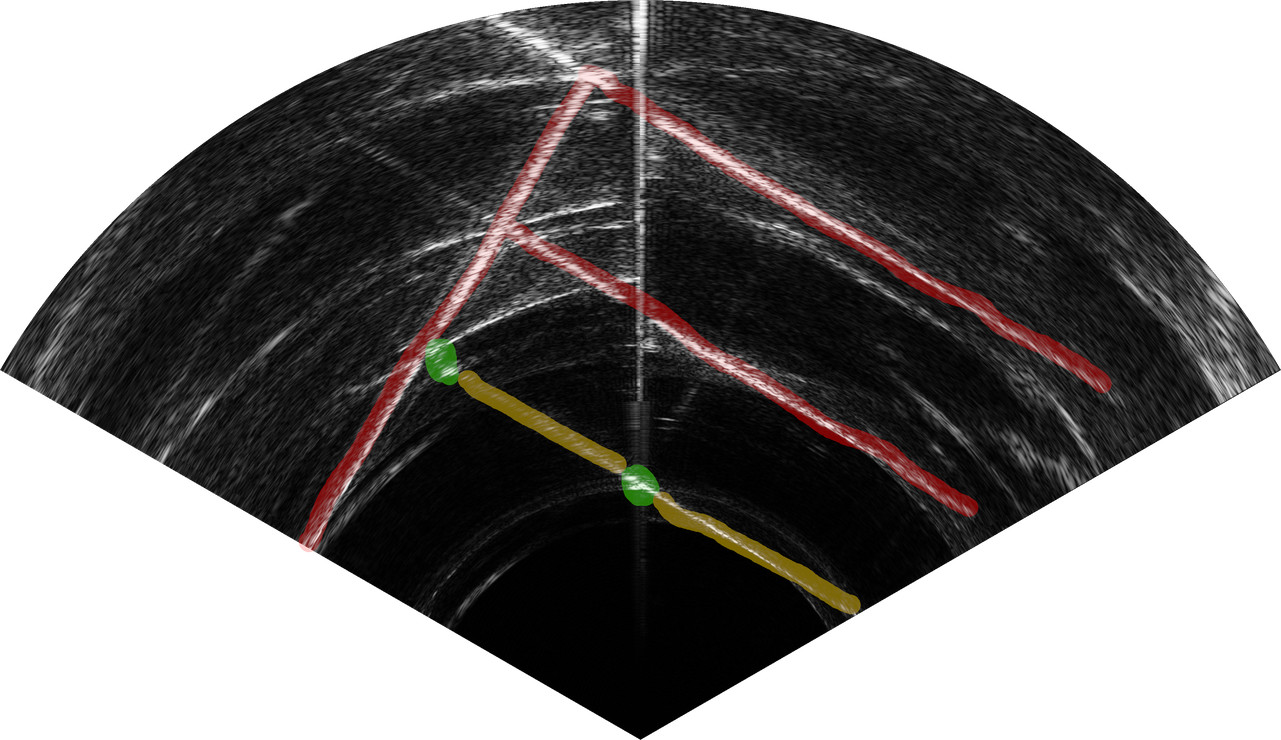}
        \caption{Roll angle of 0°}
    \end{subfigure}
    \begin{subfigure}{0.49\columnwidth}
        \centering
        \includegraphics[width=\linewidth]{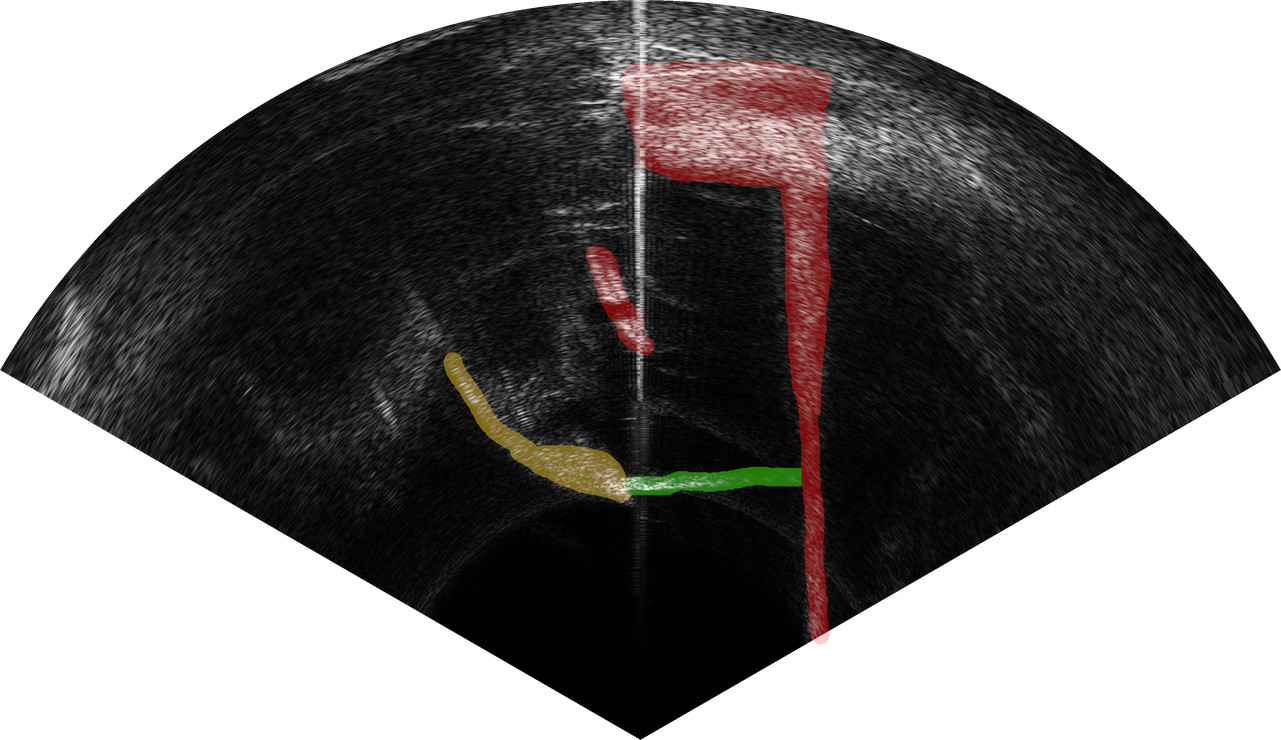}
        \caption{Roll angle of 90°}
    \end{subfigure}
    \caption{Sonar images of a corner of our test tank at roll angles of 0° and 90°. The tank structure is highlighted in \textbf{blue}, the artificial beach in \textbf{yellow}, and its supporting pillars in \textbf{green}. A 3D model and camera images of the tank are shown in Figs.~\ref{fig:eval:single_sub_rec} and \ref{fig:eval:env:tank}.}
    \label{fig:0deg_90deg}
\end{figure}

{The sonar is mounted on a rig that can rotate 180 degrees along the roll axis using a servomotor inside a waterproof case, as shown in Fig. \ref{fig:roller_rig}. In ROLLER, this roll motion is used as an active sensing strategy: each roll angle changes the orientation of the elevation arcs associated with the 2D sonar image, so a complete sweep creates complementary constraints on the same local volume. Fig. \ref{fig:0deg_90deg} shows an example of sonar images captured at different roll angles. We use the sonar images acquired during rotation to reconstruct the scene using a back-projection algorithm similar to the one described in \cite{park20233d}. We consider this reconstruction as a sub-map. During the sonar rotation, the robot is holding its position and therefore only moves between two sub-map captures.}

\subsection{Notations}
We first outline the notation used in this section. The INS frame, denoted $\mathcal{F}_{i}$, corresponds to the raw pose provided by the INS and therefore accumulates drift over time, whereas $\mathcal{F}_w$ represents the robot pose in the world frame after correction by our algorithm. Both are expressed in  NED coordinates. We also define the mobile servomotor frame $\mathcal{F}_{se}$ and sonar frame $\mathcal{F}_{so}$, with the x-axis facing forward, the y-axis to the left, and the z-axis pointing up, as can be seen on Fig. \ref{fig:roller_rig}. The pose of the sonar image $i$ in $\mathcal{F}_{i}$ is denoted as $^{i}\mathbf{T}_{so}(i)$, such that:
\begin{equation}
    ^{i}\mathbf{T}_{so}(i) = \, ^{i}\mathbf{T}_{se}(i) \, ^{se}\mathbf{T}_{so}(i).
\end{equation}
Where $^{i}\mathbf{T}_{se}(i)$ is obtained from the INS, $^{se}\mathbf{T}_{so}(i)$ is the transform between the sonar frame and the servo frame, and is defined as:
\begin{equation}
    ^{se}\mathbf{T}_{so}(i) =
    \begin{bmatrix}
        \mathbf{R}_x(\alpha(i)) & t\\
        \mathbf{0}_{1 \times 3} & 1
    \end{bmatrix}.
\end{equation}
\noindent Where $\mathbf{R}$ is the rotation matrix, $\alpha(i)$ represents the current angle of rotation of the sonar gathered by an encoder on our servomotor, and $t$ is the static translation between sonar and servo frames.
Each generated sub-map $p$ is characterised by its pose in the INS frame $\mathcal{F}_{i}$ and in the corrected world frame $\mathcal{F}_w$, it is written as $^{i}\mathbf{P}(p)$ and $^w\mathbf{P}_n(p)$. Note that each pose $^w\mathbf{P}_n(p)$ of a specific sub-map in $\mathcal{F}_w$ is kept after each graph optimisation and represents the pose of the sub-map after optimisation number $n$. In practice, we optimise the graph after the acquisition of a new sub-map and therefore $n$ corresponds to the total number of sub-maps.

\begin{figure}[b]
    \centering
    \tdplotsetmaincoords{60}{120}
\begin{tikzpicture}[tdplot_main_coords]
\tikzstyle{every node}=[font=\small]

\draw[-,color=red,dashdotted] (0,0,0) -- (6,0,0) node[left] {Axis of rotation};

\draw[-] (0,0,0) -- (4.7,1.71,0) node[right] {Image plane at $\alpha=0^{\circ}$};
\draw[-] (0,0,0) -- (4.7,-1.71,0) node[] {};
\tdplotdrawarc[] {(0,0,0)} {5} {-20} {20} {} {};

\fill[green] (3.86,1.035,0) circle (0.05);

\draw[-,color=blue] (0,0,0) -- (4.7,0,1.71) node[] {};
\draw[-,color=blue] (0,0,0) -- (4.7,0,-1.71) node[right] {Image plane at $\alpha=90^{\circ}$};

\tdplotsetrotatedcoords{0}{-15}{0}
\tdplotdrawarc[tdplot_rotated_coords,color=ForestGreen,dashed] {(0,0,0)} {4} {-20} {20} {below} {$L_{\alpha=90^{\circ}}$};

\tdplotsetrotatedcoords{90}{90}{270}
\tdplotdrawarc[tdplot_rotated_coords,color=blue] {(0,0,0)} {5} {-20} {20} {} {};

\fill[tdplot_rotated_coords,color=green] (3.86,-1.035,0) circle (0.05);

\tdplotsetrotatedcoords{105}{90}{270}
\tdplotdrawarc[tdplot_rotated_coords,color=ForestGreen,dashed] {(0,0,0)} {4} {-20} {20} {right} {$L_{\alpha=0^{\circ}}$};

\tdplotsetrotatedcoords{0}{90}{0}
\tdplotdrawarc[tdplot_rotated_coords,->] {(0,0,5)} {0.5} {90} {180} {right} {$\alpha$};
\fill[tdplot_rotated_coords,color=YellowOrange] (-1,1,3.73) circle (0.05);

\end{tikzpicture}
    \caption{The sonar images are back-projected along the elevation arc $L_\alpha$ where $\alpha$ is the angle of rotation of the sonar. In this figure, the vertical and horizontal FOV are equal.}
    \label{fig:bp}
\end{figure}
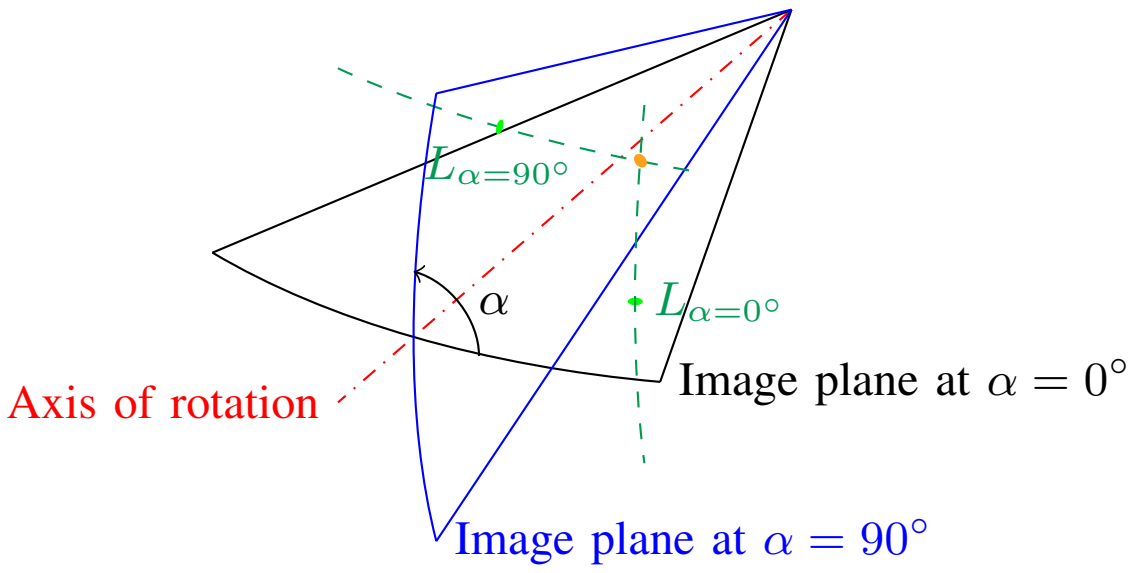

\subsection{{Local 3D Sub-map Reconstruction}}
\subsubsection{{Motion-Compensated Back-Projection}}\label{section:bp}
As described in \cite{park20233d}, the sonar image acquisition is analogous to a Radon transform. The Radon transform $R_f$, is a function defined on the space of straight lines by the line integral of the function $f$ along each such line $L$ as:
\begin{equation}
    R_f(L)=\int_Lf(\mathbf{x})d\mathbf{x}.
\end{equation}
 In the specific case of sonar, the line $L$ is characterised by the elevation arc of the point at azimuth $\theta$ and range $r$. We define the intensity value of a sonar image $I(\theta, r)$ as the Radon transform of the 3D scene $s(\mathbf{x})\in\mathbb{R}^3$ from the sonar pose:
\begin{equation}
    I(\theta, r)=R_{s}(L)= \int_Ls(\mathbf{x})d\mathbf{x}.
\end{equation}
The function $s$ is therefore the function we want to estimate. It is possible to estimate $s$ by using a back-projection transform, which is the inverse transform of the Radon transform:
\begin{equation}
    \label{eq:bp}
    \hat{s}(\theta, \varphi, r) = \int_0^\pi R_{s}(L_\alpha)d\alpha.
\end{equation}
\noindent Where $L_\alpha$ is the elevation arc of the point defined by $\theta$, $r$ and the elevation $\varphi$ under a sonar roll angle $\alpha$ as shown in Fig. \ref{fig:bp}.

In practice, the robot is not perfectly still, so it is impractical to use Eq. \ref{eq:bp}. Instead, each sonar image $I_i$ contained in a sub-map is uniformly back-projected independently along the elevation arc into a voxel grid as:
\begin{equation}
    \label{eq:bpframe}
    V_i^{so}(\theta, \varphi, r) = I_i(\theta, r).
\end{equation}

\begin{figure}[]
    \centering
    \includegraphics[width=\linewidth]{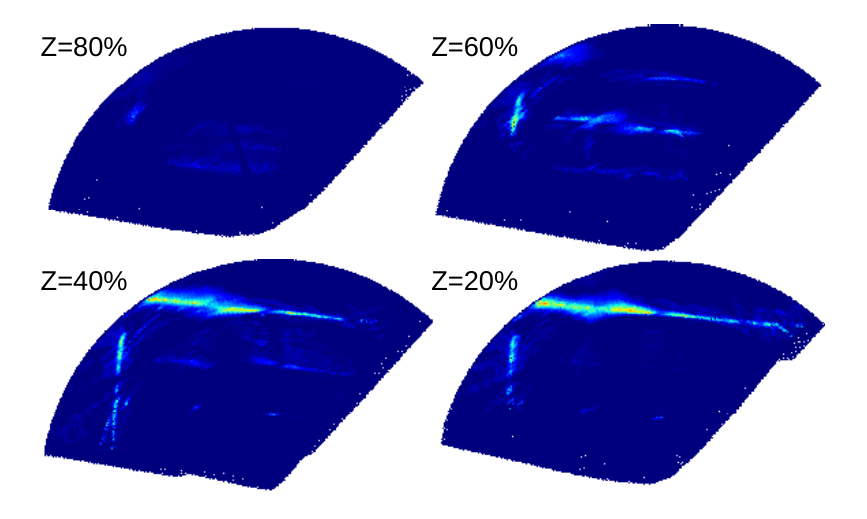}
    \caption{Slices of a dense back-projection reconstruction of the test tank (see Figs.~\ref{fig:0deg_90deg}, \ref{fig:eval:env:tank} and \ref{fig:eval:single_sub_rec}) at different heights, from the tank bottom (Z=0\%) to the water surface (Z=100\%). The filters of Sec.~\ref{section:image_pro} and \ref{section:volume_filtering} are enabled.}
    \label{fig:slices}
\end{figure}

With $V_i^{so}(\theta, \varphi, r)$ being the intensity of a voxel in $\mathcal{F}_{so}$, defined inside the sonar field of view for the image $i$. Each voxel grid $V_i^{so}$ is then transformed to $\mathcal{F}_{i}$ using the INS estimation $^{i}\mathbf{T}_{so}(i)$ of the sonar image $i$. Finally, an estimate of the 3D sub-map scene $\hat{s}(\mathbf{x})$ in $\mathcal{F}_{i}$ is generated by averaging the transformed voxel grids of each sonar image $i$ acquired during the sonar rotation:
\begin{gather}
    \mathbf{x}^{so}_i(\mathbf{x})={^{i}\mathbf{T}_{so}(i)}^{-1}\mathbf{x}, \\
    \theta_{i}(\mathbf{x})=atan2(\mathbf{x}^{so}_i(\mathbf{x})_1, \mathbf{x}^{so}_i(\mathbf{x})_0), \\
    \varphi_{i}(\mathbf{x})=atan2(\mathbf{x}^{so}_i(\mathbf{x})_0, \mathbf{x}^{so}_i(\mathbf{x})_2), \\
    r_{i}(\mathbf{x})=\sqrt{{\mathbf{x}^{so}_i(\mathbf{x})_0}^2+{\mathbf{x}^{so}_i(\mathbf{x})_1}^2+{\mathbf{x}^{so}_i(\mathbf{x})_2}^2}, \\
    \hat{s}(\mathbf{x}) = \frac{1}{card(\mathcal{S}_{\mathbf{x}})} \sum_{i\in{\mathcal{S}_\mathbf{x}}} V_i^{so}(\theta_{i}(\mathbf{x}),\varphi_{i}(\mathbf{x}),r_{i}(\mathbf{x})).
\end{gather}
Where $\mathcal{S}_{\mathbf{x}}$ is the set of sonar images that contains the 3D points $\mathbf{x}$ in its FOV with $card(\mathcal{S}_{\mathbf{x}})$ denoting its cardinality. $\mathbf{x}$ and $\mathbf{x}^{so}_i(\mathbf{x})$ are homogeneous representations of a 3D point in $\mathcal{F}_{i}$ and $\mathcal{F}_{so}$ respectively; with $\mathbf{x}_j$ being the $j$th component of $\mathbf{x}$. $\hat{s}(\mathbf{x})$ describes the dense back-projected volume representing our sub-map. Fig. \ref{fig:slices} shows an example of such reconstruction.

The pose of the sub-map $p$ is defined by the pose of the first image $i^*$ contained in the sub-map as $^{i}\mathbf{P}(p) = {^{i}\mathbf{T}_{so}(i^*)}$. The raw INS poses are used during back-projection. They are estimated combining an AHRS and a DVL, whose error is proportional to the robot's speed. As the robot is station keeping during the sonar rotation, we assume that the INS drift (not to be confused with the vehicle motion) is negligible during the short rotation window. We verify this assumption in Section \ref{section:eval:odom} using a motion tracking system.

\subsubsection{Image pre-processing}\label{section:image_pro}
Two types of image pre-processing are performed. First, artefacts caused by beam side lobes and taper are filtered so that the sonar images represent the scene more accurately. Second, a high-pass filter \cite{riederer1978noise} is used to improve the results of the back projection algorithm.

\begin{figure}[]
    \centering
    \begin{subfigure}{0.3\columnwidth}
        \includegraphics[width=\textwidth]{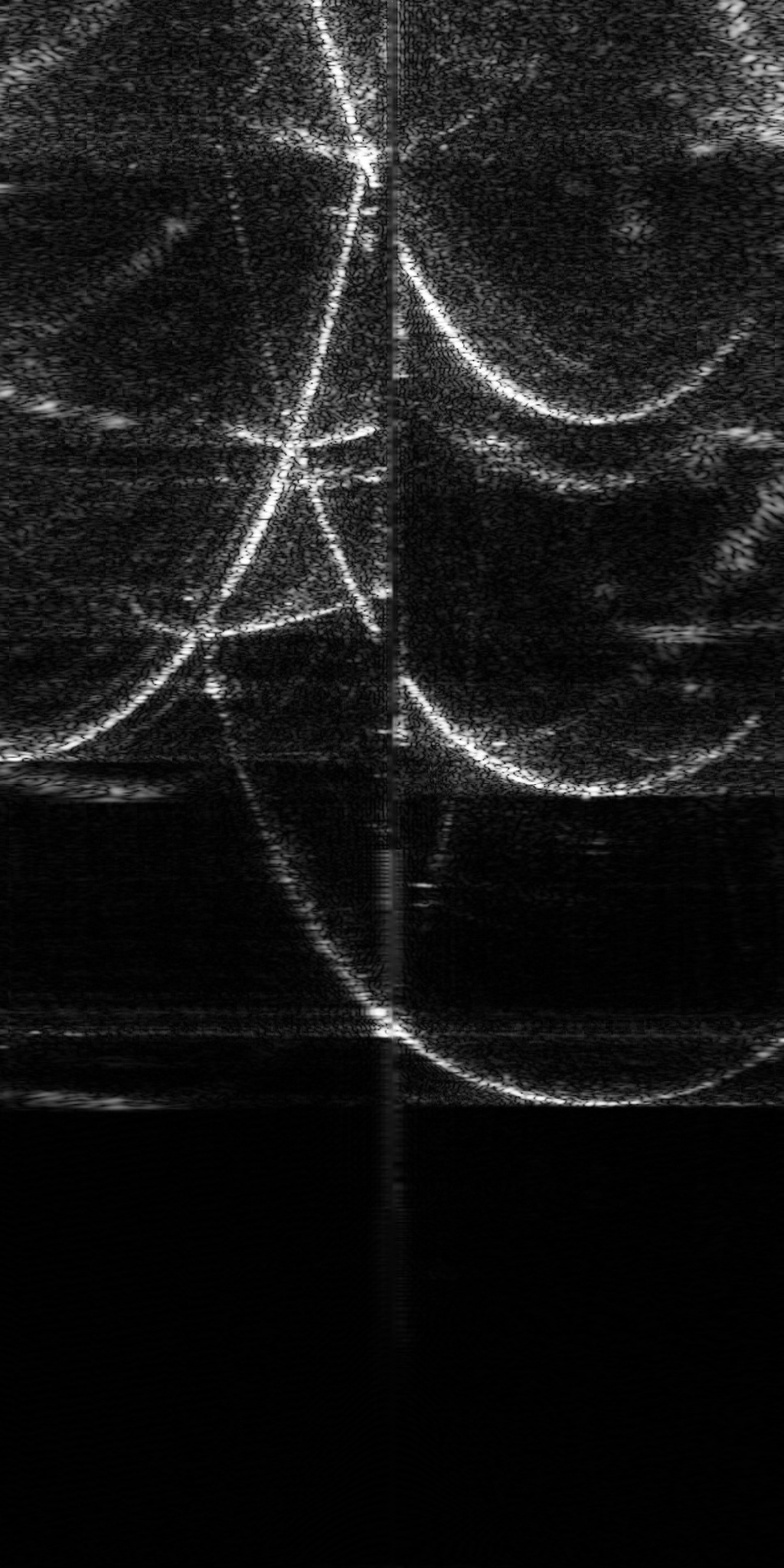}
        \caption{}
        \label{fig:ifilter_orig}
    \end{subfigure}
    \begin{subfigure}{0.3\columnwidth}
        \includegraphics[width=\textwidth]{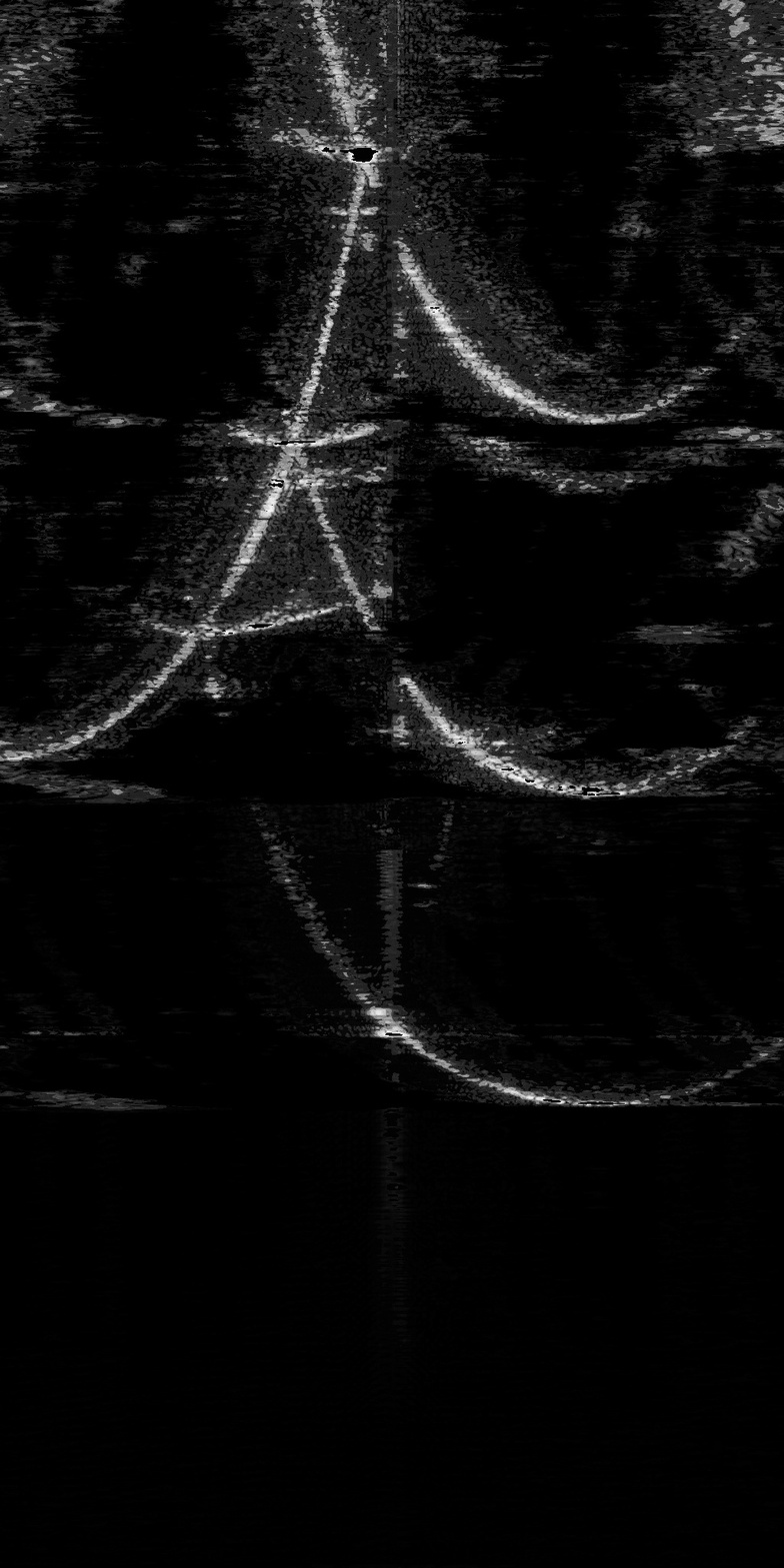}
        \caption{}
        \label{fig:ifilter_bp}
    \end{subfigure}
    \begin{subfigure}{0.3\columnwidth}
        \includegraphics[width=\textwidth]{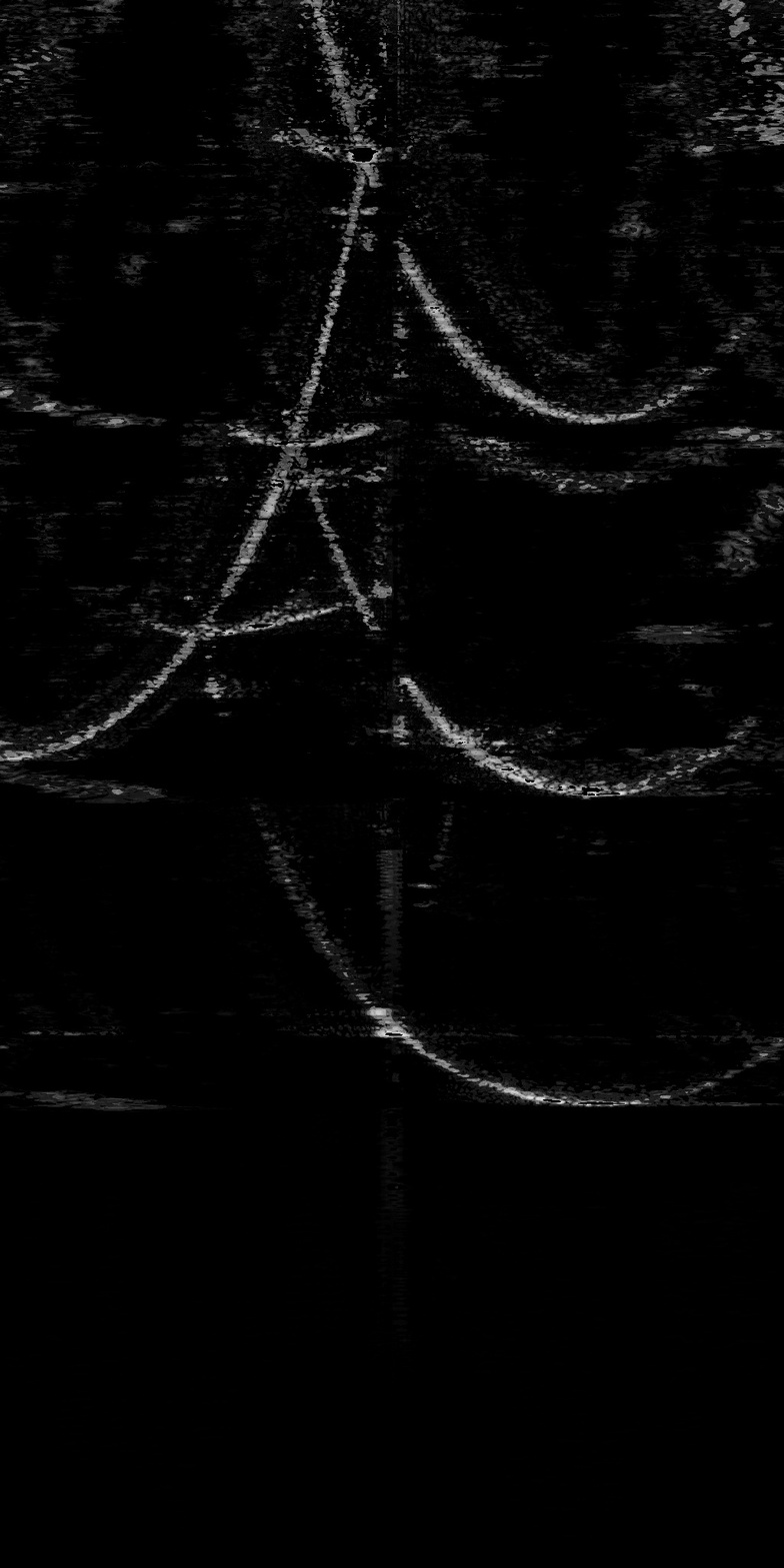}
        \caption{}
        \label{fig:ifilter_ramp}
    \end{subfigure}
    \caption{Image pre-processing on polar sonar images (one column per beam): (a) input image, (b) after beam pattern deconvolution, and (c) after beam pattern deconvolution and ramp frequency filtering.}
    \label{fig:ifilter}
\end{figure}

The first pre-processing aims to reduce the “ghosting” effect seen in Fig. \ref{fig:ifilter}(a). To mitigate these effects, we model the sonar image in the same way as in \cite{teixeira2018multibeam}. In this model, the sonar image $y(\theta,r)$ in polar coordinates is the output of a linear, range invariant system $h(\theta,r)$ under the effect of additive noise $\epsilon$:
\begin{equation}
    y(\theta, r)=h(\theta, r)*x(\theta, r)+\epsilon.
\end{equation}
Where $x(\theta,r)$ is the original sonar image without the beam pattern artefacts and $*$ is the convolution operator. Because the system is range invariant, the beam pattern is the same for each range bin $h(\theta,r)=h(\theta)$.
Using this model, we can employ the Wiener deconvolution to estimate the original sonar image.
\begin{gather}
    \hat{x}(\theta,r)=g(\theta,r)*y(\theta,r), \\
    G(\omega_\theta)=\frac{H^*(\omega_\theta)}{|H(\omega_\theta)|^2 + SNR(\omega_\theta)^{-1}}.
\end{gather}

With $H(\omega_\theta)$ being the Fourier transform of $h(\theta)$ and $SNR(\omega_\theta)$ the signal to noise ratio.
Using this method can result in a blurred image, so a bitwise $and$ operation between the original image and the deconvolved one is performed. This operation reduces the beam pattern artefacts and maintains a sharp image as can be seen in Fig. \ref{fig:ifilter}(b).

\begin{figure}
    \centering
    \includegraphics[width=1\linewidth]{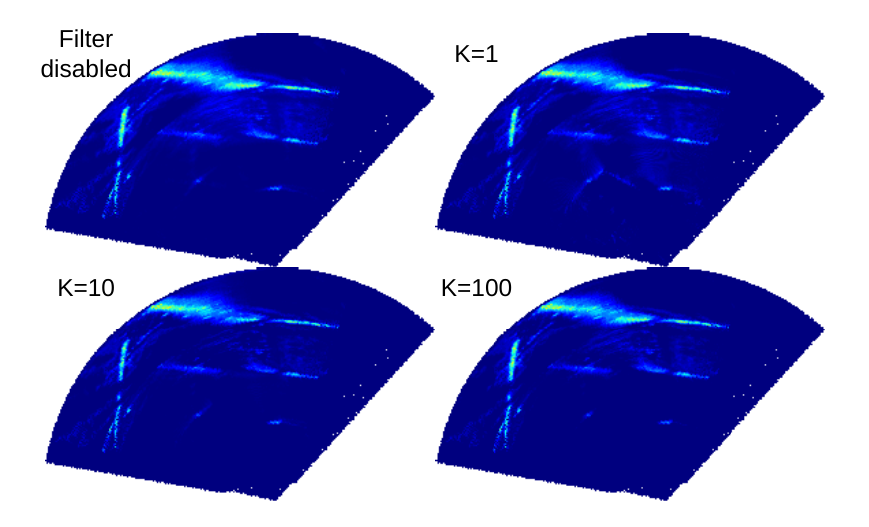}
    \caption{Influence of the ramp filter parameter $K$ on the reconstruction. Each image shows the same 2D slice extracted from the reconstructed 3D volume for different values of $K$, as well as with the filter disabled. The observed environment is the same as in Fig. \ref{fig:slices}.}
    \label{fig:ifilter_k}
\end{figure}

Furthermore, back-projection algorithms have a tendency to produce glowing or blurred results, to limit this effect, the sonar images are filtered using a ramp filter as defined in Eq. \ref{eq:ramp_filter}. The filter is applied in the frequency domain. This process is known as filtered back-projection \cite{riederer1978noise} and produces a sharper result than conventional back-projection, assuming a sufficiently large number of images. The filter is defined as:
\begin{gather}
    \label{eq:ramp_filter}     K(\omega_\theta,\omega_r)=min(1, K\frac{\sqrt{\omega_\theta^2+\omega_r^2}}{\omega_{max}}), \\
    Z(\omega_\theta,\omega_r)=X(\omega_\theta,\omega_r)K(\omega_\theta, \omega_r).
\end{gather}
Where $X(\omega_\theta, \omega_r)$ and $Z(\omega_\theta, \omega_r)$ are respectively the Fourier transform of $\hat{x}(\theta, r)$ and $z(\theta, r)$. $\hat{x}(\theta, r)$ is the ramp filter input obtained from the beam pattern effect filter output seen previously, and $z(\theta, r)$ is the output image that feeds the back-projection algorithm, an example can be seen in Fig \ref{fig:ifilter}(c). Finally, $\omega_{max}$ and $K$ are respectively the norm of the maximum frequencies of $x(\theta,r)$ and a tunable parameter to adjust the filter strength. Low values of $K$ attenuate high frequencies, leading to smoother reconstruction. As $K$ increases, the attenuation is reduced, and more high-frequency content is preserved. Fig. \ref{fig:ifilter_k}  illustrates the effect of $K$ on the reconstruction quality. For our sonar, we empirically chose K=100 as it produces the sharpest results.

\subsubsection{{Projection-Angle Consistency Filtering}} \label{section:volume_filtering}
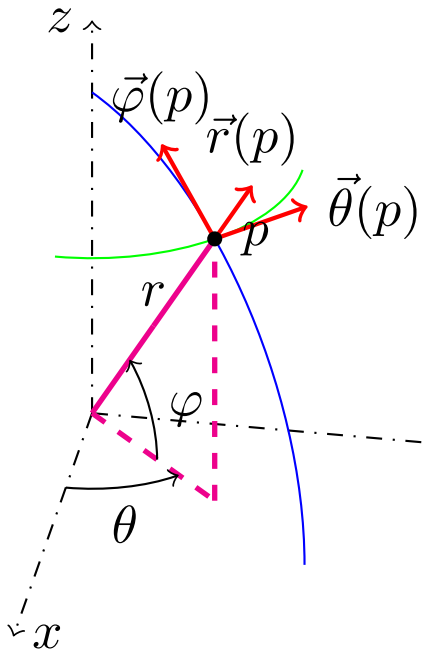
\begin{figure}[b]
    \centering
    \tdplotsetmaincoords{60}{100}
\begin{tikzpicture}[tdplot_main_coords]
\draw[->,dashdotted] (0,0,0) -- (3,0,0) node[right] {$x$};
\draw[->,dashdotted] (0,0,0) -- (0,3,0) node[below] {$y$};
\draw[->,dashdotted] (0,0,0) -- (0,0,3) node[left] {$z$};
\draw[line width=1, color=magenta] (0,0,0) -- (0.5,0.5,1) node[above,black] {$r$};
\draw[line width=1, color=magenta] (0.5,0.5,1) -- (1,1,2);
\draw[line width=1,color=magenta,dashed] (1,1,0) -- (1,1,2);
\draw[line width=1,color=magenta,dashed] (0,0,0) -- (1,1,0);
\tdplotdrawarc[->] {(0,0,0)} {1} {0} {45} {below} {$\theta$};
\tdplotdrawarc[green] {(0,0,2)} {1.414} {0} {90} {} {};
\tdplotsetrotatedcoords{135}{90}{180}
\tdplotdrawarc[tdplot_rotated_coords,->] {(0,0,0)} {0.75} {90} {35.26} {right} {$\varphi$};
\tdplotdrawarc[tdplot_rotated_coords, blue] {(0,0,0)} {2.45} {0} {90} {} {};
\tdplotsetrotatedcoords{135}{90}{125.265}
\coordinate (Shift) at (1,1,2);
\tdplotsetrotatedcoordsorigin{(Shift)}
\draw[thick, color=red, tdplot_rotated_coords, ->] (0,0,0) -- (0.75,0,0) node[above,black] {$\vec{\varphi}(p)$};
\draw[thick, color=red, tdplot_rotated_coords, ->] (0,0,0) -- (0,0.75,0) node[above,black] {$\vec{r}(p)$};
\draw[thick, color=red, tdplot_rotated_coords, ->] (0,0,0) -- (0,0,0.75) node[right,black] {$\vec{\theta}(p)$};
\node[fill, circle,inner sep=1, label={right:$p$}] at (1,1,2) {};
\end{tikzpicture}
    \caption{Graphical representation of the local orthogonal unit vectors of the point $p$.}
    \label{fig:spherical_uvec}
\end{figure}

The field of view observed during a sonar rotation is cone-shaped. As the horizontal field of view of an FLS is much larger than the vertical field of view, the voxels located towards the edges of the cone have been observed by fewer sonar images than voxels located at the center of the cone. Therefore some of these off-center voxels might not be sufficiently constrained during the back-projection and could provide erroneous information. As shown in Eq. \ref{eq:bpframe} sonar images are back-projected along the elevation arc, we therefore propose a filter based on the diversity of the projection angle for each voxel in $\mathcal{F}_{i}$. For a point $p_s$ in $\mathcal{F}_{so}$ of the sonar image $i$, the projection vector is denoted as $\vec{\rho}_i(p_s)$:
\begin{equation}
    \vec{\rho}_i(p_s) = {^{i}}\mathbf{R}_{so}(i) \times \vec{\varphi}(p_s),
\end{equation}
Where ${^{i}}\mathbf{R}_{so}$ is the rotation part of $^{{i}}\mathbf{T}_{so}$ and $\vec{\varphi}(p_s)$ and $\vec{\theta}(p_s)$ are the local orthogonal unit vectors of the point $p_s$ in the directions of increasing $\varphi$, and $\theta$ as can be seen in Fig. \ref{fig:spherical_uvec}.

Then the horizon vector in $\mathcal{F}_{i}$ of the point $p_s$ is used as reference to compute the projection angle. The horizon vector is denoted as:
\begin{equation}
    \vec{\sigma}_i(p_s) = \vec{\theta}({^{i}}\mathbf{R}_{so}(i) \times p_s),
\end{equation}
Finally the projection angle of the point $p_s$ from the sonar image $i$ can be computed as follows using the projection vector $\vec{\rho}_i(p_s)$ and the horizon vector $\vec{\sigma}_i(p_s)$.
\begin{equation}
    \gamma_i(p_s) = \arccos(
    \hat{\rho}_i(p_s)\cdot\hat{\sigma}_i(p_s)).
\end{equation}
As the ROV is almost stationary when the sub-map is captured, these projection angles are measured in the same plane and are therefore comparable between frames of the same sub-map.

The same operation is repeated for every sonar image in the sub-map, and we keep the minimum and maximum projection angles for each voxel in $\mathcal{F}_{i}$. A voxel is considered valid if the difference between the maximum and minimum projection angle is greater than the vertical sonar field of view. Otherwise, the voxel is considered insufficiently constrained during back-projection and its value is discarded.

\subsubsection{{Pseudo-Front-View Extraction}}

As a dense 3D reconstruction is not convenient for registration, we generate a pseudo-front-view of the observed volume. It consists of a point cloud representing the first significant return in the back-projection output for a specific azimuth and elevation angle. This avoids extracting occluded surfaces.

To do so, rays are traced between the origin of the sensor going in every directions contained within the cone representing the field of view of the sub-map. For each ray $j$, the mean and standard deviation, $\mu_j$ and $\sigma_j$ are calculated using the intensity of all voxels crossed by the ray. Voxels with values smaller than or equal to $0$ are not considered. Let $u_{j,k}$ be the sequence giving the intensity of the voxel number $k$ along the ray $j$. For each ray, we detect the first significant return as the first voxel $k^*$ that satisfies the following inequalities:
\par\noindent
\begin{minipage}{.5\linewidth}
\begin{equation}
    \label{eq:pfv:1}
    u_{j,k^*} \geq u_{j,k^*+1},
\end{equation}
\end{minipage}%
\begin{minipage}{.5\linewidth}
\begin{equation}
    \label{eq:pfv:2}
    u_{j,k^*} > u_{j,k^*-1},
\end{equation}
\end{minipage}\par\noindent
\begin{minipage}{.5\linewidth}
\begin{equation}
    \label{eq:pfv:3}
    u_{j,k^*} > \mu_j + \sigma_j,
\end{equation}
\end{minipage}%
\begin{minipage}{.5\linewidth}
\begin{equation}
    \label{eq:pfv:4}
    u_{j,k^*} > \lambda I_{max}.
\end{equation}
\end{minipage}\par\medskip
\noindent $I_{max}$ is the maximum voxel intensity within the back-projected sub-map, and $\lambda$ is a tunable parameter between 0 and 1. In practice, $\lambda$ is set to a small value ($\approx0.05$), as equation \ref{eq:pfv:4} is used only to filter background noise, not to segment the scene.
Inequalities in equations \ref{eq:pfv:1} and \ref{eq:pfv:2} enforce that $k^*$ is a local maximum along the ray, while inequality in equation \ref{eq:pfv:3} eliminates fluctuations that lie within the ray’s noise band. Importantly, the thresholding in equation \ref{eq:pfv:3} is applied on a per-ray basis rather than using a global sub-map threshold. This ensures that surfaces with inherently low sonar reflectivity (e.g., due to material properties or grazing incidence angles) can still be detected, even if their intensities are much lower than the global maximum of the sub-map.

\begin{figure}[t]
    \centering
    \setlength{\tabcolsep}{2pt}
    \begin{tabular}{ c c c }
        \rotatebox{90}{\parbox{2.0cm}{\centering\footnotesize (a) PFV}} &
        \includegraphics[height=2.0cm,width=.5\linewidth,keepaspectratio]{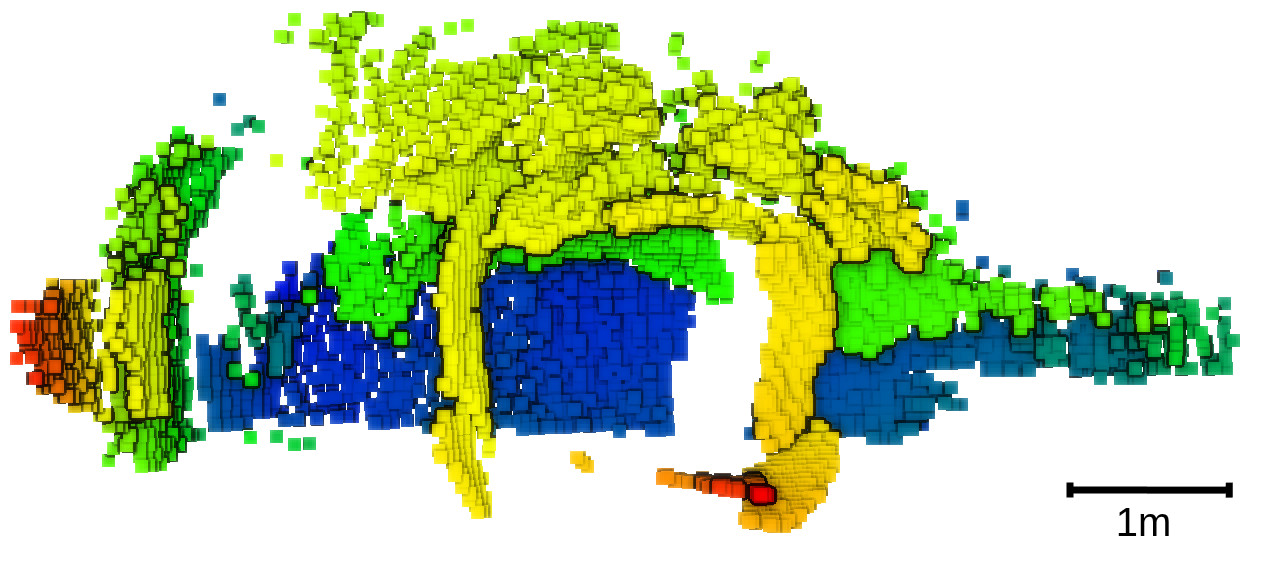} &
        \includegraphics[height=2.0cm,width=.5\linewidth,keepaspectratio]{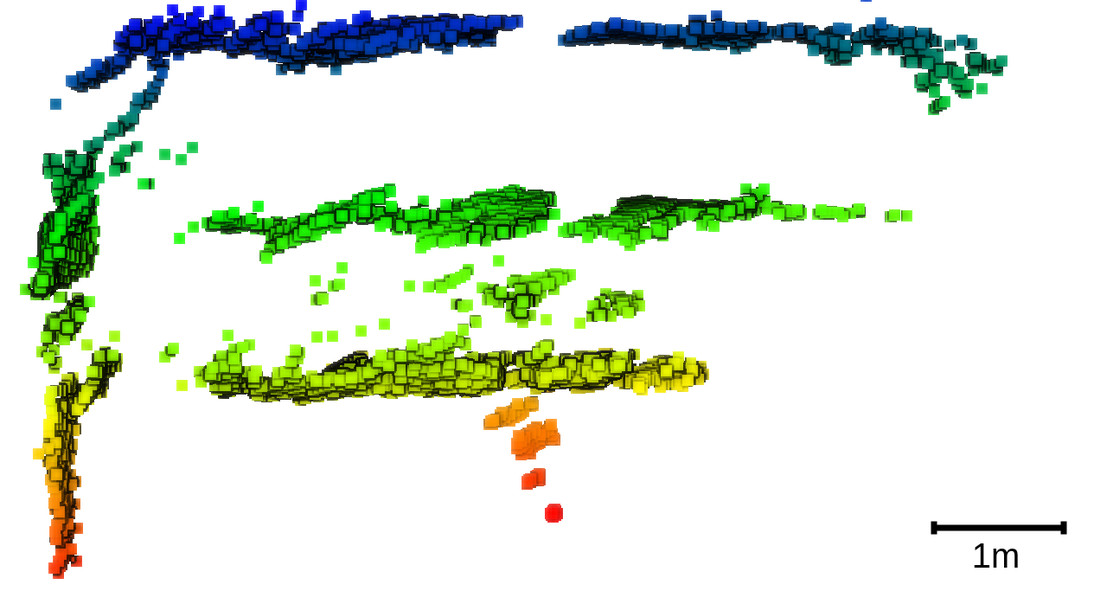} \\
        \rotatebox{90}{\parbox{2.0cm}{\centering\footnotesize (b) CFEAR}} &
        \includegraphics[height=2.0cm,width=.5\linewidth,keepaspectratio]{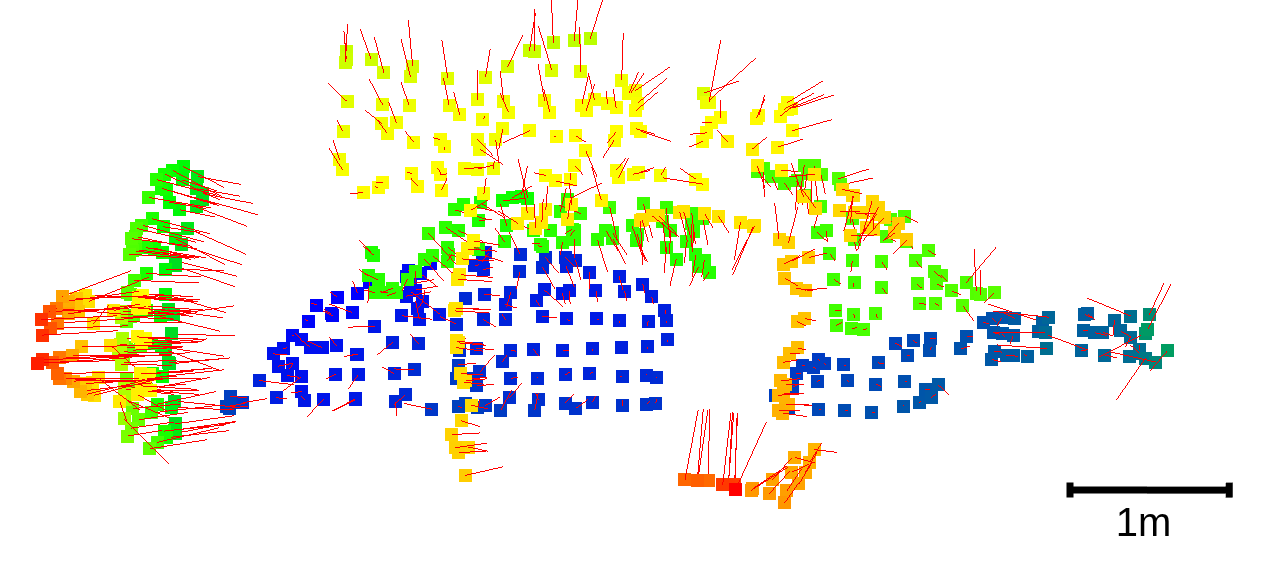} &
        \includegraphics[height=2.0cm,width=.5\linewidth,keepaspectratio]{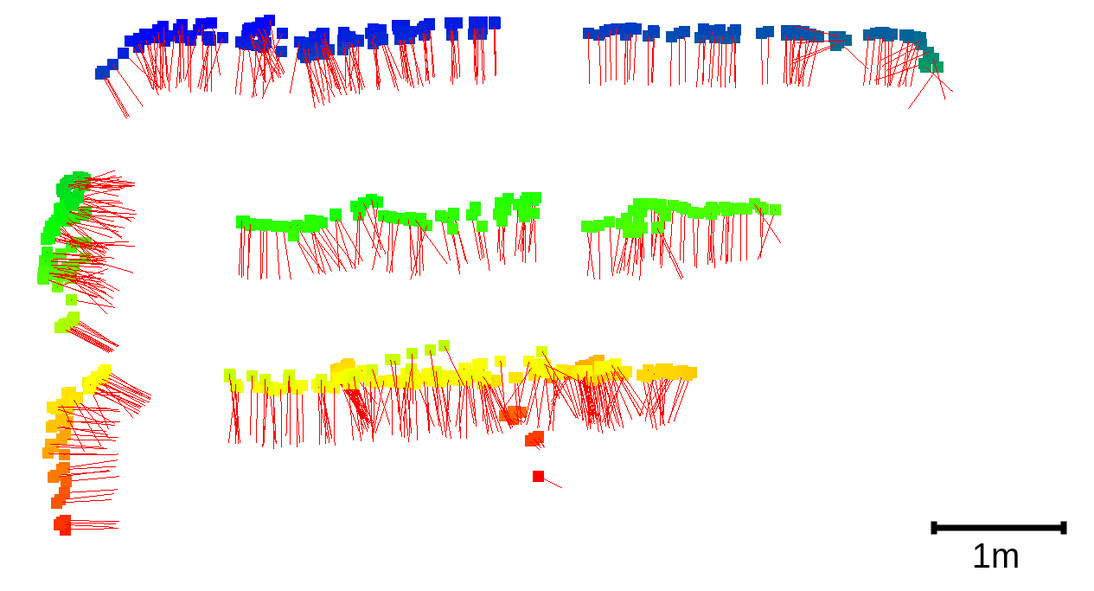} \\
        & \footnotesize Front view & \footnotesize Top view \\
    \end{tabular}
    \caption{(a) Pseudo-Front-View (PFV) and (b) CFEAR oriented surfaces generated from the dense back-projected volume shown in Fig. \ref{fig:slices} that represent our test tank. Red lines on CFEAR oriented surfaces indicate the normal direction. Point colour indicates depth.}
    \label{fig:pfv_cfear}
\end{figure}

After identifying the voxel index $k^*$, a sub-voxel refinement is performed. Instead of directly using the centre of the voxel $k^*$, we compute an intensity-weighted average of the voxels ranges within a small neighbourhood of size $n$ around the detected peak. Let $r_{j,k}$ denote the range between the sensor origin and the centre of voxel $k$ along ray $j$. The refined range $\hat{r}_j$ is then given by
\begin{equation}
\hat{r}_j = \frac
{\sum_{k=k^*-n}^{k^*+n} u_{j,k} \, r_{j,k}}
{\sum_{k=k^*-n}^{k^*+n} u_{j,k}}.
\end{equation}
The final 3D point is then estimated by projecting the refined range $\hat{r}_j$ along the ray direction. Fig. \ref{fig:pfv_cfear}a shows the pseudo-front-view of a single sub-map acquired in our test tank.

\subsubsection{Sub-map TSDF} \label{section:stsdf}

The Signed Distance Function (SDF) represents a 3D surface by storing the signed distance to the nearest surface for each voxel. The voxel value is positive if outside of the surface and negative if inside. Truncated SDF (TSDF), introduced in \cite{6162880}, only defines the function for distances below a truncation threshold $trunc$.

We represent each sub-map using a TSDF because it produces a smooth surface representation by averaging signed distances across multiple observations, which makes it naturally robust to the high noise levels and viewpoint-dependent intensities of sonar returns. In addition, using a TSDF facilitates our sub-map strategy: each local TSDF can be built independently, and later rigidly transformed after pose-graph refinement without reintegration.

\begin{figure}[b]
    \centering
    \includegraphics[width=0.9\linewidth]{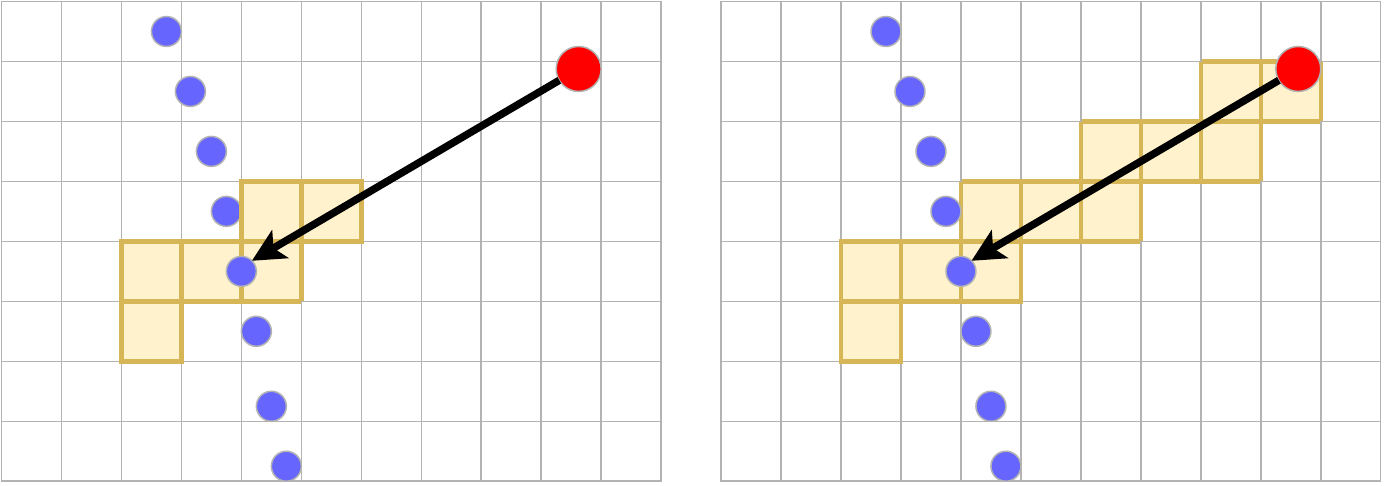}
    \caption{Difference between TSDF integration with space carving (\textbf{right}) and without (\textbf{left}). Yellow squares: voxels updated during ray integration; red point: sensor origin; blue points: integrated point cloud.}
    \label{fig:tsdf_sc}
\end{figure}

To do so the pseudo-front-view is integrated into a TSDF using the space carving variation introduced in \cite{vizzo2022sensors}. Compared to normal TSDF, where only voxels inside the truncation region are updated when integrating a point, TSDF space-carving updates all voxels along the integration ray, as can be seen in Fig. \ref{fig:tsdf_sc}. With TSDF space-carving, each voxel has a maximum absolute value equal to the truncation threshold $trunc$. This variation allows for keeping track of regions that have been observed and considered free.

\subsection{{Drift-Correcting Global Map Reconstruction}}

\subsubsection{{CFEAR-Based Sub-map Registration}} \label{section:cfear}

\begin{figure}[b]
    \centering
    \begin{subfigure}{0.3\columnwidth}
        \includegraphics[width=\textwidth]{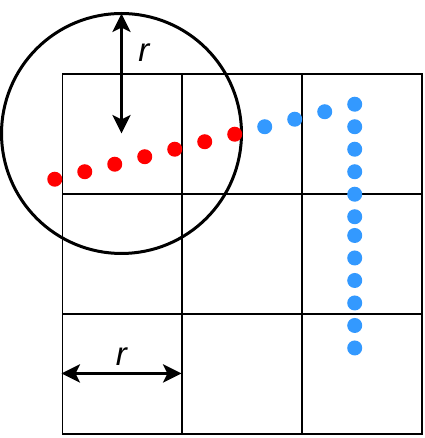}
        \caption{}
        \label{fig:cfear:1}
    \end{subfigure}
    \begin{subfigure}{0.3\columnwidth}
        \includegraphics[width=\textwidth]{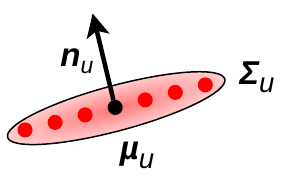}
        \caption{}
        \label{fig:cfear:2}
    \end{subfigure}
    \begin{subfigure}{0.3\columnwidth}
        \includegraphics[width=\textwidth]{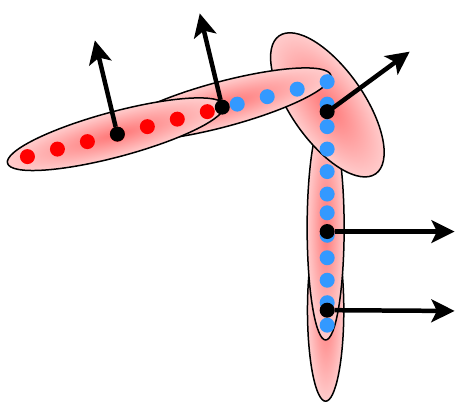}
        \caption{}
        \label{fig:cfear:3}
    \end{subfigure}
    \caption{Process of computing the \textit{CFEAR} oriented surface point-cloud. (a) The pseudo-front-view point cloud is inserted into a voxel grid of voxel size $r$. (b) The mean and covariance are computed for each voxel using points within a distance $r$ of the voxel centroid. (c) Final representation.}
    \label{fig:cfear}
\end{figure}

A 3D variant of \textit{CFEAR} \cite{9969174} is used to register two sub-maps together. \textit{CFEAR} generates a sparse representation out of the pseudo-front-view. This representation aims to model the scene geometries as a set of oriented surface points that are stable in at least one direction. First, as shown in Fig. \ref{fig:cfear:1}, the pseudo-front-view is inserted into a voxel grid of resolution $r$. For each voxel $u$, all points within a radius $r$ from the voxel centroid are used to compute the sample mean $\mu_u$ and covariance $\Sigma_u$ of the voxel as shown in Fig. \ref{fig:cfear:2} and \ref{fig:cfear:3}. By applying the eigen decomposition of $\Sigma_u$, the surface normal $n_u$ can be estimated using the eigenvector that corresponds to the smallest eigenvalue. The oriented surface points are therefore defined by $(\mu_u, n_u)$ for each voxel $u$ that has more than 6 points within a sphere of radius $r$. Fig. \ref{fig:pfv_cfear}b shows the resulting CFEAR oriented surfaces for the same test-tank sub-map.

Unlike \textit{CFEAR}, we use \textit{fast\textunderscore gicp} \cite{EasyChair:2703} to optimise the registration transformation between two oriented surface point clouds. The estimated transformation between source sub-map $i$ and target sub-map $j$ is named $^j\mathbf{T_{ICP}}_i$. Generalized ICP uses a plane-to-plane distance metric, which makes it suitable for oriented surface point-cloud registration. The maximal correspondence distance of GICP is set to $r$, the intuition is that for aligned scans, nearby surface points are expected to lie within this distance. In our application, the robot pose has 6 DOF denoted as x, y, z, roll, pitch and yaw. We assume that the robot's attitude (apart from yaw) and depth z are reliably known, using an IMU and a pressure sensor. We therefore intend to correct drift on x, y, and yaw only. This choice is supported by the sensor's intrinsic accuracy. The pressure sensor provides an absolute depth measurement with an accuracy smaller than the voxel size used. Roll and pitch are obtained from the IMU’s gravity-based orientation estimate, which provides an absolute measurement of these angles. We therefore consider that no drift should accumulate on these axes even if a small error is present. We evaluate the quality of this assumption in Sec.~\ref{section:eval:odom}.
Generalized ICP is run in $\mathcal{F}_w$ so that the INS pose and the previous ICP alignments are used as prior. The oriented surface point-cloud representation of a sub-map is therefore transformed by $^w\mathbf{P}_n(p)^{i}\mathbf{P}(p)^{-1}$ to use the last optimized pose $^w\mathbf{P}_n(p)$ instead of the INS pose $^{i}\mathbf{P}(p)$.

\subsubsection{Loop closures} \label{section:lc}

When the robot revisits a previously explored part of its environment, a loop-closure constraint can be added to the factor graph. To detect these loop closures, when a new sub-map $k$ is being registered, a set of sub-maps with potential loop-closures $\mathcal{S}_{lc}(k)$ is calculated. To do so, the new sub-map $k$ pseudo-front-view is inserted into a voxel grid of resolution $r$. Then each other sub-map's pseudo-front-view are inserted into different voxel grids of the same resolution, and their overlap ratio with the new sub-map $k$ voxel grid is calculated. The corresponding sub-map is added to $\mathcal{S}_{lc}(k)$ if the overlap ratio exceeds a threshold. Afterwards, sub-map $k$ is aligned with each sub-map $s \in \mathcal{S}_{lc}(k)$ using the registration algorithm described in Section~\ref{section:cfear}. If the final registration error between sub-map $k$ and sub-map $s$ is below a threshold, a loop closure will be considered during graph optimisation. It uses the transformation calculated during registration.
Sequential sub-map registration and loop-closure acceptance are fully automatic, with no manual rejection of registration results.

\begin{figure}[b]
    \centering
    \includegraphics[width=0.7\linewidth]{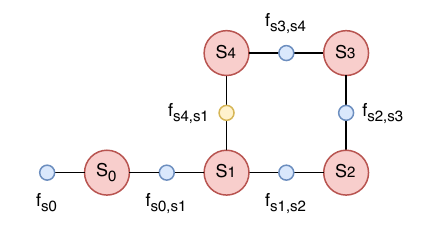}
    \caption{Factor graph representation of the SLAM framework. \textbf{Red} nodes are the sub-map poses, \textbf{blue} nodes are the prior and sequential factors between sub-maps, and the \textbf{yellow} node is a loop closure factor.}
    \label{fig:graph}
\end{figure}

\subsubsection{Graph optimization} \label{section:graph}

\begin{figure*}[t]
    \centering
    \begin{subfigure}[t]{0.24\textwidth}
    \centering
        \includegraphics[width=\linewidth,height=.8\linewidth,keepaspectratio]{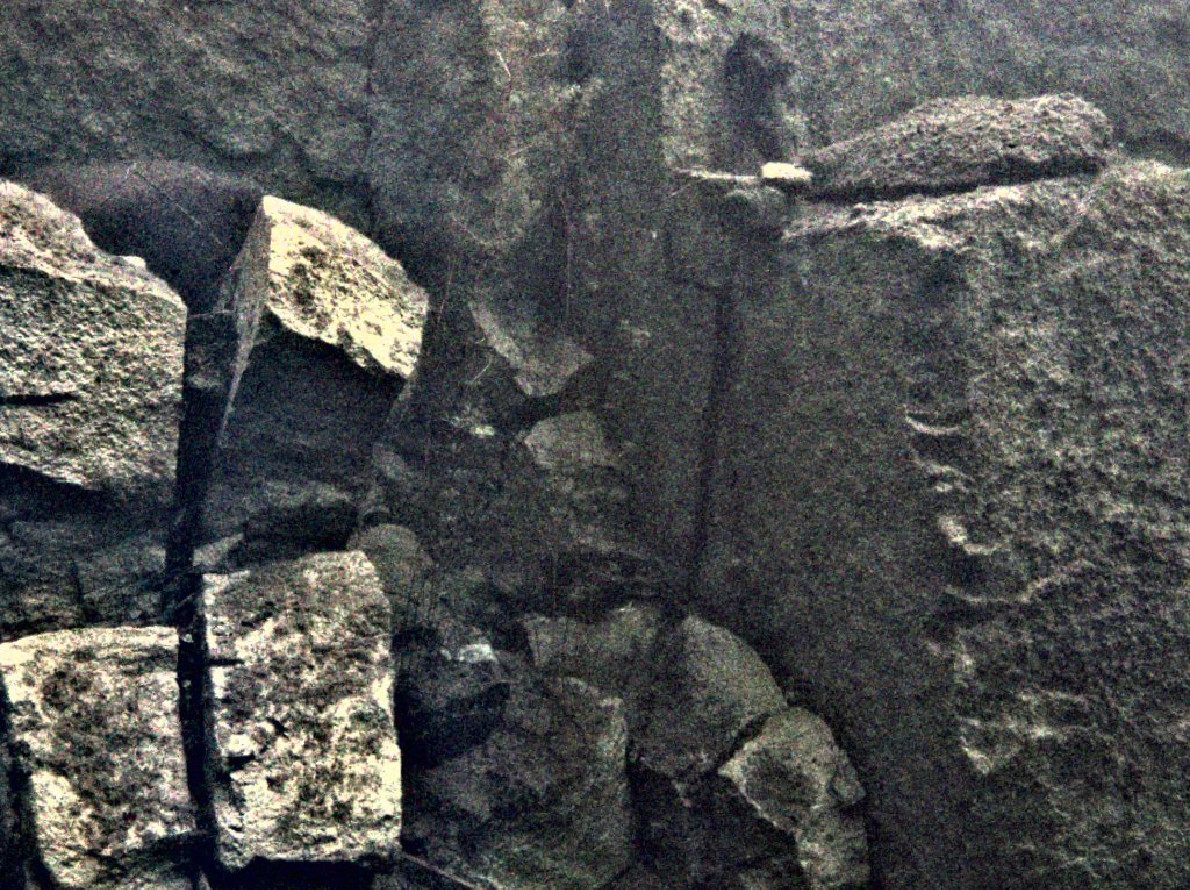}
    \end{subfigure}
    \hfil
    \begin{subfigure}[t]{0.24\textwidth}
    \centering
        \includegraphics[width=\linewidth,height=.8\linewidth,keepaspectratio]{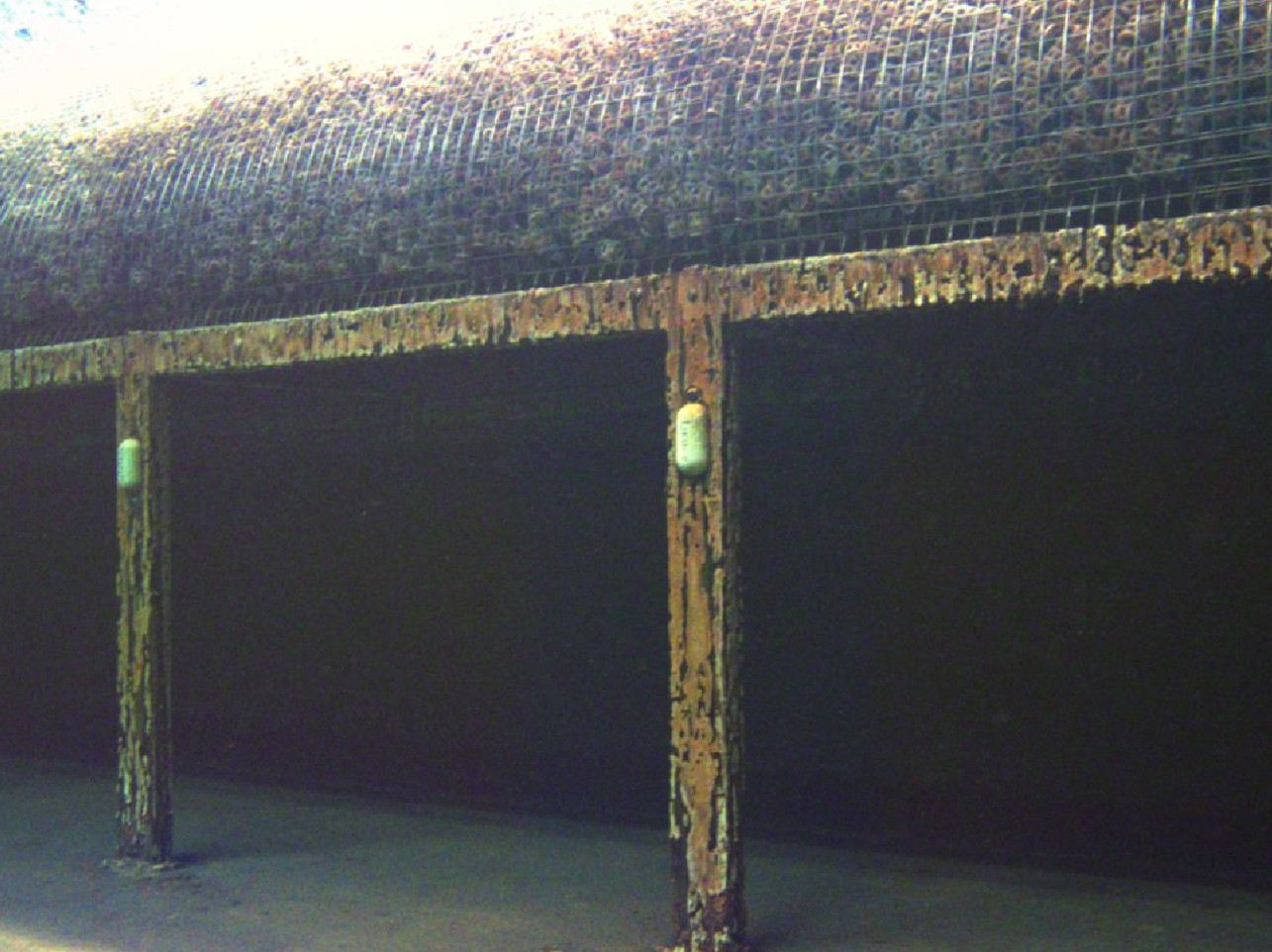}
    \end{subfigure}
    \hfil
    \begin{subfigure}[t]{0.24\textwidth}
        \includegraphics[width=\linewidth,height=.8\linewidth,keepaspectratio]{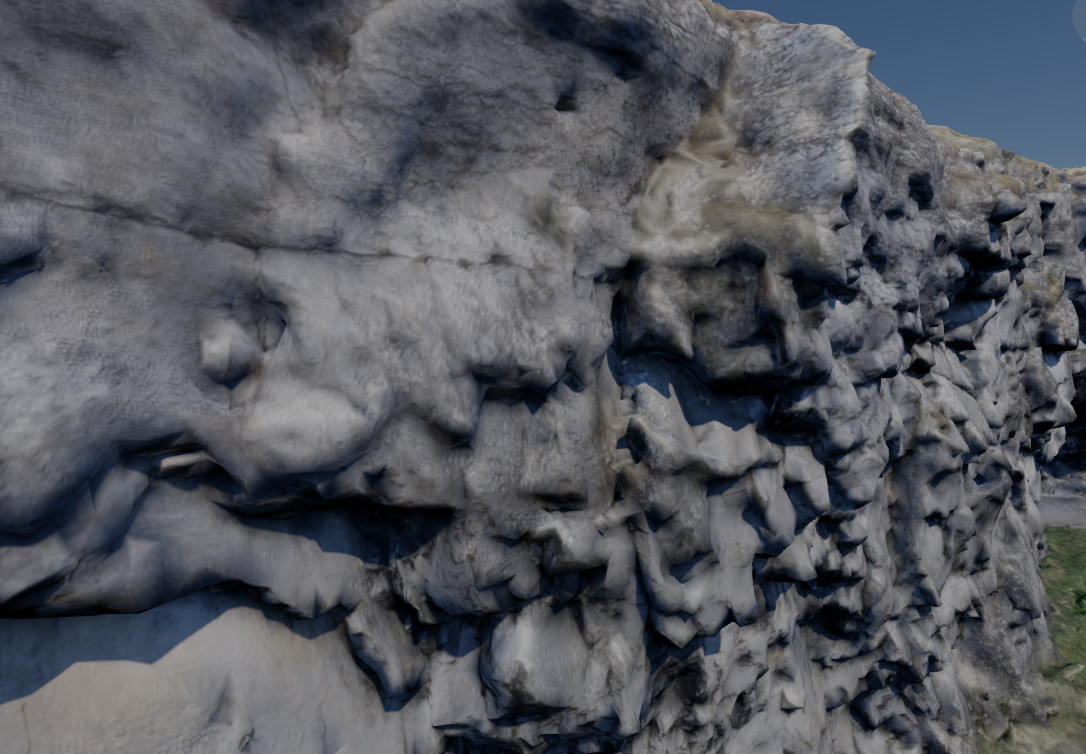}
    \end{subfigure}
    \hfil
    \begin{subfigure}[t]{0.24\textwidth}
    \centering
        \includegraphics[width=\linewidth,height=.8\linewidth,keepaspectratio]{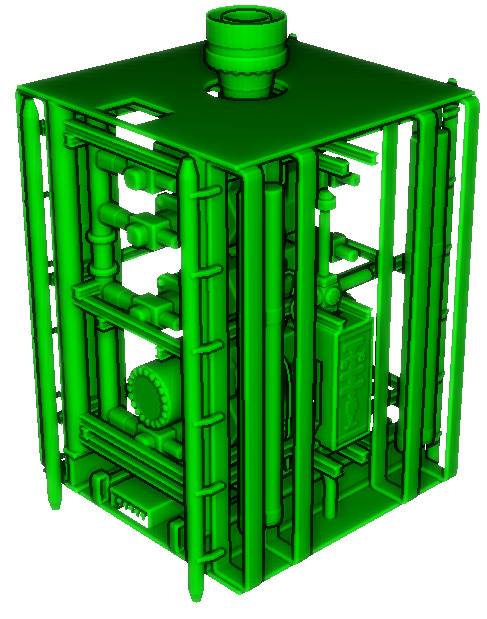}
    \end{subfigure}
    \hfil
    \begin{subfigure}[t]{0.24\textwidth}
    \centering
        \includegraphics[width=\linewidth,height=.8\linewidth,keepaspectratio]{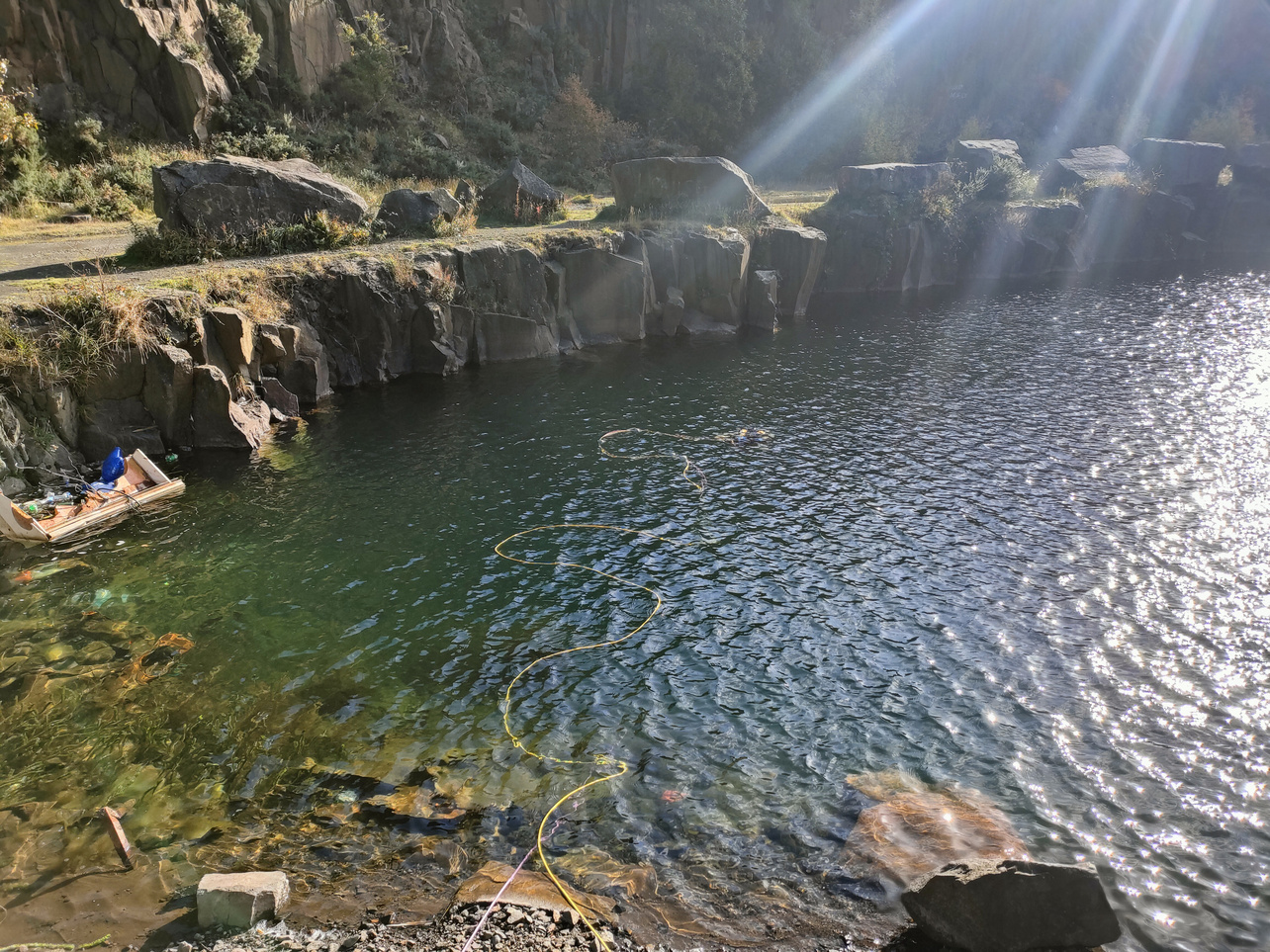}
        \caption{Water-filled quarry}
    \end{subfigure}
    \hfil
    \begin{subfigure}[t]{0.24\textwidth}
    \centering
        \includegraphics[width=\linewidth,height=.8\linewidth,keepaspectratio]{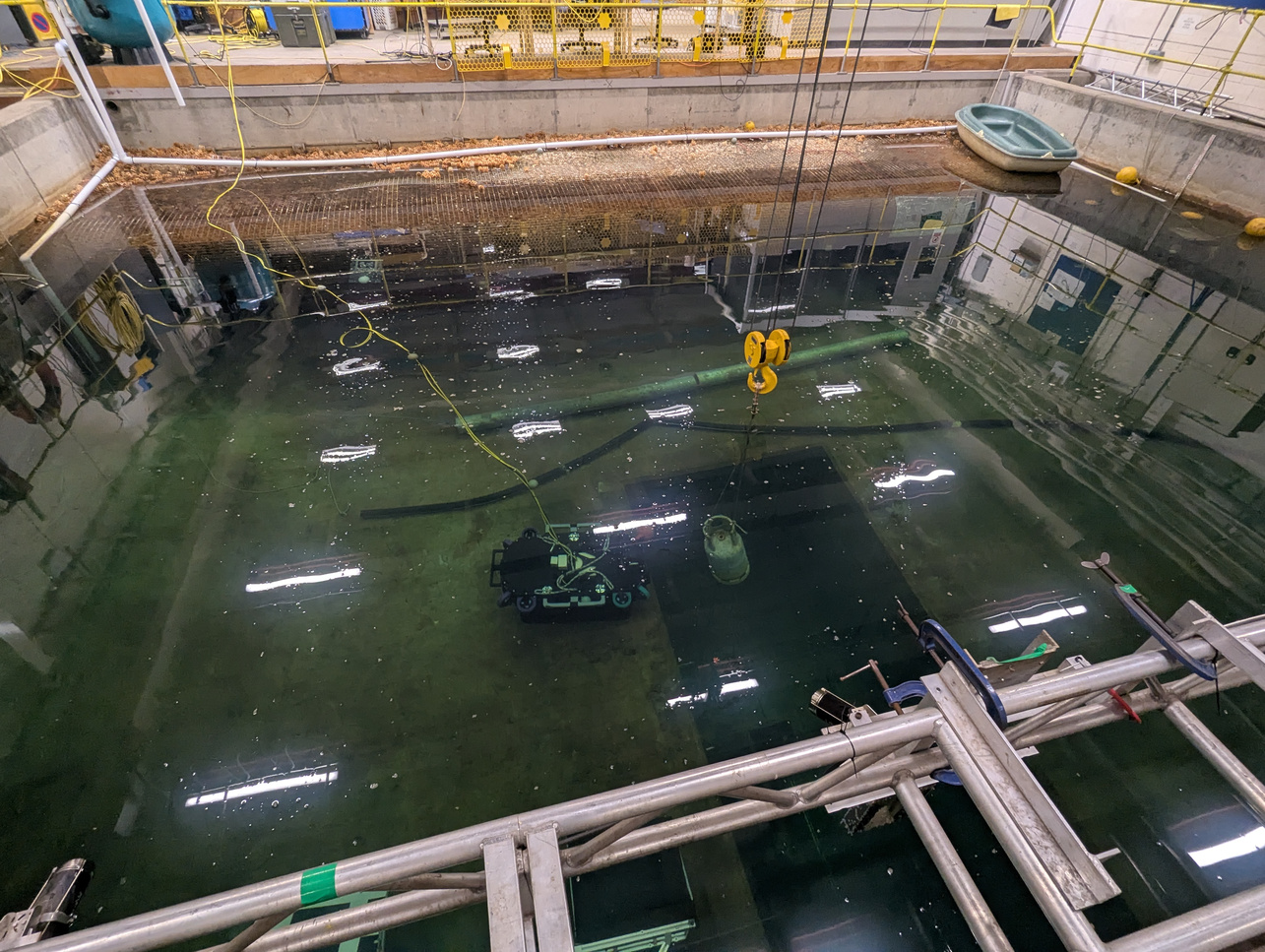}
        \caption{Test tank}
        \label{fig:eval:env:tank}
    \end{subfigure}
    \hfil
    \begin{subfigure}[t]{0.24\textwidth}
    \centering
        \includegraphics[width=\linewidth,height=.8\linewidth,keepaspectratio]{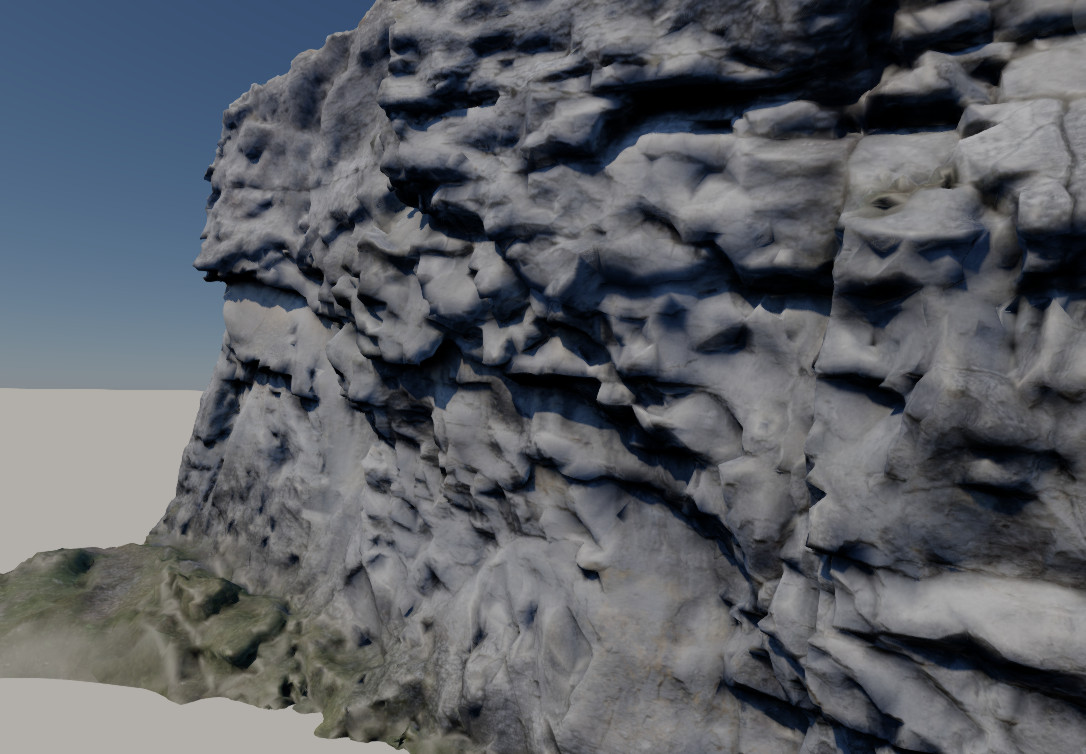}
        \caption{Cliff}
    \end{subfigure}
    \hfil
    \begin{subfigure}[t]{0.24\textwidth}
    \centering
        \includegraphics[width=\linewidth,height=.8\linewidth,keepaspectratio]{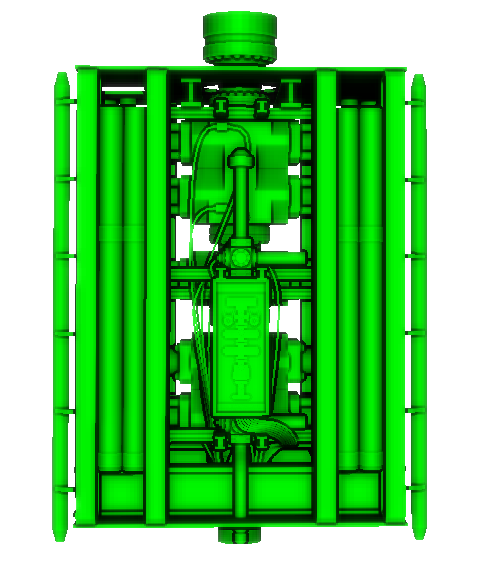}
        \caption{Oil blowout preventer}
        \label{fig:eval:env:os}
    \end{subfigure}
    \caption{View of the different environments used for the evaluation. Each column represents an environment.}
    \label{fig:eval:env}
\end{figure*}

A pose-graph framework is used to optimise the sub-map pose \cite{gtsam}. When a new sub-map $k$ is generated it is first projected into $\mathcal{F}_w$ using the relative INS motion between sub-maps $k$ and $k-1$:
\begin{equation}
    ^w\mathbf{P}(k)^* = \begin{cases}
    ^w\mathbf{P}_{k-1}(k-1) \ {^{i}\mathbf{P}(k-1)^{-1}}\  {^{i}\mathbf{P}(k)}, & \text{if $k>0$}.\\
    ^{i}\mathbf{P}(k), & \text{otherwise}.
    \end{cases}
\end{equation}
A sequential sub-map to sub-map alignment is then performed between sub-map $k$ and $k-1$ using the algorithm described in Section~\ref{section:cfear}. After registration, the estimated position of sub-map $k$ in $\mathcal{F}_w$ is refined as $^w\mathbf{P}(k)^{**}$ using equation \ref{eq:graph:temp_lc} and used to detect loop-closures as explained in Section~\ref{section:lc}.
\begin{equation}
    ^w\mathbf{P}(k)^{**} = {^{k-1}\mathbf{T_{ICP}}_k}  {^w\mathbf{P}(k)^*}.
    \label{eq:graph:temp_lc}
\end{equation}
These transformations are then inserted into a factor graph as shown in Fig. \ref{fig:graph}, where the factor $f_{s_l,s_k}$ denotes the transformation ${^wP_{k-1}(l)^{-1}}\times{^wP(k)^{**}}$ between sub-maps $l$ and $k$. The pose $^w\mathbf{P}_n(k)$ is then obtained by graph optimisation.

\subsubsection{Global Map TSDF} \label{section:gtsdf}

In order to adapt the global map accordingly to the graph optimisations, sub-maps are integrated into TSDF independently and then merged together. Each sub-map that has moved after graph optimisation is deleted from the global map and then re-added with a corrected pose. To achieve this, ROLLER saves $\phi_n(k)$, the index at which a sub-map $k$ is integrated into the global map, as graph optimisation $n$ is made. In practice for real-time implementation, a sub-map $k$ will be reprocessed only if the rotation and the translation between $^w\mathbf{P}_n(k)$ and $^w\mathbf{P}_{\phi_{n-1}(k)}(k)$ are above a threshold.

Let $D_n(\mathbf{x})$ and $W_n(\mathbf{x})$ be the SDF and weight function of the global map at graph optimisation $n$ in $\mathcal{F}_w$. Furthermore, $d_k(\mathbf{x})$ and $w_k(\mathbf{x})$ are the equivalents for the sub-map $k$ in $\mathcal{F}_{i}$, and $\mathcal{S}_{m}(n)$ is a set containing the sub-map whose pose moved during the graph optimisation step $n$. The updated global map SDF and weight function considering the new sub-map $n$ and the moved sub-map in $\mathcal{S}_{m}(n)$ are expressed as follows:
\begin{gather}
    D_n(\mathbf{x}) = \frac{W_{n-1}(\mathbf{x})D_{n-1}(\mathbf{x}) + \psi_{n,n}(\mathbf{x}) + U(\mathbf{x})}     {W_n(\mathbf{x})}, \\
    W_n(\mathbf{x}) = W_{n-1}(\mathbf{x}) + w_n(\theta_{n,n}(\mathbf{x})) + UW(\mathbf{x}).
\end{gather}
$D_n(\mathbf{x})$ is the sum of three terms: the existing value $W_{n-1}(\mathbf{x})D_{n-1}(\mathbf{x})$, the new sub-map $n$, $\psi_{n,n}$, and the changes caused by the sub-maps whose pose have moved $U(\mathbf{x})$. Similarly, $W_n(\mathbf{x})$ is the sum of the three equivalent terms for the new weight calculation. $U(\mathbf{x)}$ and $UW(\mathbf{x})$ are calculated for each sub-map $k\in\mathcal{S}_m$ by removing the sub-map using the pose ${^wP_{\phi_{n-1}}(k)}$ and adding it back using the pose ${^wP_n(k)}$, as in the following equations:
\begin{gather}
    U(\mathbf{x}) = \sum\limits_{k \in \mathcal{S}_{m}(n)} \psi_{n,k}(\mathbf{x}) - \psi_{\phi_{n-1}(k),k}(\mathbf{x}), \\
    UW(\mathbf{x}) = \sum_{k \in \mathcal{S}_m(n)} w_k(\theta_{n,k}(\mathbf{x})) - w_k(\theta_{\phi_{n-1}(k),k}(\mathbf{x})).
\end{gather}
Where $\psi_{q,k}(\mathbf{x})$ is the weighted signed distance in $\mathcal{F}_w$ of the sub-map $k$ using the pose at graph optimisation $q$. Finally, the function $\theta_{q,k}(\mathbf{x})$ transforms a point $\mathbf{x}$ of a sub-map $k$ from $\mathcal{F}_w$ to $\mathcal{F}_{i}$ using the pose at graph optimization $q$. This transformation is required because the TSDF representations of each sub-map are independently integrated in $\mathcal{F}_{i}$.
\begin{gather}
    \psi_{q,k}(\mathbf{x}) = w_k(\theta_{q,k}(\mathbf{x})) \times d_k(\theta_{q,k}(\mathbf{x})), \\
    \theta_{q,k}(\mathbf{x})= {^{i}\mathbf{P}(k)} \times {^w\mathbf{P}_{q}(k)^{-1}}.
\end{gather}

\section{EVALUATION} \label{section:eval}

ROLLER has been built and tested using a \textit{Tritech Gemini 1200ik} sonar running at 1200kHz with a 120\textdegree~horizontal FOV and a 12\textdegree~vertical FOV. This sonar integrates a sound velocity sensor, so the sound speed used to convert time of flight into range is measured in situ. The sonar refresh rate was 6Hz during our experiments. As we target 90 sonar frames per sub-map, the sonar is rotated for 15 seconds over 180\textdegree. The system is installed on a \textit{BlueROV2 Heavy} equipped with a stereo camera
and a \textit{Nortek Nucleus 1000} DVL that also includes a built-in AHRS and pressure sensor, this DVL operates at 1000kHz.
The INS state is estimated using \textit{robot\textunderscore localization} and the robot is controlled and able to maintain a stationary position using a cascaded PID controller.

ROLLER sub-map reconstruction and TSDF algorithms are implemented on the GPU, as it is highly parallelizable. The SLAM framework is CPU-based.  An \textit{Nvidia TITAN XP} GPU with 12GB of VRAM and an \textit{Intel Core i7-12700H} with 32GB of RAM were used during the evaluation.

For simulated experiments we used Stonefish with the simulation sonar model described in \cite{stonefish_ml}. INS drift is incorporated into our simulation by adding Gaussian noise to the compass measurements and the horizontal velocity measurements of the DVL information. The mean of the velocity Gaussian noise is a percentage of the speed measured as indicated in the \textit{Nortek Nucleus 1000} DVL documentation.

For the real-world experiments in the quarry and tank environments shown in Fig.~\ref{fig:eval:env}, reference maps, and reference trajectories where indicated in Table~\ref{tab:experiments}, were generated with the SfM software \textit{COLMAP} from stereo images acquired under favourable visibility. The models were scaled using the 0.12~m stereo camera baseline. In these reconstructions, each point was observed in an average of 9.39 images in the quarry and 9.87 images in the tank, providing multiple observations to constrain its position, and the mean reprojection errors, i.e. the discrepancy between observed image features and the projections of the reconstructed points, were 0.601 and 0.570 pixels respectively. These values indicate that the reconstructed geometry agrees closely with the image observations.

The tank shown in Fig.~\ref{fig:eval:env:tank} is also equipped with a \textit{Qualisys} motion tracking system, which provided reference trajectories for the tank experiments within its tracking volume. The calibration used during these recordings yielded per-camera average residuals of 0.70--1.20~mm. The standard deviation of the reconstructed calibration-target length was 1.73~mm, indicating how consistently the calibrated tracking system measured the known target length across calibration samples.

ROLLER only takes as input the INS odometry and the rotating-sonar data. The Qualisys, SfM, and simulation reference data are used exclusively for evaluation; they are neither supplied to the SLAM pipeline nor used for parameter tuning.

We first evaluate single sub-map reconstruction independently of the SLAM pipeline, assessing (i) its accuracy, (ii) the INS drift accumulated during sub-map acquisition, and the impact of (iii) vehicle motion, (iv) voxel size and (v) sonar operating range, before (vi) comparing it with the StereoSonar method of McConnell et al.~\cite{mcconnell2020fusing}, which fuses orthogonal sonar images to generate dense reconstructions. We then evaluate the complete SLAM pipeline in four simulated and real-world environments, including a comparison with StereoSonar in simulation, followed by an analysis of its sensitivity to voxel size and of its runtime.

\subsection{Single Sub-map Evaluation}
\subsubsection{Reconstruction Accuracy}\label{section:eval:single:acc}

\begin{figure}[b]
    \centering
    \setlength{\tabcolsep}{2pt}
    \begin{tabular}{ c c c c }
        \rotatebox{90}{\parbox{2.0cm}{\centering\footnotesize ROLLER}} &
        \includegraphics[height=2.0cm,width=.4\linewidth,keepaspectratio]{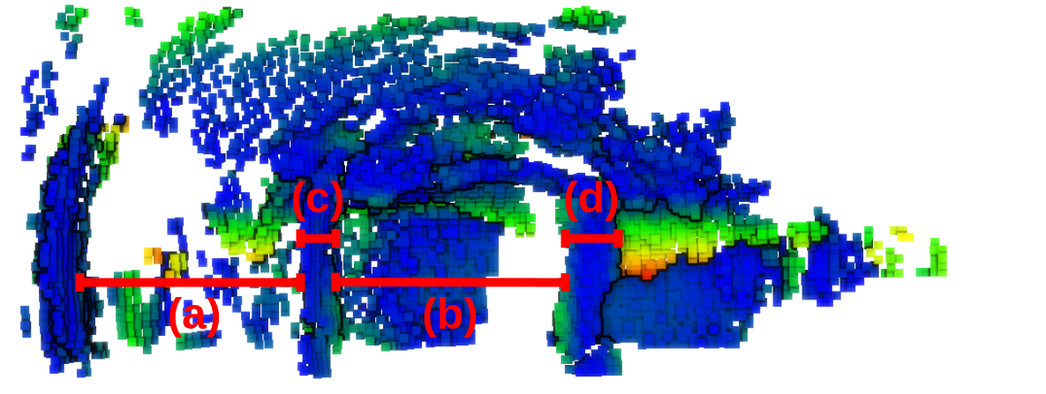} &
        \includegraphics[height=2.0cm,width=.4\linewidth,keepaspectratio]{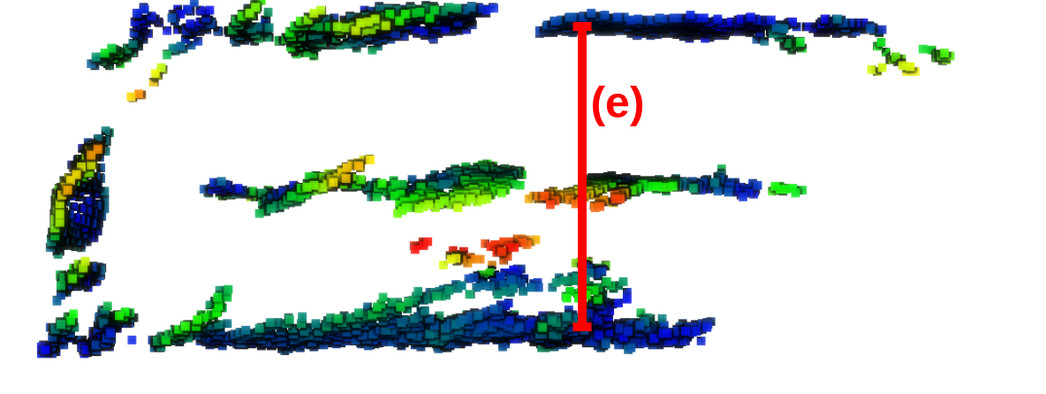} &
        \multirow{3}{*}[1.3cm]{%
            \includegraphics[height=6cm]{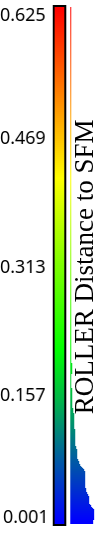}%
        }
        \\
        \rotatebox{90}{\parbox{2.0cm}{\centering\footnotesize SFM}} &
        \includegraphics[height=2.0cm,width=.4\linewidth,keepaspectratio]{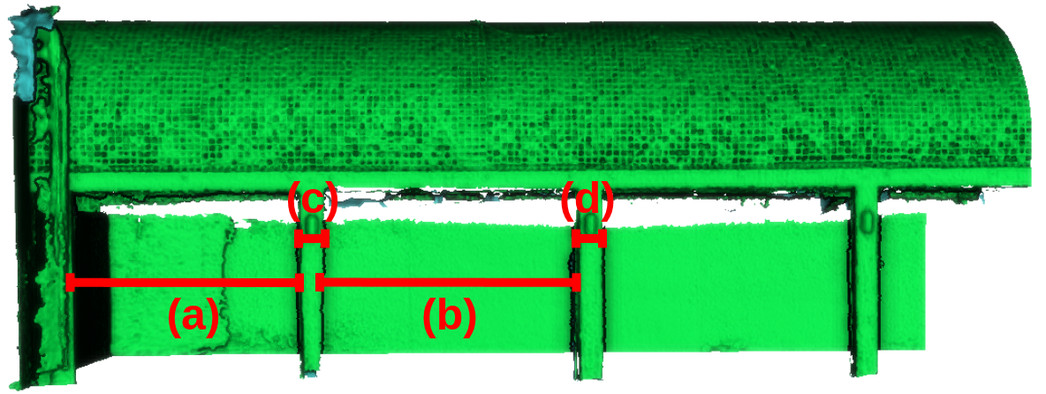} &
        \includegraphics[height=2.0cm,width=.4\linewidth,keepaspectratio]{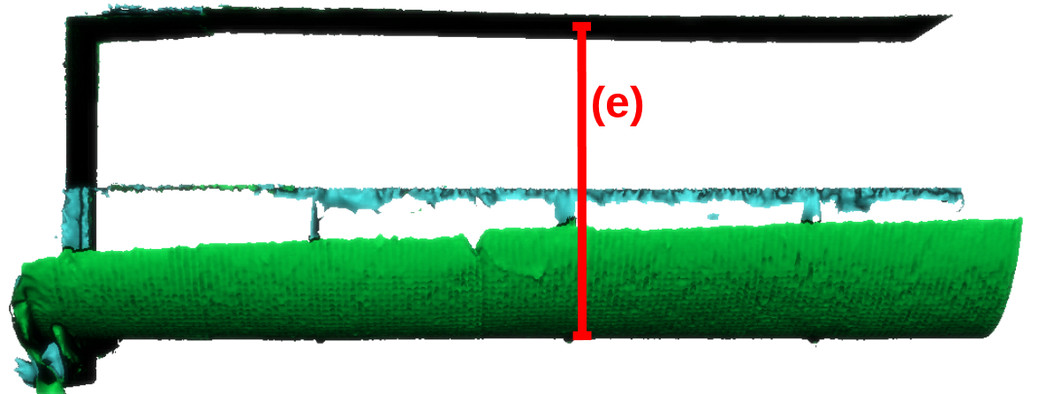} &
        \\
        \rotatebox{90}{\parbox{2.0cm}{\centering\footnotesize ROLLER + SFM}} &
        \includegraphics[height=2.0cm,width=.4\linewidth,keepaspectratio]{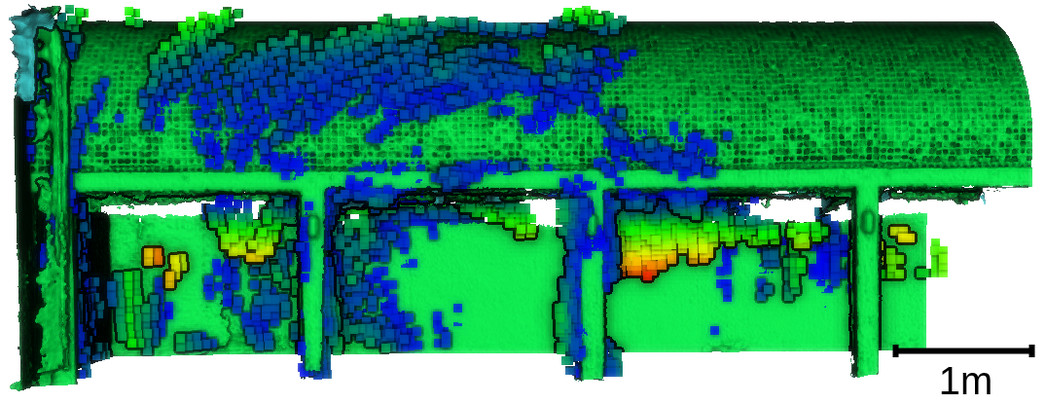} &
        \includegraphics[height=2.0cm,width=.4\linewidth,keepaspectratio]{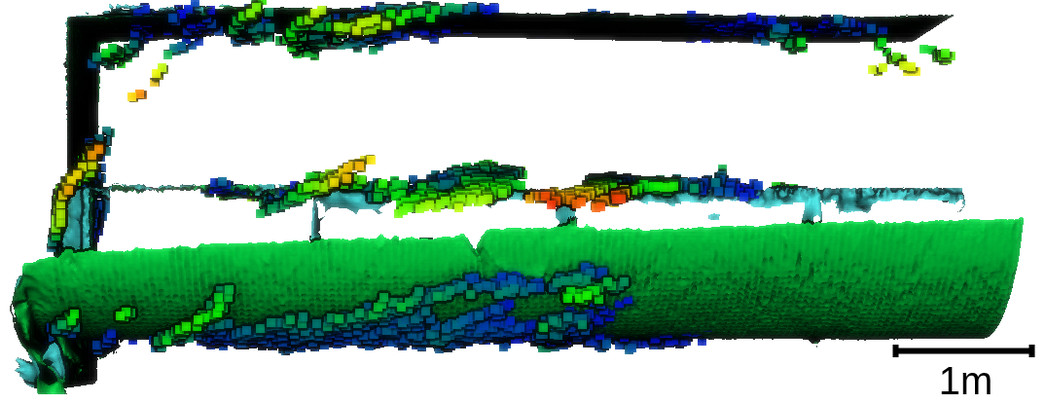} &
        \\
        & \footnotesize Front view & \footnotesize Top view & \\
    \end{tabular}
    \caption{Single sub-map reconstruction of the test tank with all filters enabled. The SFM is coloured in green, and the ROLLER reconstruction colour represents the absolute distance to the SFM mesh. The red arrows indicate measured distances reported in Table \ref{tab:eval:single_sub_rec}.}
    \label{fig:eval:single_sub_rec}
\end{figure}

To assess the accuracy of a single sub-map reconstruction, we acquired a sub-map in our test tank by observing the pillars shown in Fig.~\ref{fig:eval:env:tank}. This environment is particularly challenging due to strong multipath effects induced by the tank’s rectangular geometry. Moreover, the structure supported by the pillars behind the metal grid is made of plastic, which is a poor acoustic reflector.
ROLLER’s reconstruction is evaluated against a reference model obtained from a SFM reconstruction generated during a prior visual inspection of the tank. Reconstruction accuracy is assessed using several geometric measurements, as depicted in Fig.~\ref{fig:eval:single_sub_rec}: (a) and (b) correspond to the distances between pillar~1 and pillar~2, and between pillar~2 and pillar~3 (from left to right); (c) and (d) correspond to the thicknesses of pillar~1 and pillar~2; and (e) measures the distance between the back wall and the front face of pillar~2. During this experiment, the sonar operating range was set to 6~m, and back-projection was performed with a voxel size of 0.035~m.
This evaluation is first conducted with all filtering stages enabled, namely the Ramp Filter (RF) and the Beam-Pattern Filter (BPF) described in Sec.~\ref{section:image_pro}, as well as the Volumetric Filter (VF) described in Sec.~\ref{section:volume_filtering}. We further perform an ablation study by repeating the evaluation while disabling each filter individually, in order to quantify its contribution to reconstruction accuracy.

\begin{table}[t]
\centering
\begin{tabular}{|c||c|c|c|c|c|c|}
    \hline
                     & SFM  & All & No RF & No BPF & No VF & None \\
    \hline
    \hline
    (a) [m]              & 1.62 & \textbf{1.66} & 1.55 & 1.67 & \textbf{1.66} & 1.56 \\
    \hline
    (b) [m]             & 1.85 & \textbf{1.68} & 1.55 & 1.56 & 1.61 & 1.46 \\
    \hline
    (c) [m]             & 0.16 & \textbf{0.18} & 0.25 & 0.21 & \textbf{0.18} & 0.29 \\
    \hline
    (d) [m]             & 0.16 & \textbf{0.29} & 0.4 & 0.32 & 0.3 & 0.42 \\
    \hline
    (e) [m]             & 2.59 & \textbf{2.62} & 2.65 & 2.63 & 2.63 & 2.64 \\
    \hline
    \hline
    $e_{map}$ [m]   & N/A  & \textbf{0.08} & 0.11 & 0.11 & 0.10 & 0.12 \\
    $e_{map}^{STD}$ [m]    & N/A  & \textbf{0.10} & 0.13 & 0.17 & 0.11 & \textbf{0.10} \\
    \hline
    $e_{map}^{chamfer}$ [m] & N/A  & \textbf{0.18} & 0.20 & 0.19 & 0.19 & 0.2 \\
    \hline
\end{tabular}
\caption{
Measurements on the SFM and on a single sub-map reconstruction of the test tank with and without individual filtering stages: Ramp Filter (RF), Beam-Pattern Filter (BPF), and Volumetric Filter (VF). Measurements (a)--(e) are the distances shown in Fig.~\ref{fig:eval:single_sub_rec}; the mean distance to the SFM model, its STD, and the Chamfer distance are also reported. Values closest to the SFM are in bold.
}
\label{tab:eval:single_sub_rec}
\end{table}

The measured distances for all configurations are reported in Table~\ref{tab:eval:single_sub_rec}. In addition to the point-wise measurement, we also report the average distance $e_{map}$ between the reconstructed sub-map and the SFM reference, its standard deviation (STD) $e_{map}^{STD}$, and the Chamfer distance $e_{map}^{chamfer}$. While the Chamfer distance is higher than the average surface distance due to the incomplete coverage of a single sub-map compared to the SFM model, these metrics jointly provide a comprehensive assessment of reconstruction accuracy and completeness.
As shown in Fig.~\ref{fig:eval:single_sub_rec}, the reconstruction obtained with all filters enabled is visually consistent with the reference model. Quantitatively, Table~\ref{tab:eval:single_sub_rec} confirms that ROLLER remains close to ground truth, achieving the best overall performance when all filters are active. In particular, the average error across the measurement points is 0.08~m in the full configuration, closely matching the SFM reference. The ablation study further highlights the importance of the filtering stages: disabling the ramp filter yields noticeably thicker pillars and reduced inter-pillar distances, illustrating the role of this filter in producing sharper and more accurate reconstructions.

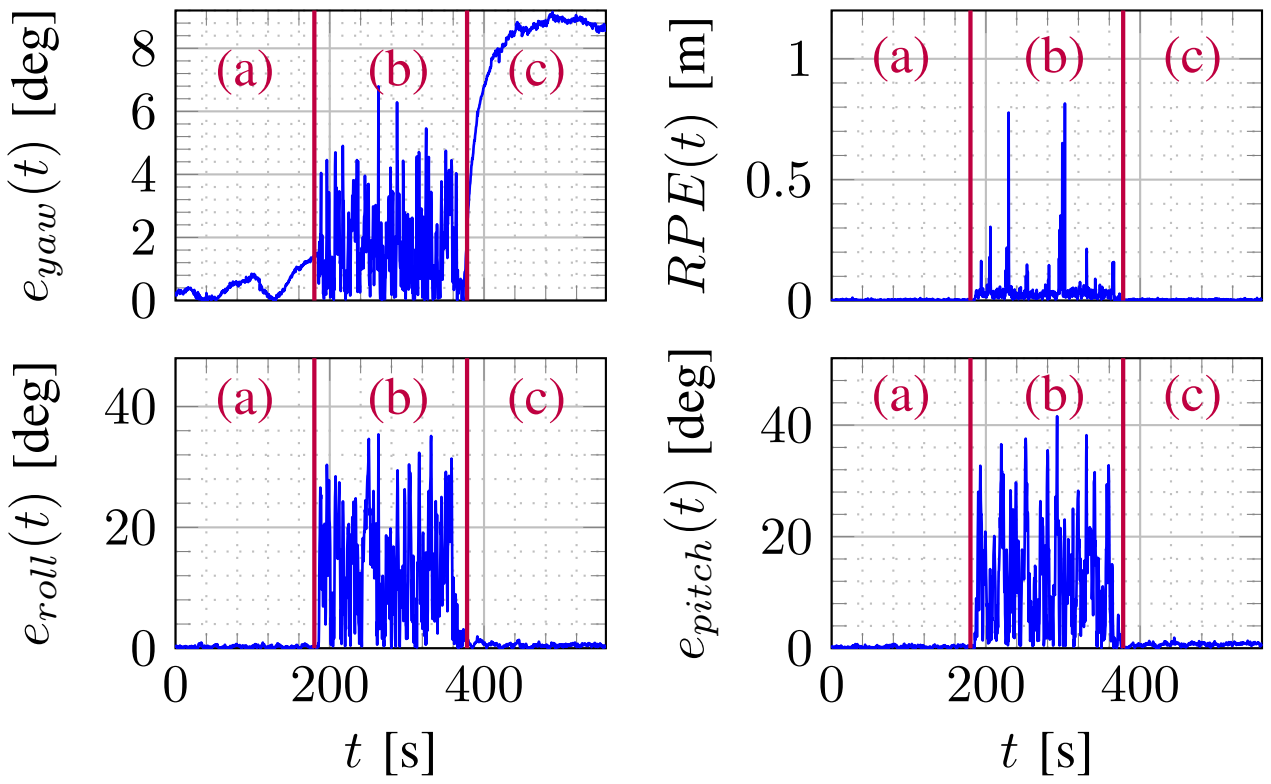
\begin{figure}[t]
    \centering
    \begin{tikzpicture}
        \begin{axis}[
            at={(0,0)},
            ylabel={$e_{roll}(t)$ [deg]},
            xlabel={$t$ [s]},
            xlabel style={yshift=1mm},
            ylabel style={yshift=-3mm},
            xmin=0, xmax=558,
            ymin=0, ymax=48,
            xmajorgrids=true,
            ymajorgrids=true,
            minor tick num=4,
            xminorgrids=true,
            yminorgrids=true,
            minor grid style=dotted,
            height=3.5cm,
            width=.5\columnwidth,
            unbounded coords=jump
        ]
            \addplot[line width=0.5pt,solid,color=blue, join=round, each nth point=10] table[x=time, y=roll_error, col sep=comma] {data/odom_eval.csv};
            \addplot[thick,purple, name path=three] coordinates {(180,0)(180,48)};
            \addplot[thick,purple, name path=three] coordinates {(378,0)(378,48)};
            \addplot[color=purple] coordinates {(90, 41)} node[] {(a)};
            \addplot[color=purple] coordinates {(289, 41)} node[] {(b)};
            \addplot[color=purple] coordinates {(468, 41)} node[] {(c)};
        \end{axis}
        \begin{axis}[
            at={(.49\columnwidth,0)},
            ylabel={$e_{pitch}(t)$ [deg]},
            xlabel={$t$ [s]},
            xlabel style={yshift=1mm},
            ylabel style={yshift=-3mm},
            xmin=0, xmax=558,
            ymin=0, ymax=52,
            xmajorgrids=true,
            ymajorgrids=true,
            minor tick num=4,
            xminorgrids=true,
            yminorgrids=true,
            minor grid style=dotted,
            height=3.5cm,
            width=.5\columnwidth,
            unbounded coords=jump
        ]
            \addplot[line width=0.5pt,solid,color=blue, join=round, each nth point=10] table[x=time, y=pitch_error, col sep=comma] {data/odom_eval.csv};
            \addplot[thick,purple, name path=three] coordinates {(180,0)(180,52)};
            \addplot[thick,purple, name path=three] coordinates {(378,0)(378,52)};
            \addplot[color=purple] coordinates {(90, 45)} node[] {(a)};
            \addplot[color=purple] coordinates {(289, 45)} node[] {(b)};
            \addplot[color=purple] coordinates {(468, 45)} node[] {(c)};
        \end{axis}
        \begin{axis}[
            at={(0,2.3cm)},
            ylabel={$e_{yaw}(t)$ [deg]},
            ylabel style={yshift=-3mm},
            xticklabels = {},
            xmin=0, xmax=558,
            ymin=0, ymax=9.2,
            xmajorgrids=true,
            ymajorgrids=true,
            minor tick num=4,
            xminorgrids=true,
            yminorgrids=true,
            minor grid style=dotted,
            height=3.5cm,
            width=.5\columnwidth,
            unbounded coords=jump
        ]
            \addplot[line width=0.5pt,solid,color=blue, join=round, each nth point=10] table[x=time, y=yaw_error, col sep=comma] {data/odom_eval.csv};
            \addplot[thick,purple, name path=three] coordinates {(180,0)(180,9.2)};
            \addplot[thick,purple, name path=three] coordinates {(378,0)(378,9.2)};
            \addplot[color=purple] coordinates {(90, 7.25)} node[] {(a)};
            \addplot[color=purple] coordinates {(289, 7.25)} node[] {(b)};
            \addplot[color=purple] coordinates {(468, 7.25)} node[] {(c)};
        \end{axis}
        \begin{axis}[
            at={(.49\columnwidth,2.3cm)},
            ylabel={$RPE(t)$ [m]},
            xticklabels = {},
            xmin=0, xmax=558,
            ymin=0, ymax=1.2,
            ylabel style={yshift=-3mm},
            xmajorgrids=true,
            ymajorgrids=true,
            minor tick num=4,
            xminorgrids=true,
            yminorgrids=true,
            minor grid style=dotted,
            height=3.5cm,
            width=.5\columnwidth,
            unbounded coords=jump
        ]
            \addplot[line width=0.5pt,solid,color=blue, join=round, each nth point=10] table[x=time, y=rpe_trans, col sep=comma] {data/odom_eval.csv};
            \addplot[thick,purple, name path=three] coordinates {(180,0)(180,1.2)};
            \addplot[thick,purple, name path=three] coordinates {(378,0)(378,1.2)};
            \addplot[color=purple] coordinates {(90, 1)} node[] {(a)};
            \addplot[color=purple] coordinates {(289, 1)} node[] {(b)};
            \addplot[color=purple] coordinates {(468, 1)} node[] {(c)};
        \end{axis}
    \end{tikzpicture}
    \caption{INS RPE and attitude error relative to the \textit{Qualisys} motion tracking. Purple lines separate the three sequences.}
    \label{fig:odom_eval}
\end{figure}

\begin{table}[b]
    \centering

    \begin{tabular}{|c|c||c|c|c|c|c|}
        \hline
        \multicolumn{2}{|c||}{Seq.} & $e_{roll}$ [deg] & $e_{pitch}$ [deg] & $e_{yaw}$ [deg] & RPE [m] \\
        \hline
        \hline
         \multirow{2}{*}{(a)}   & Mean & 0.334 & 0.372 & 0.463 & 0.002 \\
                                    & STD & 0.228 & 0.262 & 0.364 & 0.002 \\
        \hline
        \multirow{2}{*}{(b)}     & Mean & 12.459 & 11.627 & 2.772 & 0.037 \\
                                    & STD & 8.853 & 9.151 & 19.776 & 0.115 \\
        \hline
        \multirow{2}{*}{(c)}    & Mean & 0.352 & 0.367 & 8.129 & 0.002 \\
                                    & STD & 0.303 & 0.227 & 1.304 & 0.002 \\
        \hline
    \end{tabular}

    \caption{INS attitude error and RPE for each sequence.}
    \label{tab:odom_eval}
\end{table}

\subsubsection{INS Drift Evaluation}\label{section:eval:odom}

As the INS poses are used without correction during back-projection, we estimate the drift accumulated during the sonar rotation time window. To do so, the robot is tracked in the test tank using the \textit{Qualisys} motion tracking system, performing the following scenario: (a) The robot remains stationary using the cascaded PID controller. (b) The robot is moved in the tank at an average speed of $0.35$ m/s, and (c) The robot remains stationary. Each of these sequences lasts 3 minutes. Sequences (a) and (c) illustrate the acquisition of sub-maps where the robot holds its position during sonar rotation. Sequence (b) illustrates the motion phase between two sub-map acquisitions. For each sequence, the INS roll, pitch, yaw, and relative pose error (RPE) are evaluated using the \textit{Qualisys} as ground truth. We chose RPE, as it indicates the accumulation of drift rather than the absolute error. These errors and STDs are reported in Table \ref{tab:odom_eval}, and Fig. \ref{fig:odom_eval} shows the evolution of the errors over time. We observe that when the robot holds position in sequences (a) and (c), the errors and STD on roll and pitch are very low, less than 0.4 degrees, with an average RPE and STD at 0.002m, indicating good INS accuracy when the robot is holding position and therefore during sub-map acquisition. However, when the robot is moving in sequence (b), the errors are much larger with wide variation. Furthermore, roll and pitch errors do not accumulate drift after sequence (b). In fact, during sequence (c), roll and pitch errors return to levels similar to those seen in sequence (a). Nevertheless, there is a significant yaw drift during sequence (c) due to the movement in sequence (b). However, this drift is constant with little variation after convergence and can therefore be corrected after the sub-map creation during registration. Moreover when the robot remains stationary, the drift is proportional to the time elapsed at a rate of $5cm$ per minute. As the sub-map acquisition time is $15s$, an INS drift of $1.25cm$ is expected during sonar rotation, which is smaller than the voxel size.

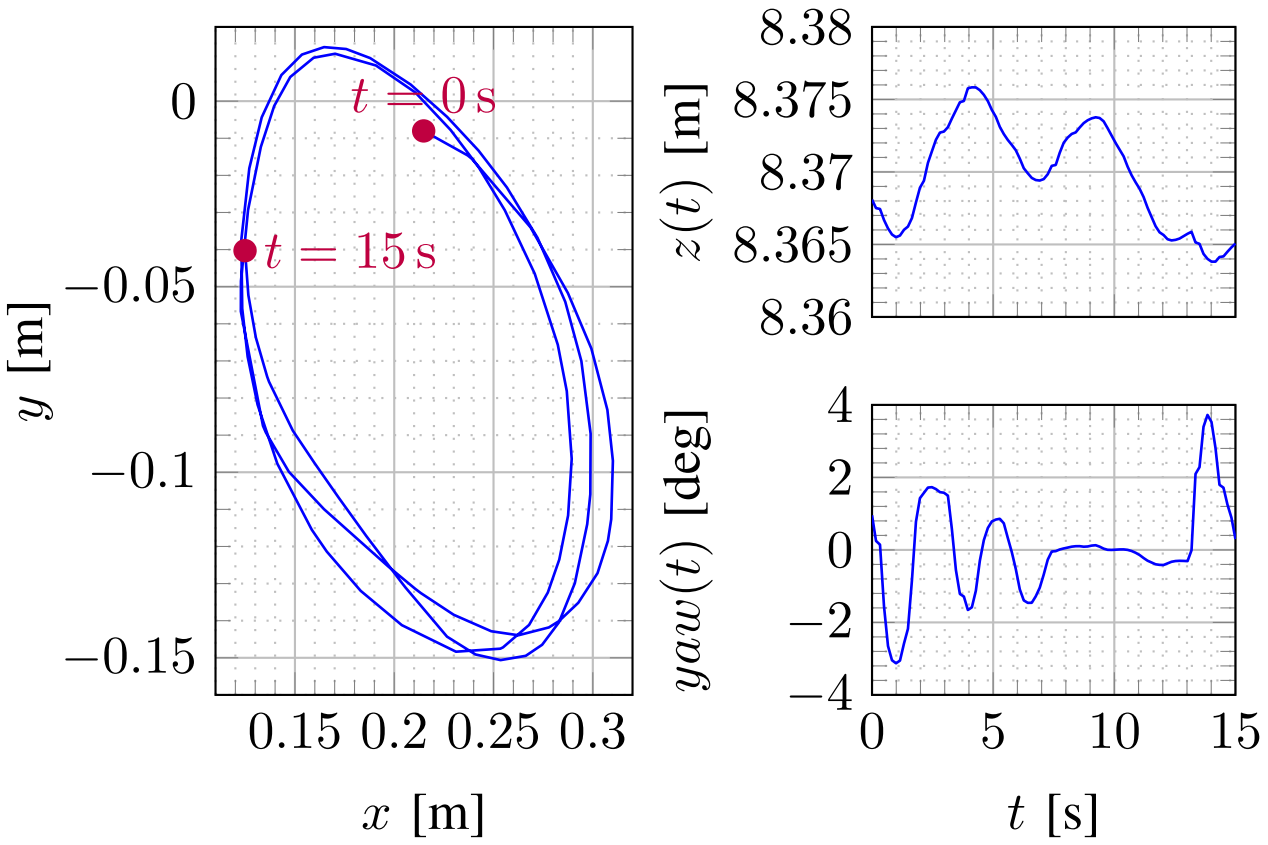
\begin{figure}[b]
    \centering
    \begin{tikzpicture}
    \begin{axis}[
        at={(-0.2,0)},
        ylabel={$y$ [m]},
        xlabel={$x$ [m]},
        xmin=0.11, xmax=0.32,
        ymin=-0.16, ymax=0.02,
        legend pos=north west,
        xmajorgrids=true,
        ymajorgrids=true,
        minor tick num=4,
        xminorgrids=true,
        yminorgrids=true,
        minor grid style=dotted,
        width=.49\columnwidth,
        height=6cm,
        unbounded coords=jump,
        xticklabel style={/pgf/number format/fixed,/pgf/number format/precision=2},
        yticklabel style={/pgf/number format/fixed,/pgf/number format/precision=2}
    ]
        \addplot[line width=0.5pt,solid,color=blue, join=round] table[x=x, y=y, col sep=comma] {data/oscilation.csv};

        \addplot[only marks, mark=*, color=purple]
        coordinates {(0.214826,-0.008023)}
        node[above] {$t=0\,\mathrm{s}$};
        
        \addplot[only marks, mark=*, color=purple]
        coordinates {(0.124859, -0.040292)}
        node[right] {$t=15\,\mathrm{s}$};
    \end{axis}
    \begin{axis}[
        at={(0.49\columnwidth,0)},
        ylabel={$yaw(t)$ [deg]},
        xlabel={$t$ [s]},
        xmin=0, xmax=15,
        ymin=-4, ymax=4,
        legend pos=north west,
        xmajorgrids=true,
        ymajorgrids=true,
        minor tick num=4,
        xminorgrids=true,
        yminorgrids=true,
        minor grid style=dotted,
        width=.45\columnwidth,
        height=3.5cm,
        unbounded coords=jump
    ]
        \addplot[line width=0.5pt,solid,color=blue, join=round] table[x=t, y=yaw, col sep=comma] {data/oscilation.csv};
    \end{axis}
    
    \begin{axis}[
        at={(0.49\columnwidth,2.5cm)},
        ylabel={$z(t)$ [m]},
        xticklabels = {},
        xmin=0, xmax=15,
        ymin=8.36, ymax=8.38,
        legend pos=north west,
        xmajorgrids=true,
        ymajorgrids=true,
        minor tick num=4,
        xminorgrids=true,
        yminorgrids=true,
        minor grid style=dotted,
        width=.45\columnwidth,
        height=3.5cm,
        unbounded coords=jump,
        xticklabel style={/pgf/number format/fixed,/pgf/number format/precision=3},
        yticklabel style={/pgf/number format/fixed,/pgf/number format/precision=3}
    ]
        \addplot[line width=0.5pt,solid,color=blue, join=round] table[x=t, y=z, col sep=comma] {data/oscilation.csv};
    \end{axis}
\end{tikzpicture}
    \caption{Robot trajectory during sub-map acquisition. The robot oscillates deliberately in order to evaluate the robustness of the sub-map reconstruction to external disturbances.}
    \label{fig:eval:motion:graph}
\end{figure}

\subsubsection{Impact Of Vehicle Motion During Sub-map Acquisition}

\begin{figure}[t]
    \centering
    \begin{subfigure}{0.32\columnwidth}
        \includegraphics[width=\textwidth]{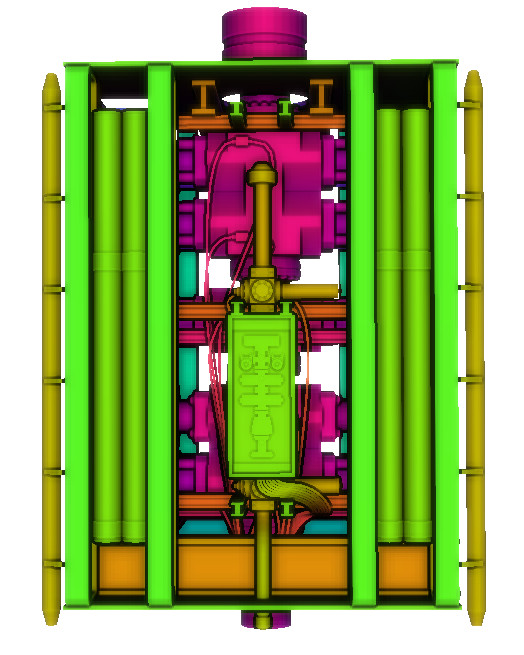}
        \caption{Reference}
    \end{subfigure}
    \begin{subfigure}{0.32\columnwidth}
        \includegraphics[width=\textwidth]{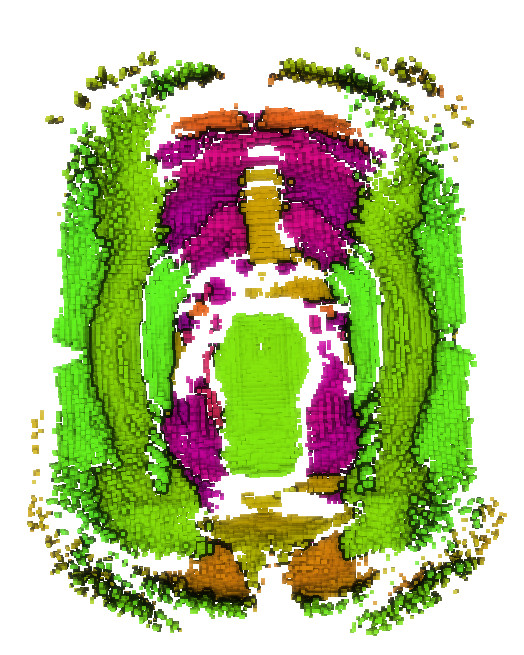}
        \caption{Station keeping}
    \end{subfigure}
    \begin{subfigure}{0.32\columnwidth}
        \includegraphics[width=\textwidth]{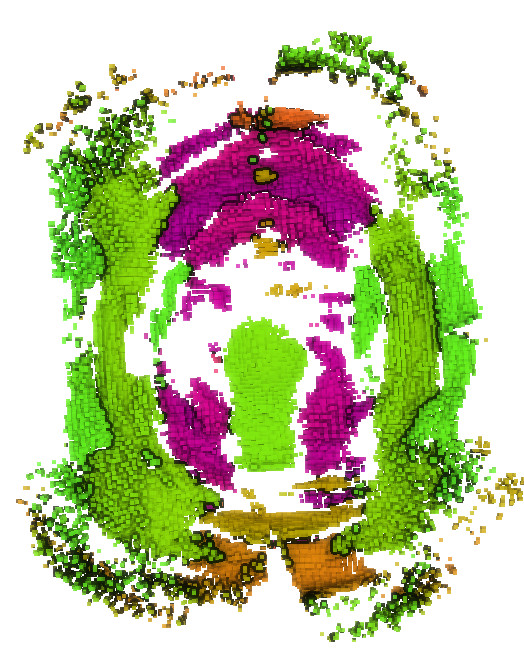}
        \caption{Oscillating}
    \end{subfigure}
    \caption{Single sub-map reconstruction of an oil blowout preventer in simulation. Reconstruction (b) has been acquired while station keeping, and reconstruction (c) has been acquired with the robot oscillating as shown in Fig. \ref{fig:eval:motion:graph}. The colour indicates the depth.}
    \label{fig:eval:motion:rec}
    \vspace{3mm}
    {\footnotesize
    \begin{tabular}{|c||c|c|}
    \hline
    Sequence                    & Station Keeping & Oscillating \\
    \hline
    \hline
        Mean Distance [m]  &  $0.038$ & $0.041$ \\
        Distance STD [m]  &  $0.035$ & $0.043$ \\
    \hline
        Chamfer Distance [m]  &  $0.331$ & $0.341$ \\
    \hline
    \end{tabular}}
    \captionof{table}{Mean Distance to reference mesh and Chamfer distance of the single sub-map reconstruction shown in Fig. \ref{fig:eval:motion:rec}. The sub-map acquisition has been performed while station keeping and with the robot oscillating.}
    \label{tab:eval:oscillation}
\end{figure}

\begin{table}[b]
    \centering

    \begin{tabular}{|c||c|c|c|c|c|}
    \hline
         Voxel Size [m]&  $0.03$ & $0.04$ & $0.06$ & $0.08$ & $0.1$ \\
    \hline
    \hline
         Mean Distance [m]& $0.037$ & $0.034$ & $0.046$ & $0.057$ & $0.056$\\
         Distance STD [m] & $0.035$ & $0.034$ & $0.045$ & $0.053$ & $0.055$\\
    \hline
         Chamfer Distance [m]& $0.327$ & $0.329$ & $0.388$ & $0.344$ & $0.349$\\
    \hline
    \end{tabular}
    \caption{Mean Distance to reference mesh and Chamfer distance of single sub-map reconstruction depending on the voxel size. The robot was observing the oil blowout preventer, reconstructions shown on Fig. \ref{fig:eval:single:voxel_size}.}
    \label{tab:eval:single:voxel_size}
\end{table}

\begin{figure*}
    \centering
    \begin{subfigure}[b]{0.32\columnwidth}
        \includegraphics[width=\textwidth]{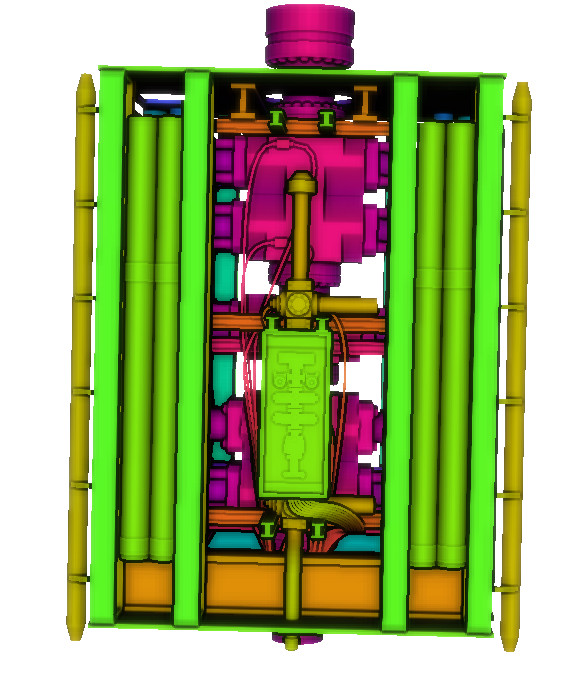}
        \caption{Reference}
    \end{subfigure}
    \begin{subfigure}[b]{0.32\columnwidth}
        \includegraphics[width=\textwidth]{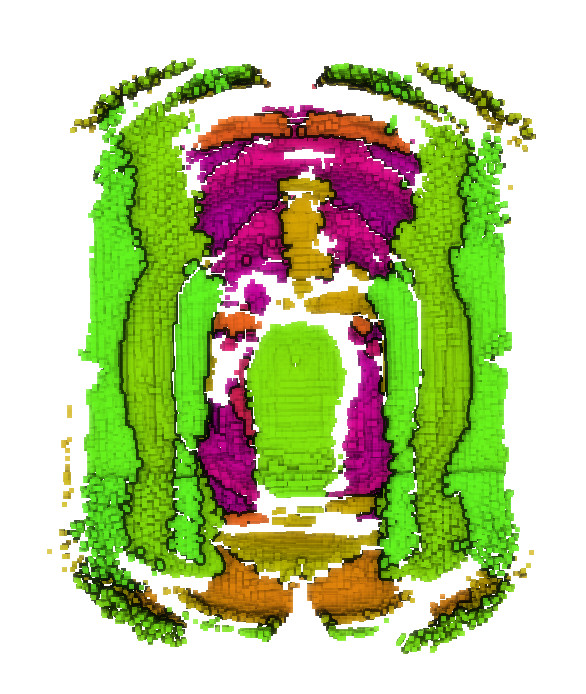}
        \caption{3cm}
    \end{subfigure}
    \begin{subfigure}[b]{0.32\columnwidth}
        \includegraphics[width=\textwidth]{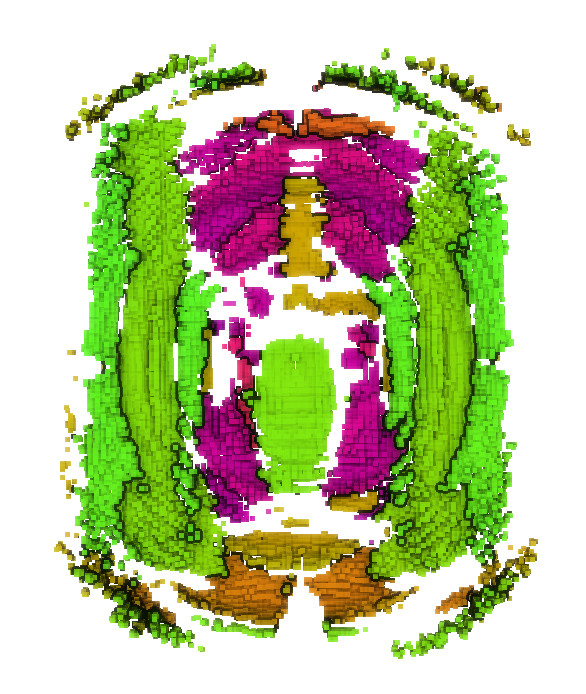}
        \caption{4cm}
    \end{subfigure}
    \begin{subfigure}[b]{0.32\columnwidth}
        \includegraphics[width=\textwidth]{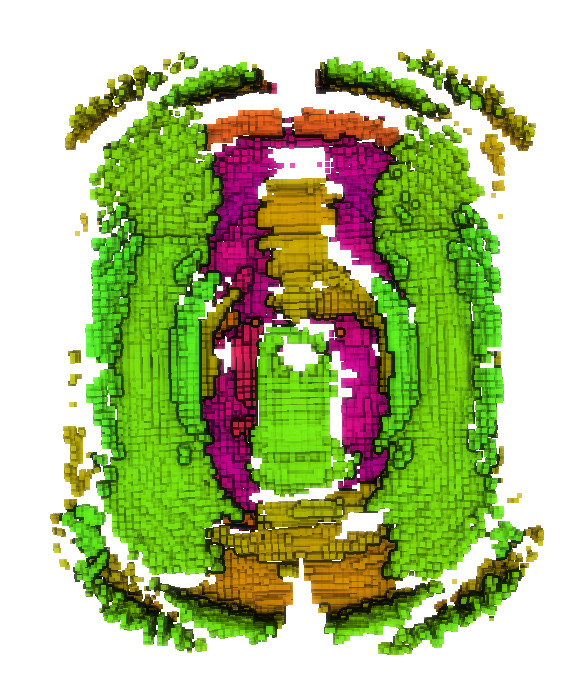}
        \caption{6cm}
    \end{subfigure}
    \begin{subfigure}[b]{0.32\columnwidth}
        \includegraphics[width=\textwidth]{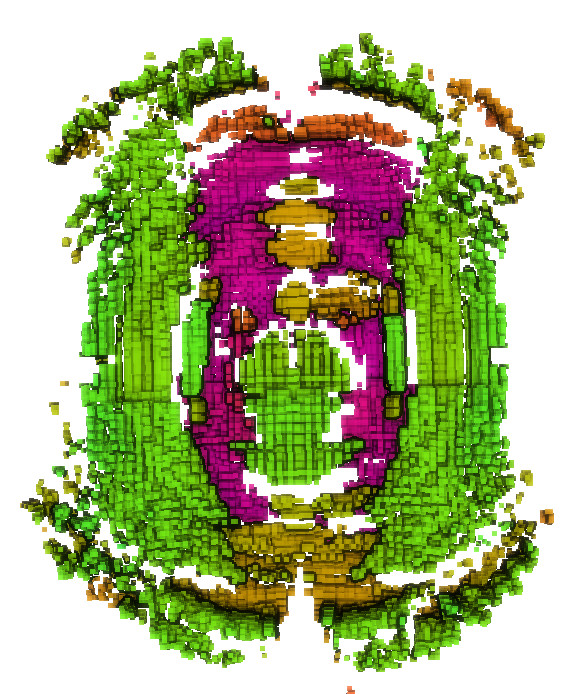}
        \caption{8cm}
    \end{subfigure}
    \begin{subfigure}[b]{0.32\columnwidth}
        \includegraphics[width=\textwidth]{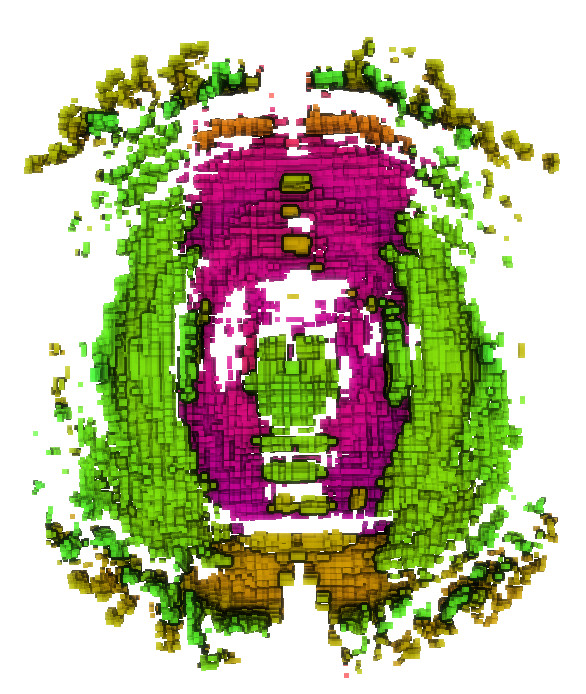}
        \caption{10cm}
    \end{subfigure}
    \caption{Single sub-map reconstructions of a simulated oil blowout preventer for different voxel sizes. Colour indicates depth.}
    \label{fig:eval:single:voxel_size}
\end{figure*}

\begin{figure*}
    \centering
    \begin{subfigure}[b]{0.32\columnwidth}
        \includegraphics[width=\textwidth]{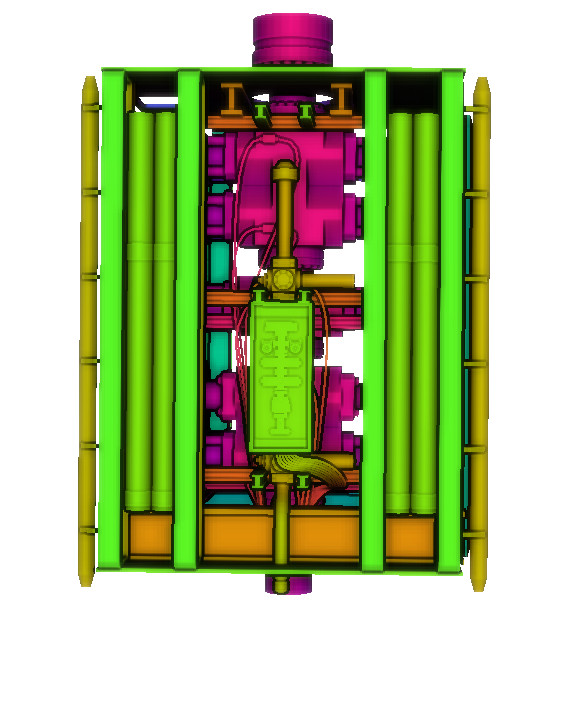}
        \caption{Reference}
    \end{subfigure}
    \begin{subfigure}[b]{0.32\columnwidth}
        \includegraphics[width=\textwidth]{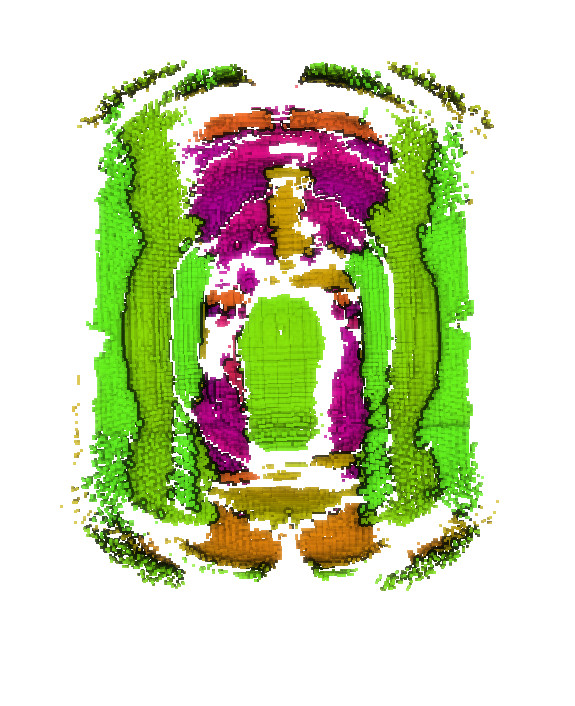}
        \caption{5m}
    \end{subfigure}
    \begin{subfigure}[b]{0.32\columnwidth}
        \includegraphics[width=\textwidth]{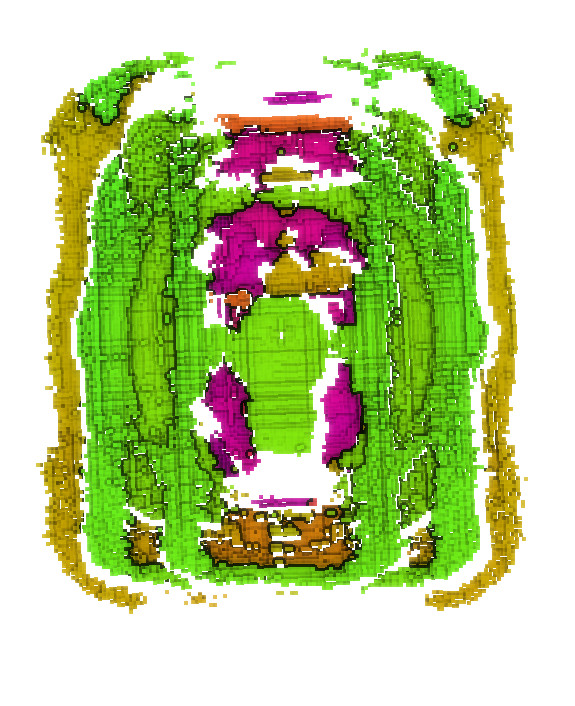}
        \caption{7.5m}
    \end{subfigure}
    \begin{subfigure}[b]{0.32\columnwidth}
        \includegraphics[width=\textwidth]{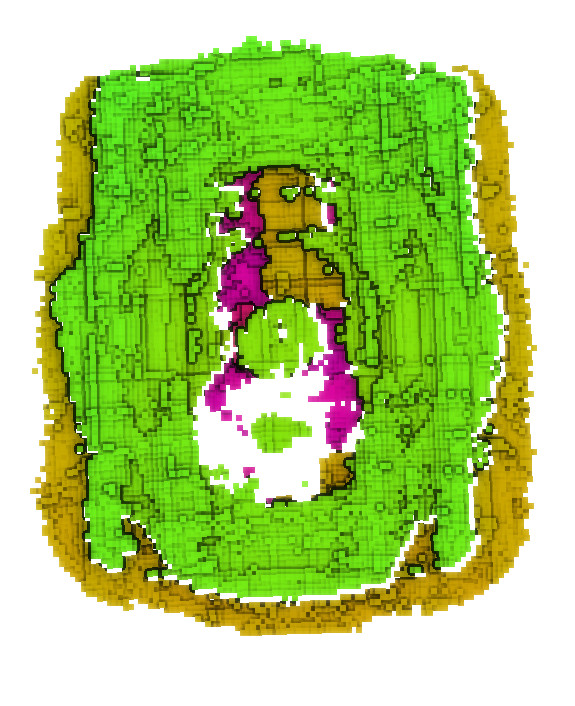}
        \caption{10m}
    \end{subfigure}
    \begin{subfigure}[b]{0.32\columnwidth}
        \includegraphics[width=\textwidth]{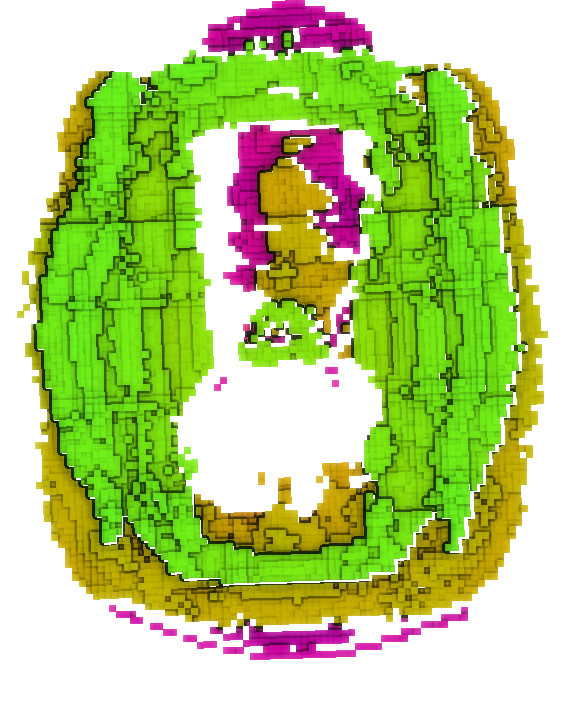}
        \caption{12.5m}
    \end{subfigure}
    \begin{subfigure}[b]{0.32\columnwidth}
        \includegraphics[width=\textwidth]{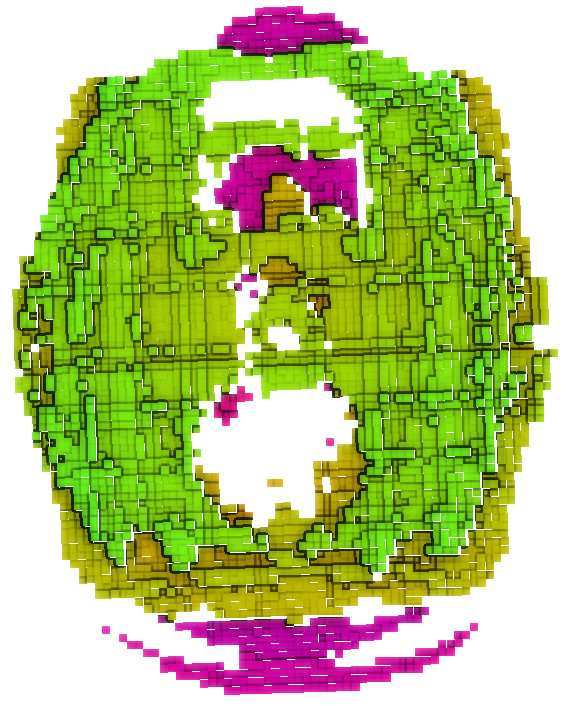}
        \caption{15m}
    \end{subfigure}
    \caption{Single sub-map reconstruction of an oil blowout preventer in simulation using different sonar operating range. The colour indicates the depth.}
    \label{fig:eval:range}
\end{figure*}

During the sub-map acquisition, the robot is never perfectly stationary, and these undesirable movements could impact the quality of the reconstruction. We evaluate their impact in simulation by capturing two sub-maps facing the oil blowout preventer shown in Fig. \ref{fig:eval:env:os} at the same distance. During the acquisition of the first sub-map, the robot was kept stationary, while during the second sub-map, the robot oscillated on the x, y, z, and yaw axes to simulate external disturbances, as shown in Fig. \ref{fig:eval:motion:graph}. As the back-projection algorithm uses INS data, these disturbances are taken into account.

Fig. \ref{fig:eval:motion:rec} shows the generated reconstruction, the voxel size used for those reconstructions is $0.035$m and the sonar range was set to $5$m. In addition the reconstruction mean distance and STD to the reference mesh and Chamfer distance are shown in Table \ref{tab:eval:oscillation}. Note that the Chamfer distance is important since only one sub-map was recorded, meaning that only a small part of the oil blowout preventer was observed. This metric nevertheless assesses the degree of completeness of the sub-map. Even if the robot is oscillating, the generated reconstruction is still correct, although less complete. This is due to the filter introduced in Sec. \ref{section:volume_filtering}. Since the robot oscillates, certain voxels are not sufficiently constrained during back-projection and are therefore filtered out.

\subsubsection{Impact Of Voxel Size On Reconstructed Volume}

We assess how the voxel size used during the back-projection affects the quality of a single sub-map reconstruction. The experiment is performed in simulation observing the oil blowout preventer. A sub-map is acquired using a fixed sonar range of 5m and subsequently reconstructed with different voxel sizes. Figure \ref{fig:eval:single:voxel_size} illustrates the resulting reconstructions, while Table \ref{tab:eval:single:voxel_size} reports the mean and standard deviation of the distance to the reference mesh, together with the Chamfer distance, for each voxel size. The results show that both the mean error and the Chamfer distance generally increase with the voxel size, indicating that larger voxels degrade the accuracy of the reconstructed geometry.

\subsubsection{Impact Of Sonar Operating Range}
\begin{table}[t]
    \centering

    \begin{tabular}{|c||c|c|c|c|c|}
    \hline
         Sonar Range [m]&  $5$ & $7.5$ & $10$ & $12.5$ & $15$\\
         Voxel Size [m]&  $0.03$ & $0.04$ & $0.05$ & $0.06$ & $0.07$\\
    \hline
    \hline
         Mean Distance [m]& $0.037$ & $0.059$ & $0.104$ & $0.115$ & $0.161$ \\
         Distance STD [m] & $0.034$ & $0.062$ & $0.096$ & $0.121$ & $0.181$ \\
    \hline
         Chamfer Distance [m]& $0.326$ & $0.363$ & $0.441$ & $0.454$ & $0.476$ \\
    \hline
    \end{tabular}
    \caption{Mean Distance to reference mesh and Chamfer distance of single sub-map reconstruction depending on the sonar operating range, observing the oil blowout preventer.}
    \label{tab:eval:range}
\end{table}
We evaluate the reconstruction quality of a single sub-map as a function of the distance to the observed object. In simulation, the oil blowout preventer is placed at different ranges while remaining at the limit of the sonar field of view. For each experiment, we select the smallest voxel size that allows the sub-map to be processed on our GPU. Figure \ref{fig:eval:range} presents the resulting reconstructions, and Table \ref{tab:eval:range} reports the mean and standard deviation of the distance to the reference mesh, together with the Chamfer distance, for each operating range. The results show that both the mean error and the Chamfer distance increase approximately linearly with range. As visible in Figure \ref{fig:eval:range}, reconstructions become progressively smoother at larger ranges, with fine-scale features disappearing. This effect is partly explained by the increase in voxel size required at longer ranges, and partly by the loss of measurement precision inherent to the sonar geometry: since the azimuth sampling is constant while range increases, the effective spatial resolution decreases with distance, reducing reconstruction accuracy.

\subsubsection{{Comparison with \textit{StereoSonar} }}
\label{sec:eval:single:ss}
{ROLLER was compared in simulation against the StereoSonar method of McConnell et al. \cite{mcconnell2020fusing} on the oil blowout preventer and cliff environments shown in Fig.~\ref{fig:eval:env}, representing discontinuous and continuous scenes, respectively. ROLLER reconstructs the scene from a full sonar rotation, whereas StereoSonar uses a single synchronised pair of orthogonal sonar images. This comparison is limited to simulation because StereoSonar requires two imaging sonars rigidly mounted at a fixed 90\degree{} with time-synchronised acquisition, a configuration our vehicle does not carry; our field datasets, recorded with a single sonar, cannot be reprocessed to produce such image pairs. In both experiments, the sonar range was set to $6.5\,\mathrm{m}$, with a horizontal FOV of 120\degree and a vertical FOV of 20\degree.}

\begin{figure}
    \centering
    \begin{subfigure}{\columnwidth}
    \centering
        \begin{tabular}{ c c c c }
            \rotatebox{90}{\parbox{2.5cm}{{\centering\footnotesize Front View}}} &
             \includegraphics[height=2.5cm]{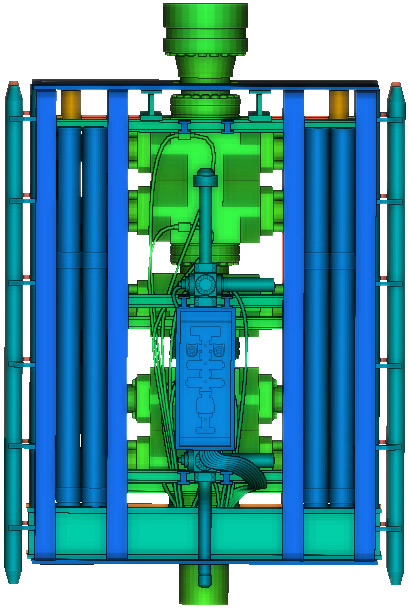} &
             \includegraphics[height=2.5cm]{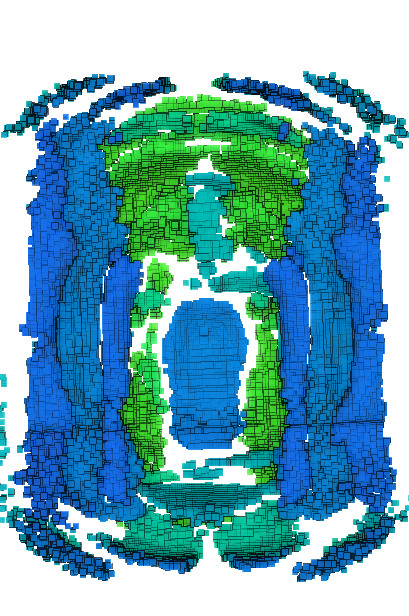} &
             \includegraphics[height=2.5cm]{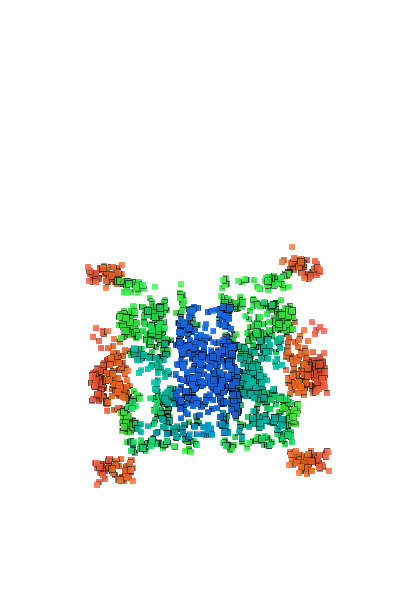} \\

            \rotatebox{90}{\parbox{2.5cm}{{\centering\footnotesize Side View}}} &
             \includegraphics[height=2.5cm]{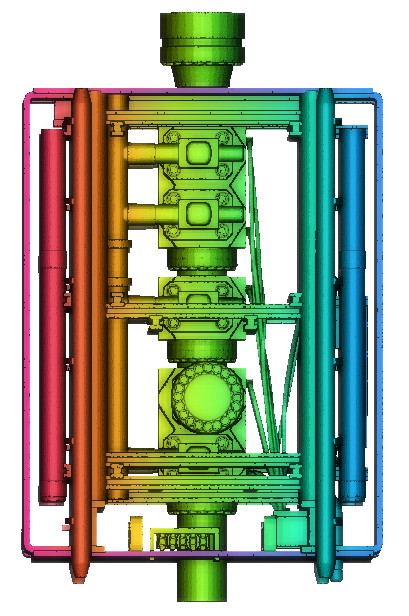} &
             \includegraphics[height=2.5cm]{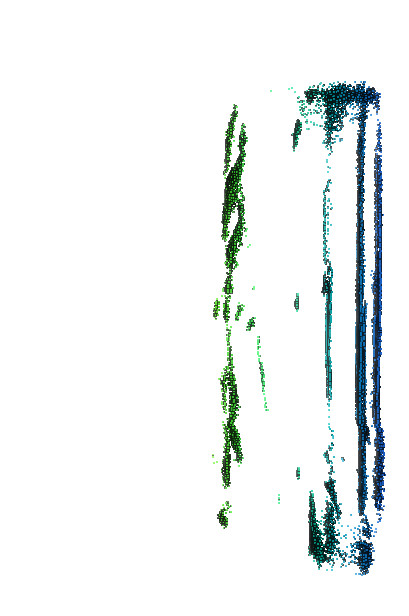} &
             \includegraphics[height=2.5cm]{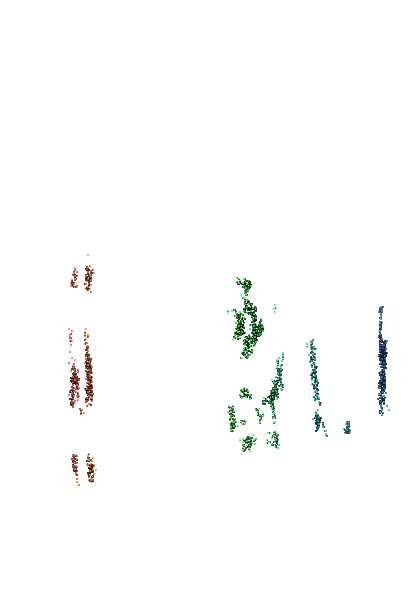} \\
             & \footnotesize {Ground Truth} & \footnotesize {ROLLER} & \footnotesize {StereoSonar}\\
        \end{tabular}
        \caption{{Oil Blowout Preventer Simulation. The colour indicate depth.}}
    \end{subfigure}
    \begin{subfigure}{\columnwidth}
    \centering
        \begin{tabular}{ c c }
            \includegraphics[width=.35\columnwidth]{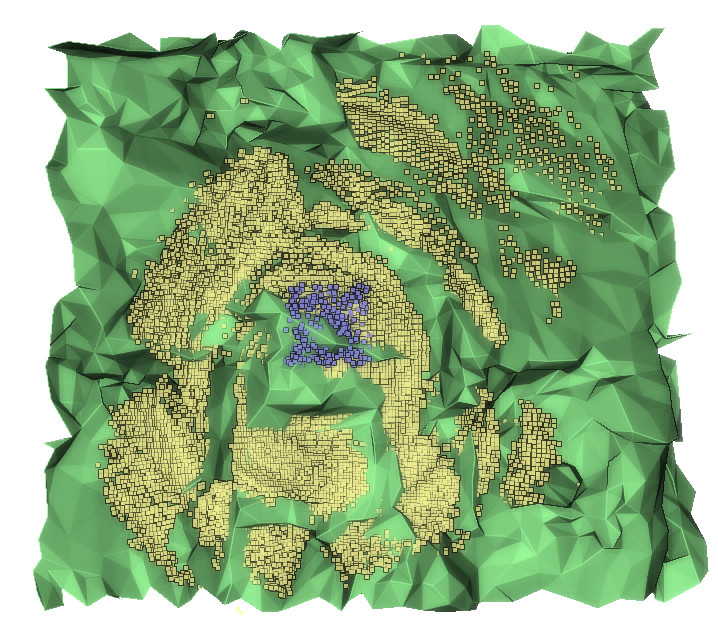} &
            \includegraphics[width=.35\columnwidth]{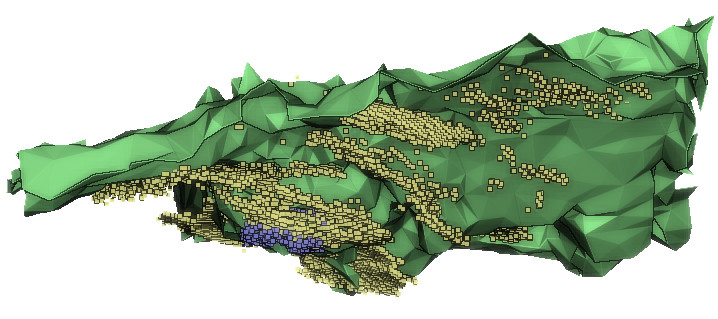} \\
            \footnotesize {Front view} & \footnotesize {Top view} \\
        \end{tabular}
        \caption{{Cliff simulation. Ground truth is shown in green, ROLLER in yellow, and StereoSonar in blue.}}
    \end{subfigure}
    \caption{{Simulated single sub-map reconstructions generated by ROLLER and StereoSonar.
    }}
    \label{fig:eval:stereo_sonar}
\end{figure}

{The resulting reconstructions are shown in Fig.~\ref{fig:eval:stereo_sonar}, and the quantitative results are reported in Table~\ref{tab:eval:stereo_sonar}. StereoSonar only reconstructs the intersection of the two sonar FOV, producing a narrow $20\degree \times 20\degree$ fan-shaped region. In contrast, ROLLER combines measurements acquired over a full rotation to reconstruct a much wider 120\degree cone-shaped field of view. This larger coverage explains the lower Chamfer distance obtained by ROLLER in both environments.}

{For the oil blowout preventer, ROLLER also achieves substantially lower reconstruction error, with an $e_{map}$ more than three times smaller than StereoSonar. In the cliff environment, both methods achieve similar local accuracy, but ROLLER still provides much more complete reconstruction. Overall, ROLLER preserves reconstruction accuracy while significantly increasing the field of view compared with StereoSonar.}

\subsection{SLAM Pipeline Evaluation}
We evaluate ROLLER SLAM performance in four different environments: (a) simulation of an underwater cliff, (b) simulation of an oil blowout preventer, (c) a water tank, and (d) a water-filled quarry. Figure~\ref{fig:eval:env} shows these environments, from which 6 SLAM scenarios were evaluated:

\begin{table}[t]
    \centering
    {
    \begin{tabular}{|c|c|c|c|c|}
         \hline
         & \multicolumn{2}{|c|}{Oil Blowout Preventer} & \multicolumn{2}{|c|}{Cliff} \\
         \cline{2-5}
         & ROLLER & StereoSonar & ROLLER & StereoSonar \\
         \hline
         \hline
         $e_{map}$ [m]& \textbf{0.032} & 0.114 & 0.077 & \textbf{0.070} \\
         $e_{map,STD}$ [m]& \textbf{0.035} & 0.069 & 0.066 & \textbf{0.059} \\
         \hline
         $e_{chamfer}$ [m]& \textbf{0.332} & 0.519 & \textbf{0.164} & 0.792 \\
         \hline
    \end{tabular}
    }
    \caption{{Mean Distance to reference mesh and Chamfer distance of single sub-map reconstruction using ROLLER and the StereoSonar (smallest in bold).}}
    \label{tab:eval:stereo_sonar}
\end{table}

\begin{table*}[t]
    \centering
    \begin{tabular}{|c||c|c|c|c|c|c|c|}
     \hline
     & Trajectory & Map & Distance & Sonar & Horizontal & Vertical & Voxel size \\
      & reference & reference & travelled [m] & range [m] & FOV [$^\circ$] & FOV [$^\circ$] & [m]\\
     \hline
     \hline
     \textit{Quarry short range (QS)}&  SFM & SFM & 50.4 & 4 & 120 & 12 & 0.025\\
     \hline
     \textit{Quarry long range (QL)}& \ding{55} & SFM & 63.25 & 6 & 120 & 12 & 0.035\\
     \hline
     \textit{Test tank (TT)}&  Qualisys & SFM & 4.65 & 6 & 120 & 12 & 0.035\\
     \hline
     \textit{Full test tank (FTT)}&  \ding{55} & SFM & 5.19 & 7 & 120 & 12 & 0.035 \\
     \hline
     \textit{Cliff simulation (CS)}&  Simulation & Simulation & 387.4 & 6.5 & 120 & 20 & 0.035 \\
     \hline
     \textit{Oil simulation (OS)}&  Simulation & Simulation & 35.4 & 6.5 & 120 & 20 & 0.035 \\
     \hline
    \end{tabular}
    \caption{Summary of experiments carried out, containing the total distance travelled, the method used to obtain reference for map and trajectory, as well as the sonar range, field of view, and voxel size used during the experiments.}
    \label{tab:experiments}
\end{table*}

(i) \textit{Cliff simulation (CS)}: during this experiment, the robot travelled 387.4m and recorded 286 sub-maps showing long-range underwater SLAM. The robot follows a lawnmower-type trajectory in simulation. Ground truth references for the map and trajectory are known thanks to the simulation.

(ii) \textit{Oil simulation (OS)}: this experiment consists of the observation of an oil blowout preventer demonstrating ROLLER's ability to reconstruct concave, complex and discontinuous objects. The observation is carried out by following a circular trajectory around the blowout preventer. The radius of the trajectory is 5 m, and the robot is oriented toward the center of the circle for each observation. The experiment is carried out in simulation, so ground truth references for the map and trajectory are known.

(iii) \textit{Quarry short range (QS)}: this experiment consists of the observation of a water-filled quarry
demonstrating ROLLER's ability to reconstruct complex and continuous surfaces. This observation is conducted at a short range to ensure optimal camera visibility and consists of 132 sub-maps during a 2-hour mission. As the survey was conducted at a short range and with excellent camera visibility, we estimated a map and reference trajectory using the camera images and photogrammetry. We will therefore use the photogrammetry map and trajectory as ground truth to evaluate this experiment.

(iv) \textit{Quarry long range (QL)}: this experiment is similar to the previous one, but is carried out at a greater range. This experiment demonstrates ROLLER's ability to generate large maps (approximately 20m by 10m) in a complex environment. It consists of 123 sub-maps during a 2-hour mission. Given that the inspection is carried out at a significant range, the camera's visibility was not sufficient to perform photogrammetry. We therefore mapped the same area of the quarry during a second run, ensuring good camera visibility to obtain a ground truth reference map for the evaluation of ROLLER. Since the photogrammetry comes from a different run, the trajectory cannot be evaluated for this experiment.

(v) \textit{Test tank (TT)}: this experiment consists of inspecting the metal structure inside our reinforced-concrete test tank. As discussed in Sec.~\ref{section:eval:single:acc}, the tank's rectangular geometry causes strong multipath effects (Fig.~\ref{fig:0deg_90deg}), and the plastic part above the structure (Fig.~\ref{fig:eval:env:tank}) is a poor acoustic reflector. The reinforced concrete also causes significant compass instability, making this a difficult environment for sonar SLAM. The reference trajectory was obtained with the \textit{Qualisys} motion tracking system, and the reference map by SfM during a different run mapping the entire tank.

(vi) \textit{Full test tank (FTT)}: this experiment is similar to the previous one; however, a larger part of the tank's structure was observed and at a longer distance, meaning that the robot was outside the motion tracking system's field of view. The trajectory was therefore not evaluated.

Table~\ref{tab:experiments} summarises these experiments, including the distance travelled, the source of the map and trajectory references, and the sonar configuration and voxel size used.

{Additionally, we compare ROLLER SLAM pipeline with the StereoSonar. To do so, the point cloud generated by the StereoSonar is used as input for InsSo3D \cite{archieri2026insso3dinertialnavigation3d} together with the odometry. InsSo3D uses a backend similar to the one described here, but it is adapted for high-frequency sensors (such as the StereoSonar) thanks to its distinct frontend. This comparison was run on the \textit{Oil simulation (OS)} and \textit{Cliff simulation (CS)} scenarios, allowing the StereoSonar + InsSo3D trajectory and map outputs to be evaluated with the same references and metrics used for ROLLER.}

\subsubsection{Localization and 3D Reconstruction Accuracy}

As the INS, {the StereoSonar} and ROLLER coordinate systems are different from the reference coordinate system, we first put all trajectories in the same coordinate system with a common origin. Then the absolute position error $APE(i)$ with respect to the reference is computed for each sub-map. For each trajectory, we also compute the root-mean-square (RMS) and standard deviation (STD) of the APE, denoted $APE_{RMS}$ and $APE_{STD}$. Second, the consistency of ROLLER's output trajectories is evaluated: using the evo Python library, ROLLER's trajectories are aligned to the references using a scale fixed variant of Umeyama alignment \cite{Umeyama1991} and the RMS and STD of the resulting absolute position error, $APE_{RMS,align}$ and $APE_{STD,align}$, are computed. The alignment is rigid and only estimates translation and rotation. Scale is not a free parameter of the system, since it is measured by the DVL. The alignment removes a rigid-body offset, such as the arbitrary origin and heading of the INS frame, but it doesn't absorb drift, which accumulates along the trajectory and deforms it non-rigidly. $APE_{align}$ therefore reflects the local, shape-wise consistency of the trajectory with the reference. The unaligned $APE$ is ROLLER's absolute localisation accuracy, i.e. the position error with respect to the reference, with both trajectories anchored only at a common starting position.

Finally, we evaluate the output 3D reconstructions in CloudCompare using the mean distance to the reference mesh $e_{map}$ and its standard deviation $e_{map}^{STD}$ after alignment. This alignment is initialised manually and refined using rigid ICP registration, optimising only translation and rotation. The scale remains fixed, as it is known from the simulator or established from the stereo camera baseline for SfM references. In addition, we also compute the Chamfer distance to the reference mesh $e^{chamfer}_{map}$ after cropping non overlapping region. This cropping is necessary because the reference maps were obtained during different runs using SfM or simulation data. The maps therefore do not cover only the same region, and using the Chamfer distance without cropping beforehand would not accurately reflect the error.
Trajectory alignment, map alignment, and overlap cropping serve only for evaluation and are not fed back into SLAM.

\newcommand{\mapimg}[1]{%
  \includegraphics[
    height=2.0cm,
    width=.5\linewidth,
    keepaspectratio
  ]{#1}%
}

\newcommand{\vlabel}[1]{%
  \rotatebox{90}{%
    \parbox{2.0cm}{\centering\footnotesize #1}%
  }%
}

\begin{figure*}[]
    \centering
    \setlength{\tabcolsep}{2pt}

    \begin{subfigure}{.49\linewidth}
        \centering
        \begin{tabular}{@{}c cc@{}}
            \vlabel{ROLLER} &
                \mapimg{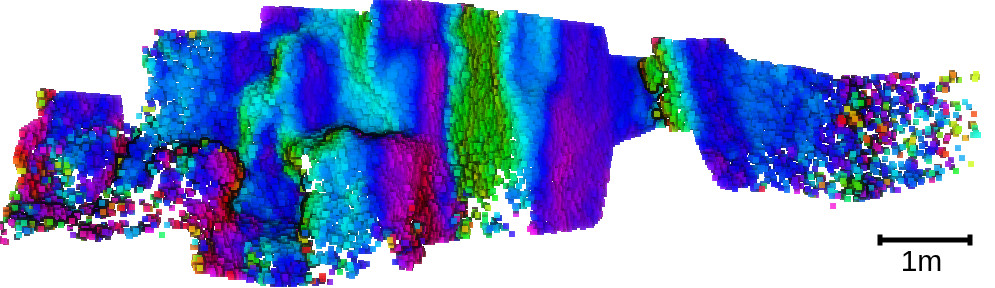} &
                \mapimg{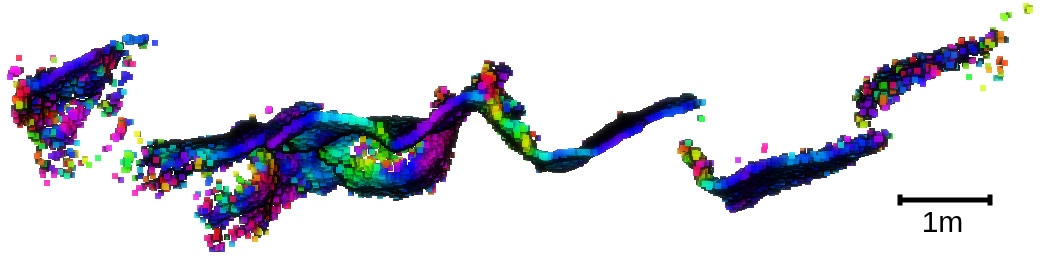}   \\
            \vlabel{SFM} &
                \mapimg{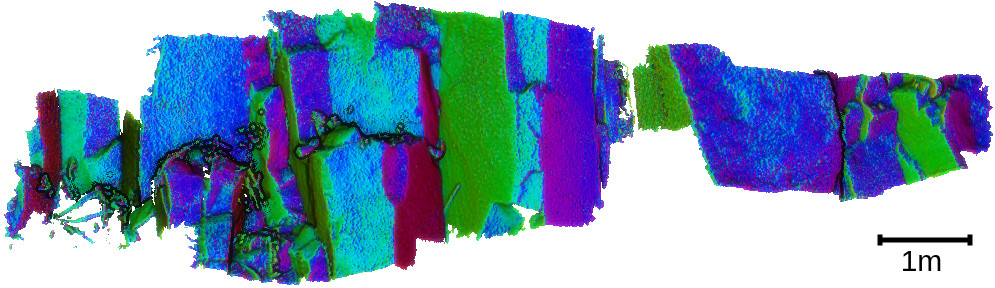} &
                \mapimg{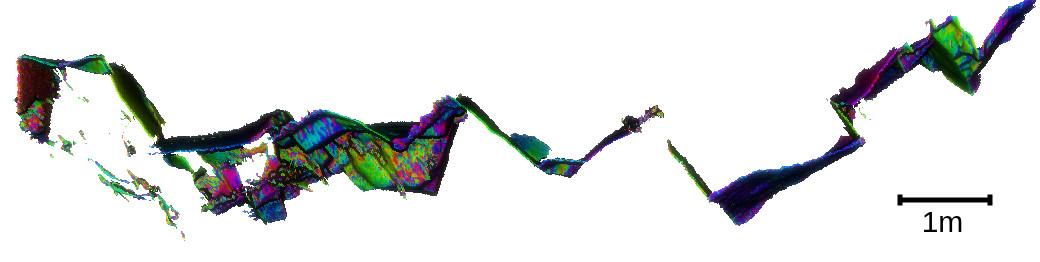}   \\
            & Front view & Top view \\
        \end{tabular}

        \caption{\textit{Quarry short range (QS)}}
        \label{fig:eval:map:qs}
    \end{subfigure}
    \hfill
    \begin{subfigure}{.49\linewidth}
        \centering
        \begin{tabular}{@{}c cc@{}}
            &
                \mapimg{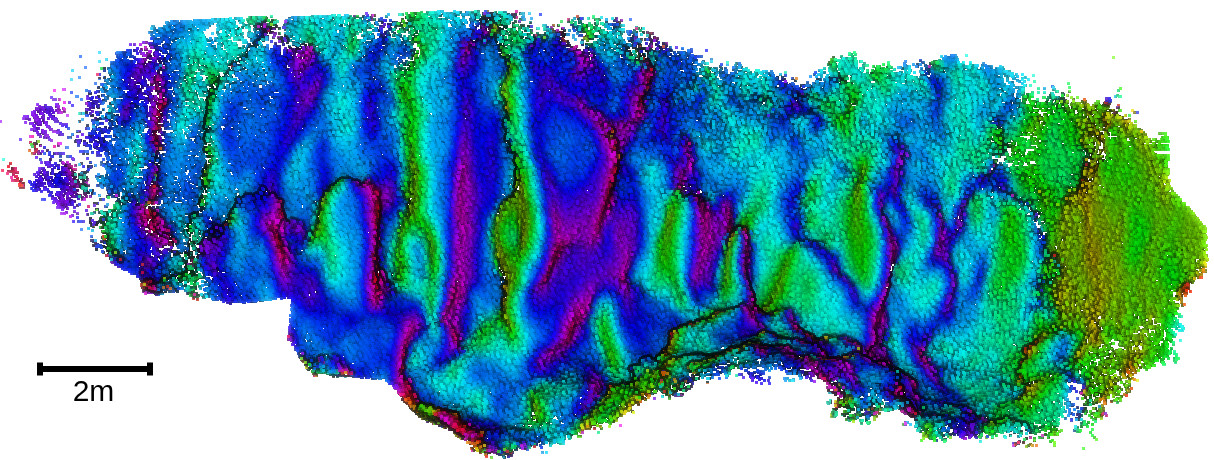} &
                \mapimg{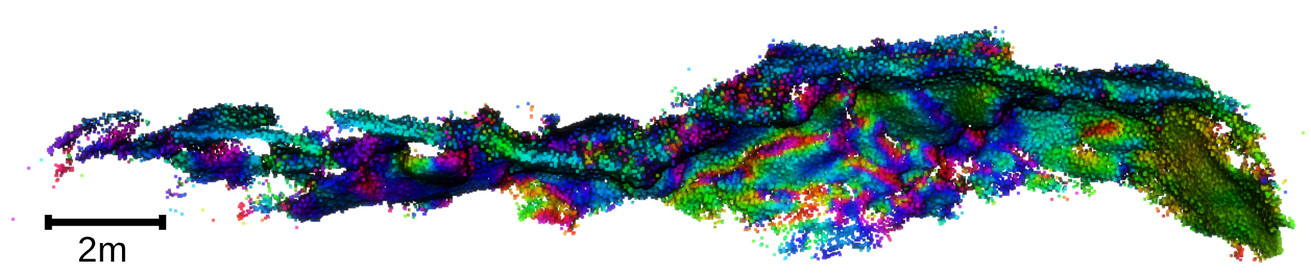}   \\
            &
                \mapimg{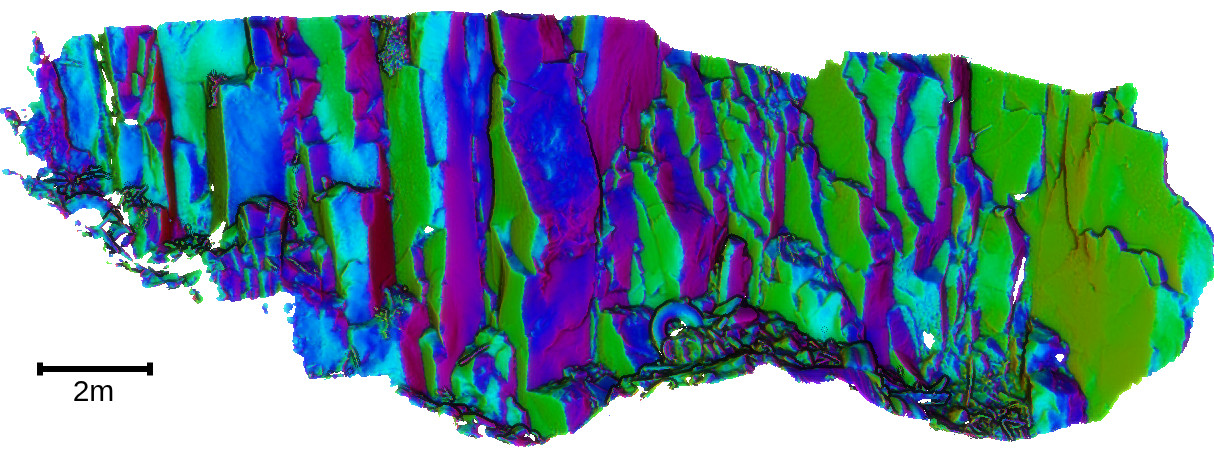} &
                \mapimg{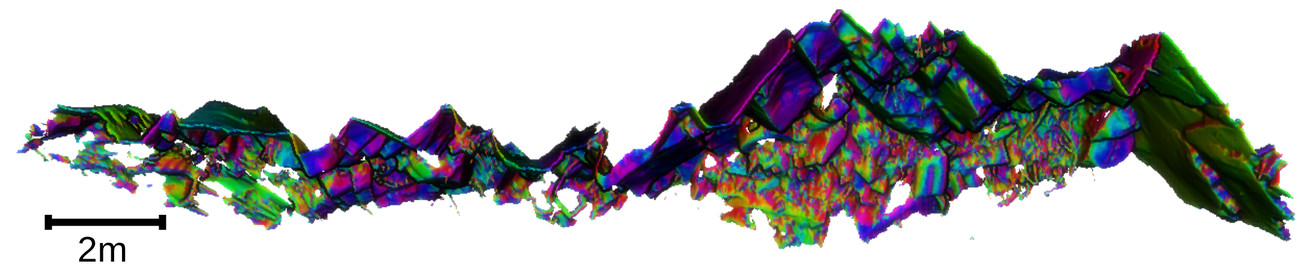}   \\
            & Front view & Top view \\
        \end{tabular}

        \caption{\textit{Quarry long range (QL)}}
        \label{fig:eval:map:ql}
    \end{subfigure}

    \begin{subfigure}{.49\linewidth}
        \centering
        \begin{tabular}{@{}c cc@{}}
            \vlabel{ROLLER} &
                \mapimg{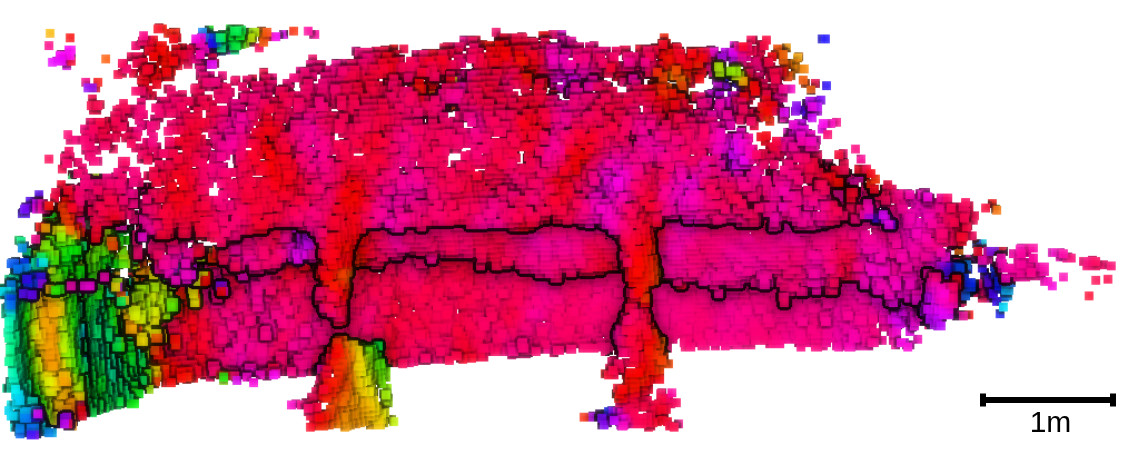} &
                \mapimg{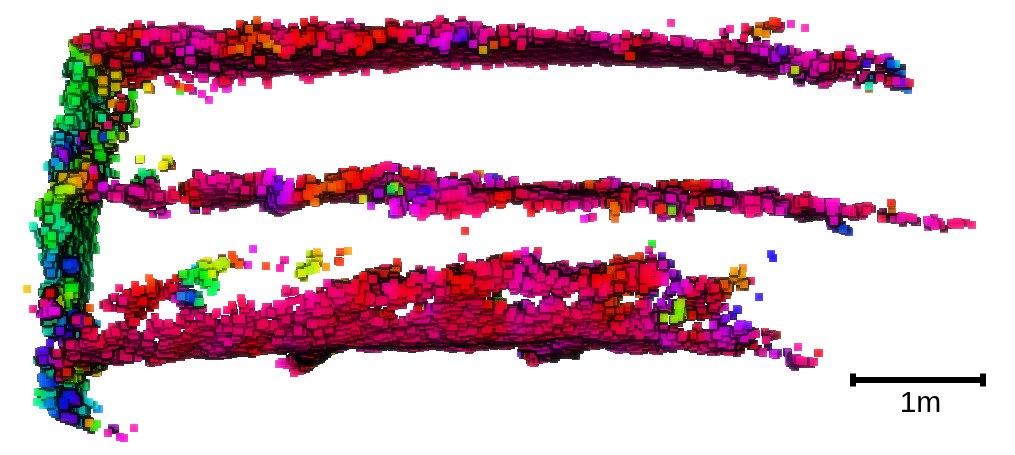}   \\
            \vlabel{SFM} &
                \mapimg{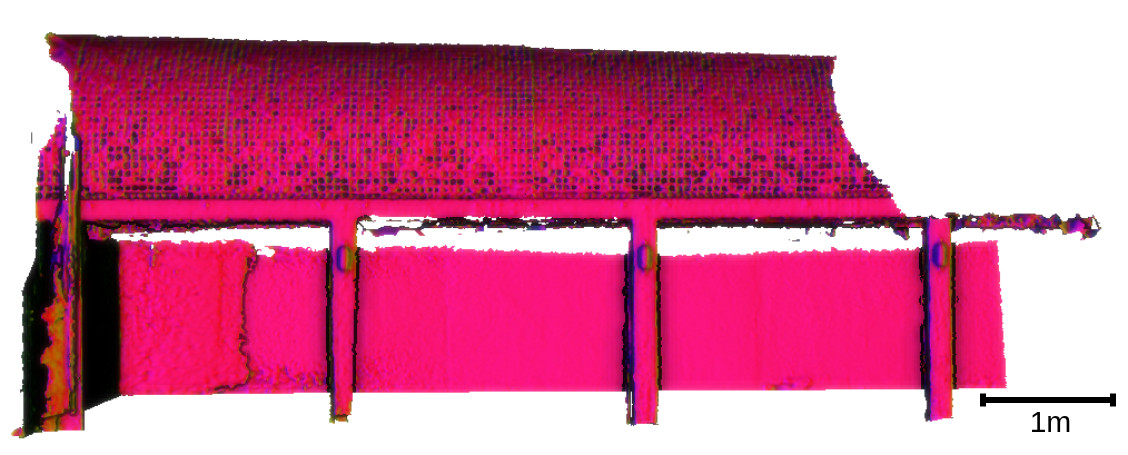} &
                \mapimg{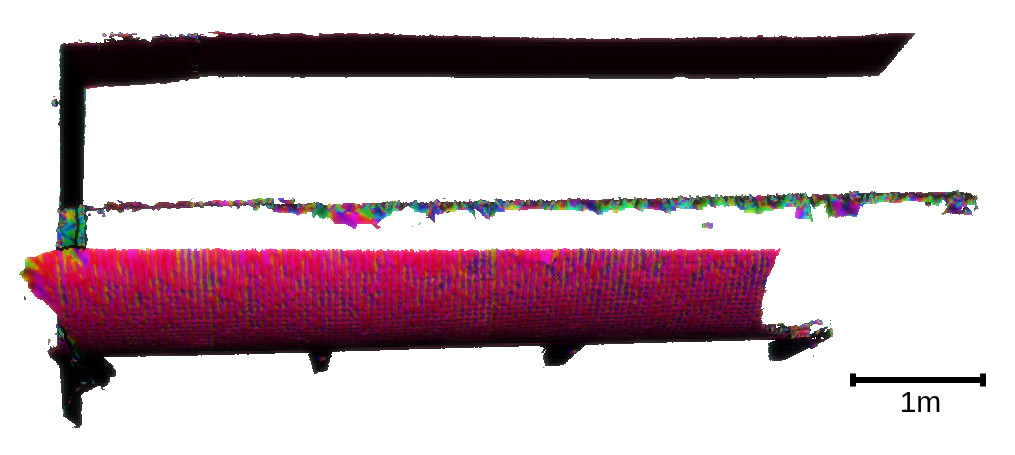}   \\
            & \footnotesize Front view & \footnotesize Top view \\
        \end{tabular}

        \caption{\textit{Test tank (TT)}}
        \label{fig:eval:map:tt}
    \end{subfigure}
    \hfill
    \begin{subfigure}{.49\linewidth}
        \centering
        \begin{tabular}{@{}c cc@{}}
            &
                \mapimg{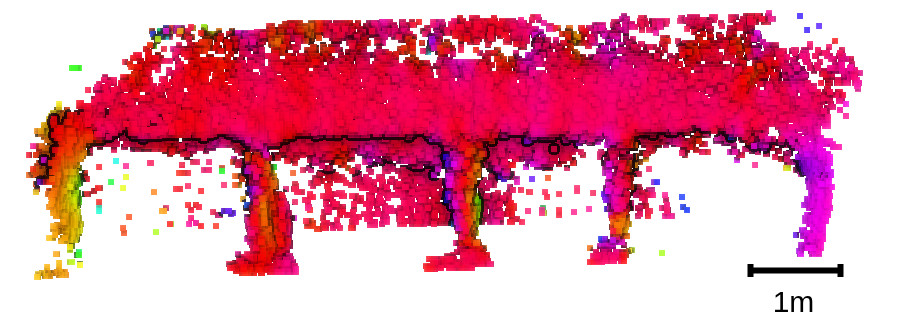} &
                \mapimg{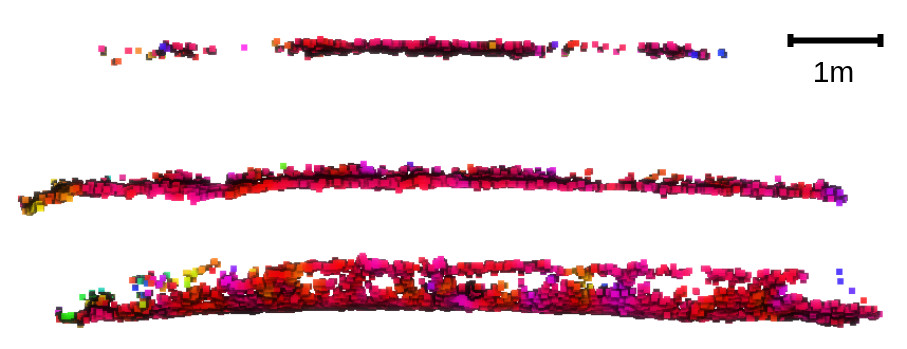}   \\
            &
                \mapimg{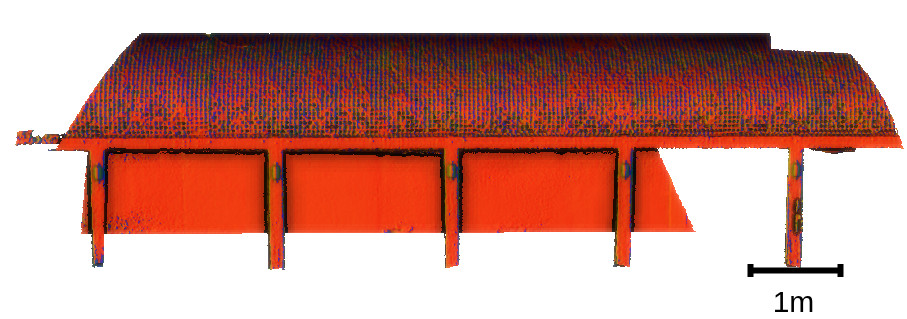} &
                \mapimg{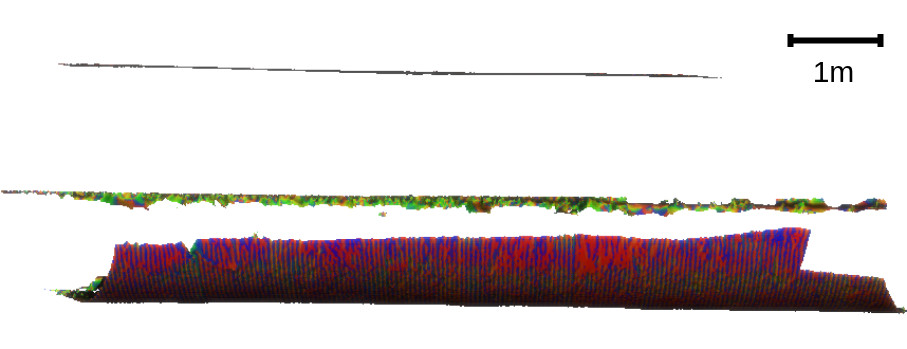}   \\
            & \footnotesize Front view & \footnotesize Top view \\
        \end{tabular}

        \caption{\textit{Full test tank (FTT)}}
        \label{fig:eval:map:ftt}
    \end{subfigure}

    \begin{subfigure}{.63\linewidth}
        \centering
        \begin{tabular}{@{}c cc@{}}
            \vlabel{ROLLER} &
                \mapimg{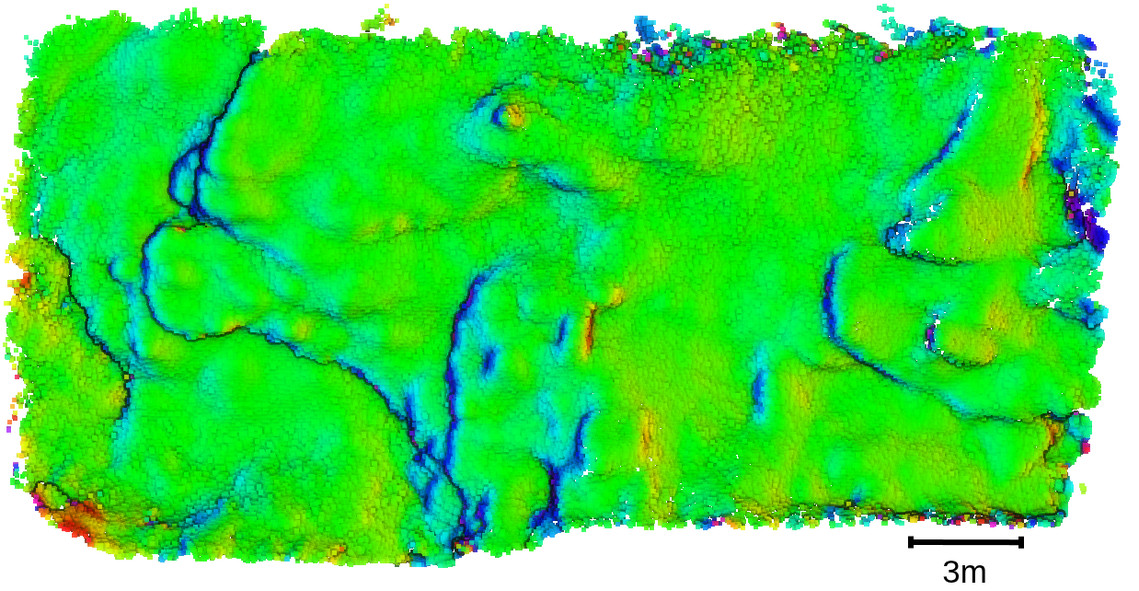} &
                \mapimg{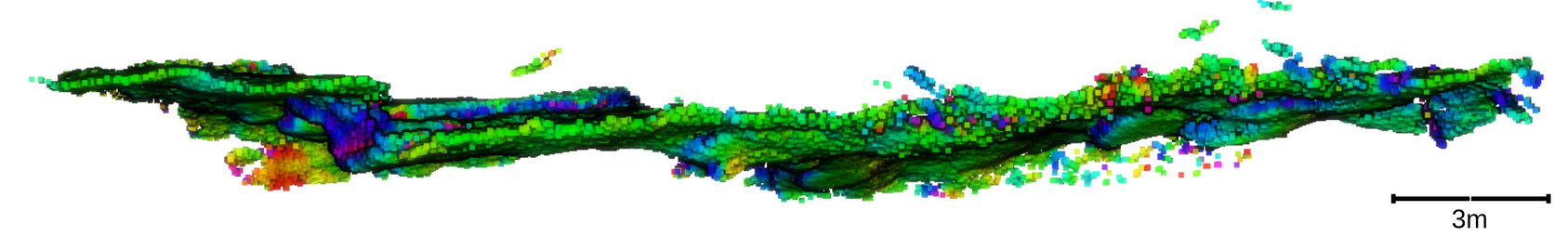}   \\
            \vlabel{Simulation} &
                \mapimg{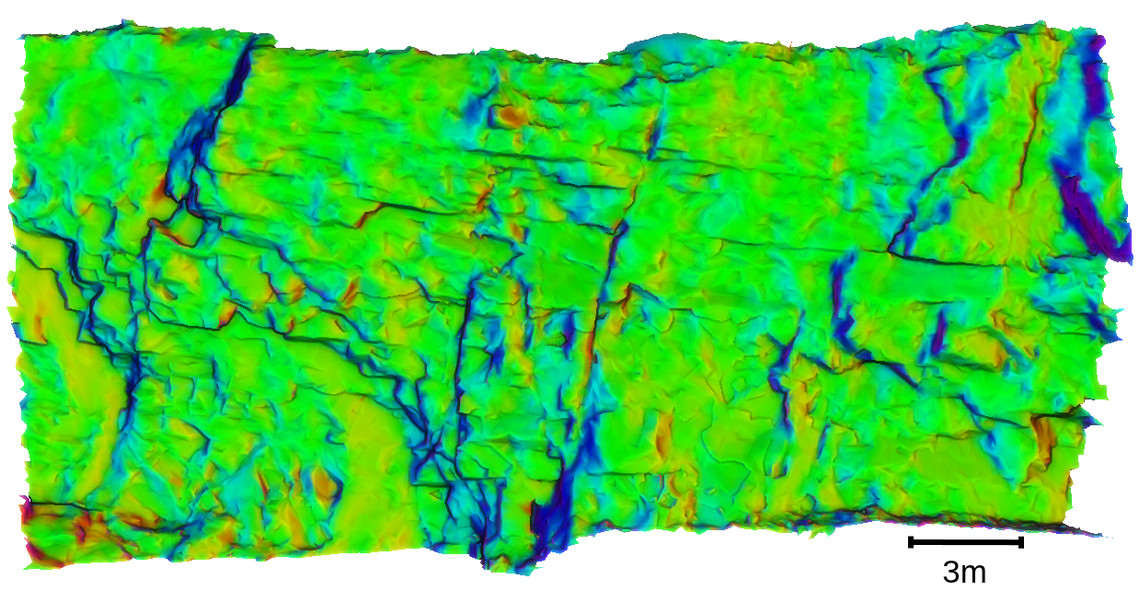}   &
                \mapimg{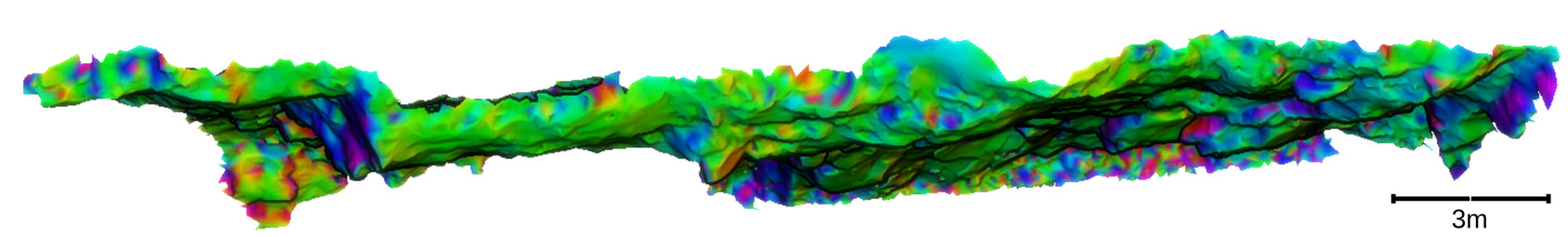}     \\
            \vlabel{{StereoSonar + InsSo3D}} &
                \mapimg{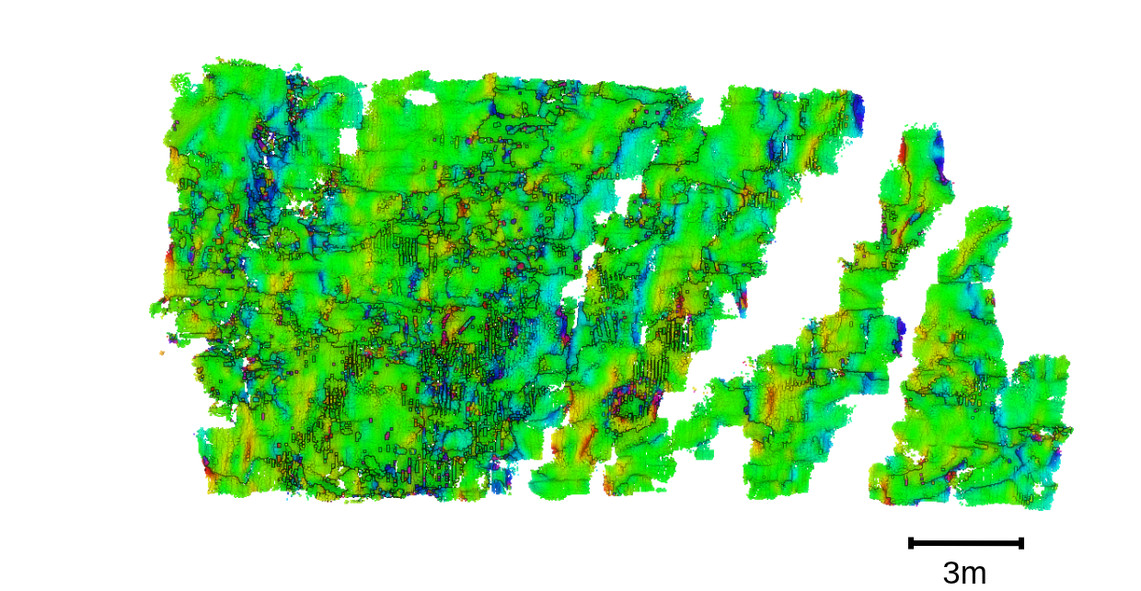}   &
                \mapimg{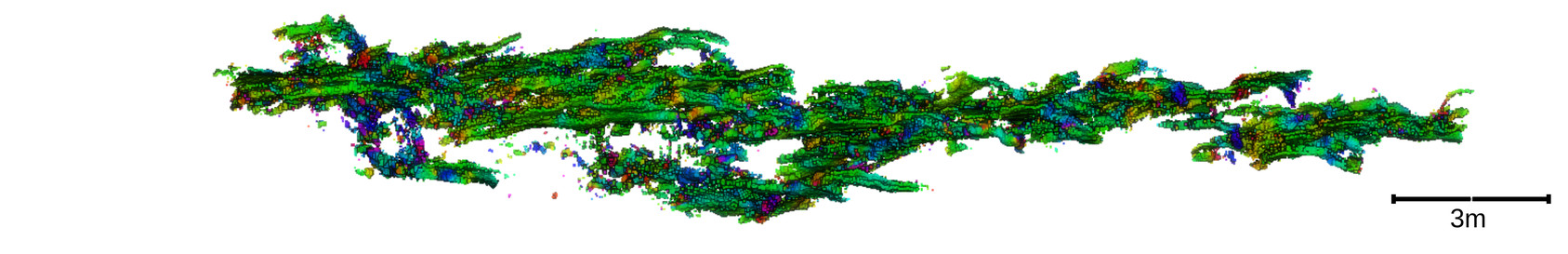}     \\
            & \footnotesize Front view & \footnotesize Top view \\
        \end{tabular}

        \caption{\textit{Cliff simulation (CS)}}
        \label{fig:eval:map:cs}
    \end{subfigure}
    \hfill
    \begin{subfigure}{.35\linewidth}
        \centering
        \begin{tabular}{@{}c ccc@{}}
            &
                \mapimg{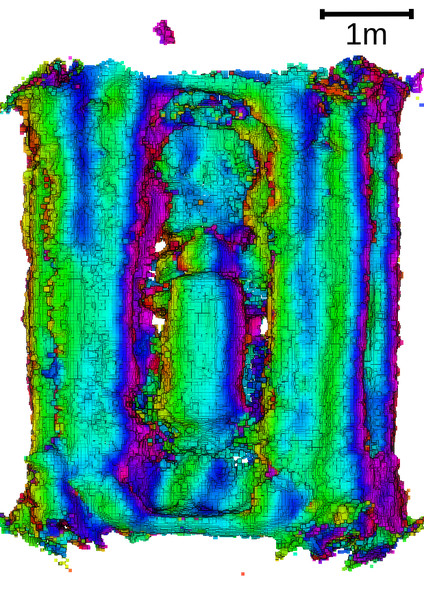} &
                \mapimg{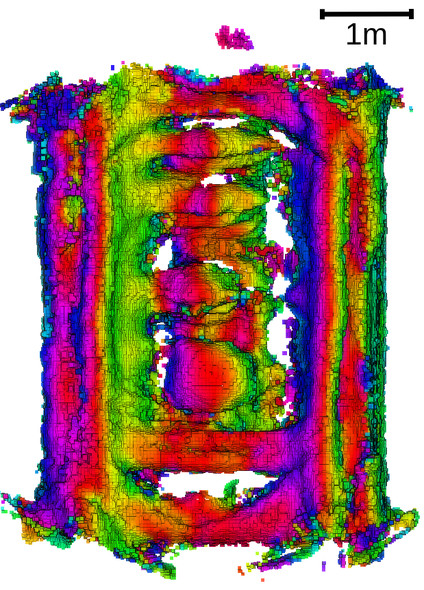}  &
                \mapimg{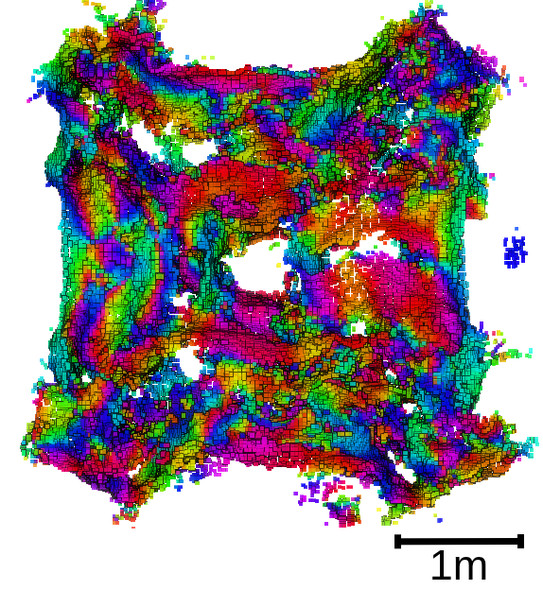}   \\
            &
                \mapimg{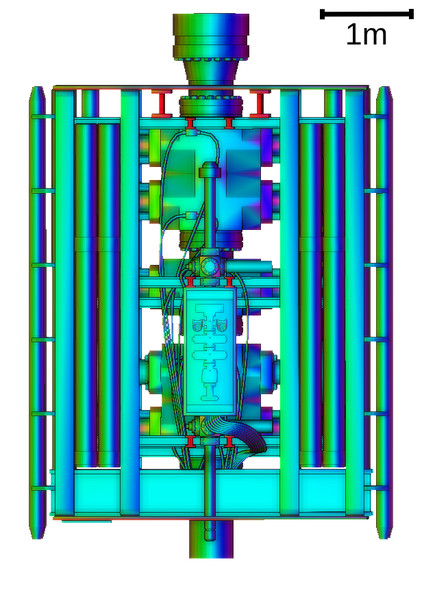}   &
                \mapimg{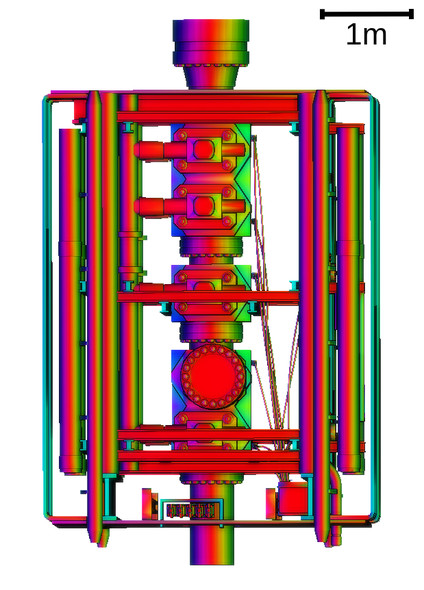}    &
                \mapimg{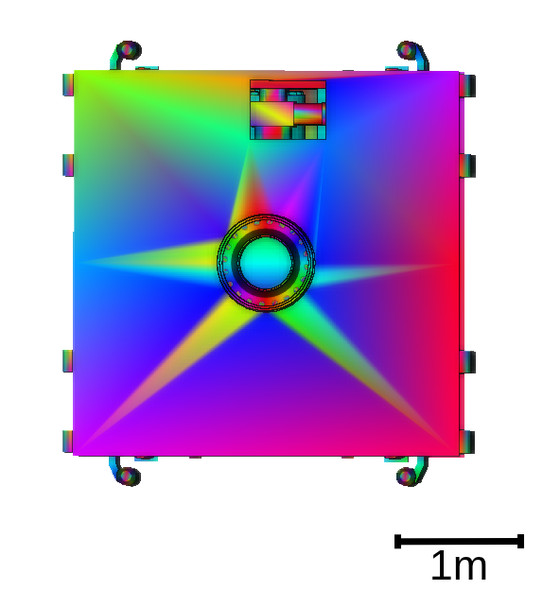}     \\
            &
                \mapimg{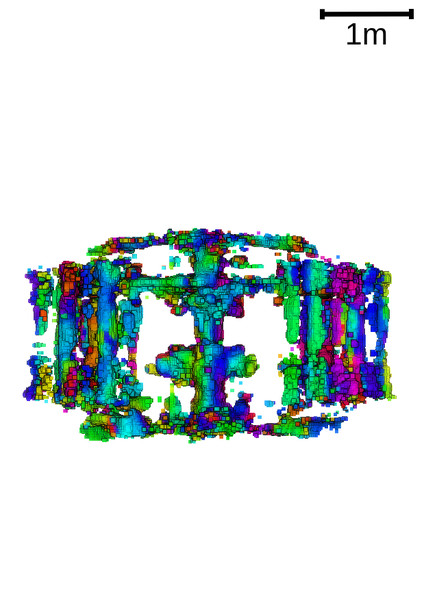}   &
                \mapimg{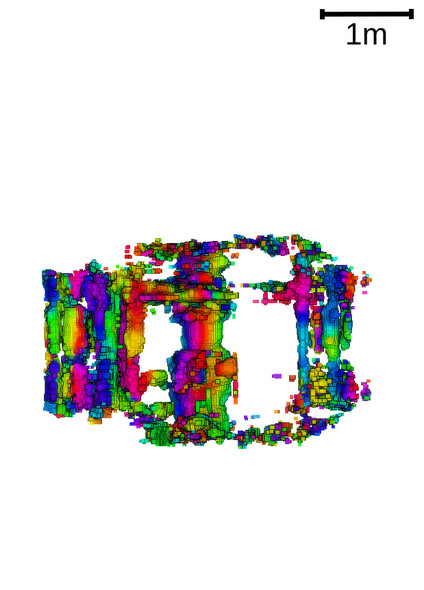}    &
                \mapimg{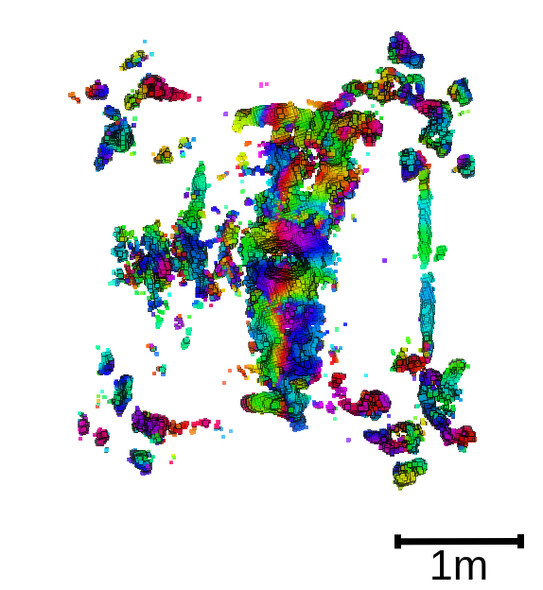}     \\
            & \footnotesize Front view & \footnotesize Side view & \footnotesize Top view \\
        \end{tabular}

        \caption{\textit{Oil simulation (OS)}}
        \label{fig:eval:map:os}
    \end{subfigure}

    \caption{Comparison of reconstructed maps across all environments. The colour represents the normal azimuth angle calculated using the x and y components of the normal vector.}
    \label{fig:eval:map}
\end{figure*}

\begin{figure}[]
    \centering
    \begin{subfigure}{.49\linewidth}
        \centering
        \includegraphics[width=\linewidth]{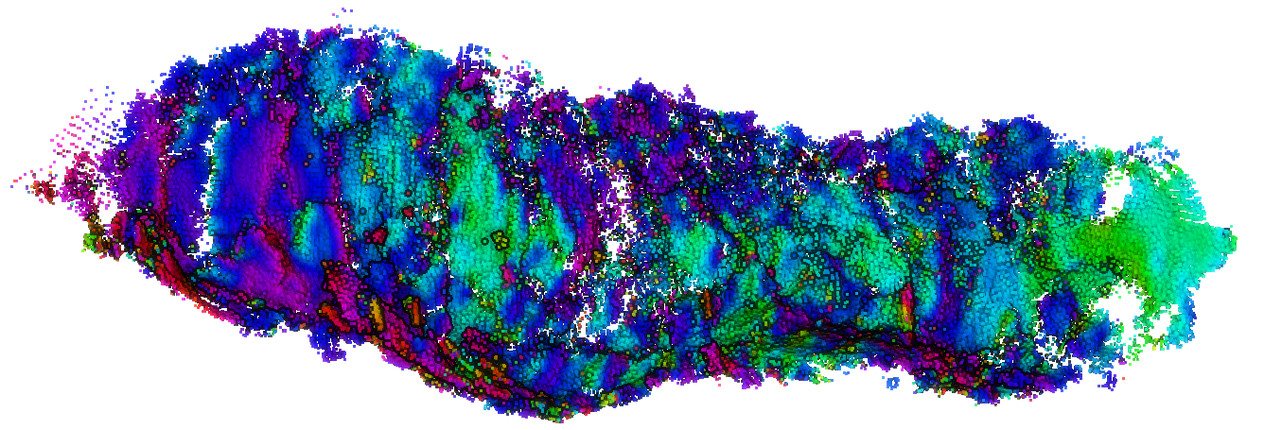}
        \caption{Registration Disabled}
    \end{subfigure}
    \begin{subfigure}{.49\linewidth}
        \centering
        \includegraphics[width=\linewidth]{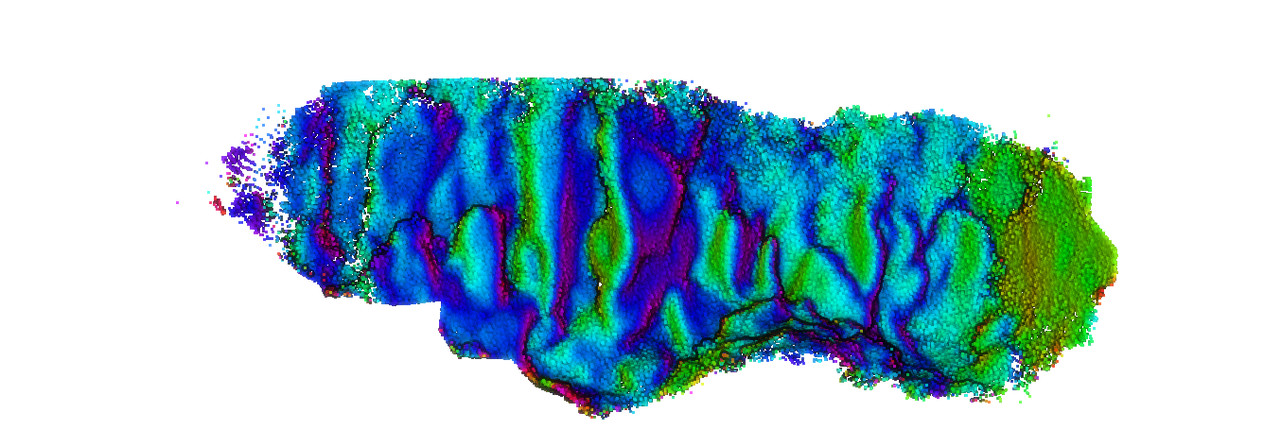}
        \caption{Registration Enabled}
    \end{subfigure}
    \caption{ROLLER map for the \textit{Quarry long range (QL)} scenario with (a) registration disabled and (b) registration enabled. The colour represents the normal azimuth angle calculated using the x and y components of the normal vector.}
    \label{fig:eval:map:ql:no_reg}
\end{figure}

Figure \ref{fig:eval:map} provides a comparison of the map generated by ROLLER and the reference map for each scenario{, with the StereoSonar maps also included for the \textit{(CS) and (OS)} scenarios}. The non-overlapping regions of the maps have been removed, illustrating the calculation of $e^{chamfer}_{map}$. ROLLER's reconstructions of the quarry environments shown in Fig. \ref{fig:eval:map:qs} and \ref{fig:eval:map:ql} show that ROLLER is able to generate high-fidelity maps, closely matching the SFM reference. Additionally, Fig. \ref{fig:eval:map:ql:no_reg} shows a reconstruction of the \textit{QL} scenario where the SLAM pipeline has been disabled, and only the INS is used to generate the map. A significant inconsistency due to INS drift over time can be observed, in contrast to when registration is active. Figures~\ref{fig:eval:map:tt} and \ref{fig:eval:map:ftt} present the Test Tank environment reconstruction. Despite this environment's complexity, due to sonar reflections and compass issues, ROLLER still achieves accurate 3D scene reconstruction. Next, Fig.~\ref{fig:eval:map:cs} shows reconstructions in the simulated cliff environment, demonstrating high quality reconstruction even with almost 390m travelled. Finally, Fig. \ref{fig:eval:map:os} shows the map of the oil blowout preventer in simulation, depicting a consistent reconstruction of a concave and complex human-made object. {Additionally Fig. \ref{fig:eval:map:cs} and \ref{fig:eval:map:os} also show the StereoSonar reconstruction obtained using InsSo3D as SLAM framework. As can be seen, the StereoSonar reconstruction is significantly less complete than ROLLER's, because of the narrow StereoSonar FOV as explained in Sec. \ref{sec:eval:single:ss}. While the StereoSonar performs well on the oil blowout preventer, it struggles to reconstruct the cliff environment, which is more challenging due to its continuous nature and the presence of fine-scale features. In this scenario, ROLLER's wider FOV captures a larger area, improving localisation.}

\begin{figure}[]
    \centering
    \begin{subfigure}{.49\linewidth}
        \centering
        \includegraphics[width=\textwidth]{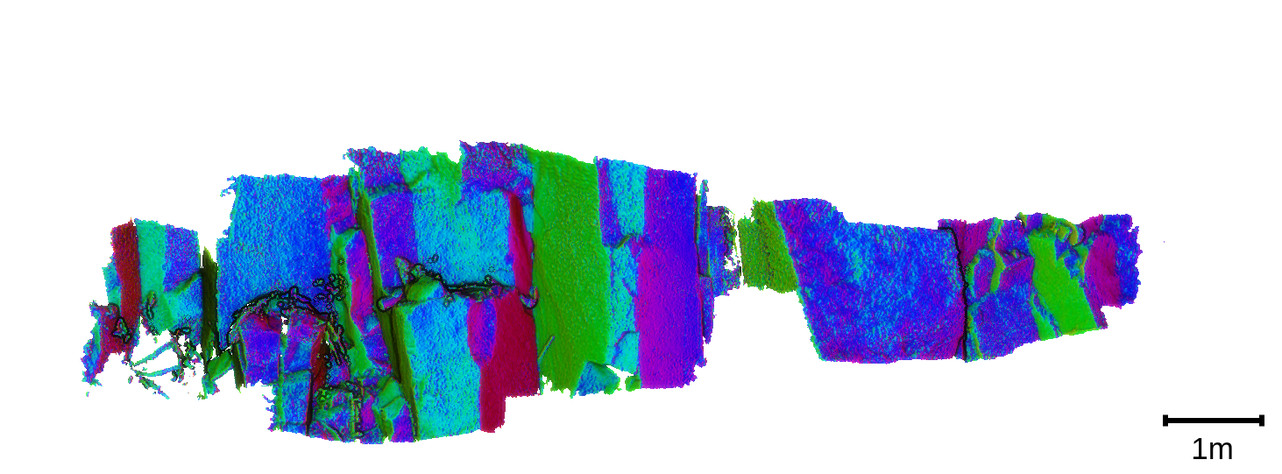}
        \caption{SFM}
    \end{subfigure}
    \begin{subfigure}{.49\linewidth}
        \centering
        \includegraphics[width=\textwidth]{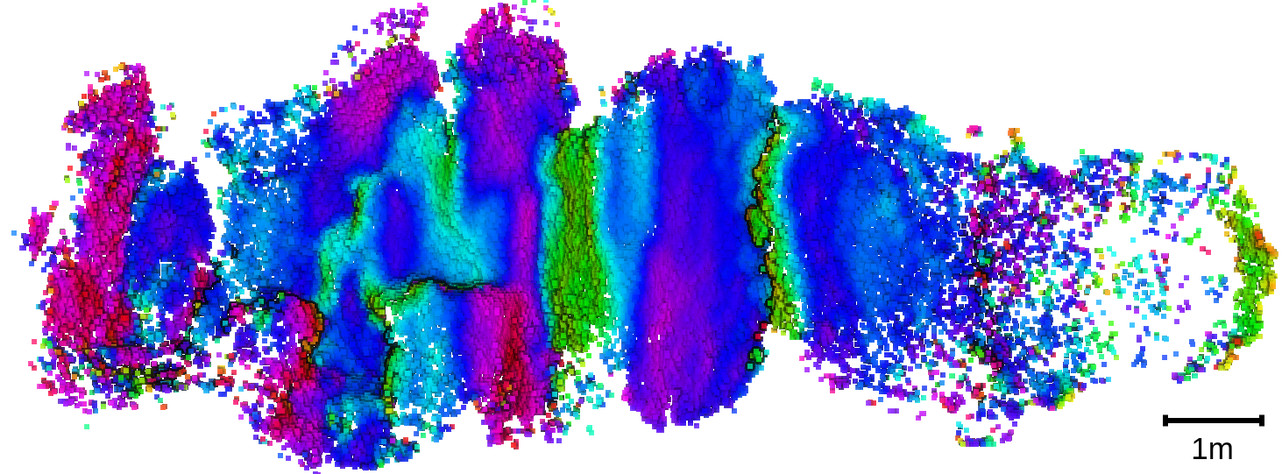}
        \caption{ROLLER}
    \end{subfigure}
    \caption{\textit{Quarry short range (QS)} ROLLER and SFM map with complete FOV. The colour represents the normal azimuth angle calculated using the x and y components of the normal vector.}
    \label{fig:eval:map:qs:full}
\end{figure}

In all scenarios, ROLLER provides excellent scene reconstruction using a simple FLS, enabling robots to operate in environments where cameras are not suitable,  such as low light or murky water conditions. Additionally, the sonar's larger {FOV} compared to stereo cameras allows ROLLER to generate significantly larger maps than SFM, as demonstrated by the QS scenario and shown in Fig.~\ref{fig:eval:map:qs:full} where the map has not been cropped. For other scenarios, reference data were obtained during a different run or from the simulation, making it possible to match the size of the ROLLER map.

Table \ref{tab:eval:errors:map} shows ROLLER's map errors $e_{map}$ , $e_{map}^{STD}$ and Chamfer error $e_{map}^{chamfer}$ for all scenes {as well as the StereoSonar baseline for the relevant scenarios}. It can be seen that errors are small for all sequences.  In some cases, for example, the \textit{Quarry short range (QS)}, the error is only of a few centimetres.
Such small errors can provide very accurate maps, which can be used for inspection or mapping purposes.

\begin{table}[]
    \centering
    \footnotesize
    \setlength{\tabcolsep}{2pt}
    \begin{tabular}{|c|c||c|c|c|c|c|c|}
    \hline
    Method & Map errors & \textit{QS} & \textit{QL} & \textit{TT} & \textit{FTT} & \textit{CS} & \textit{OS} \\
    \hline
    \hline
    \multirow{3}{*}{ROLLER} & $e_{map}$ [m] & 0.063 & 0.10 & 0.07 & 0.15 & 0.113 & {0.08}\\
                            & $e_{map}^{STD}$ [m] & 0.060 & 0.085 & 0.07 & 0.10 & 0.087 & {0.07}\\
    \cline{2-8}
                            & $e^{chamfer}_{map}$ [m] & 0.068 & 0.10 & 0.06 & 0.16 & 0.114 & {0.09}\\
    \hline
    \hline
    \multirow{3}{*}{{\shortstack{StereoSonar\\+ InsSo3D}}} & {$e_{map}$ [m]} & {N/A} & {N/A} & {N/A} & {N/A} & {0.35} & {0.07}\\
                            & {$e_{map}^{STD}$ [m]} & {N/A} & {N/A} & {N/A} & {N/A} & {0.34} & {0.05}\\
    \cline{2-8}
                            & {$e^{chamfer}_{map}$ [m]} & {N/A} & {N/A} & {N/A} & {N/A} & {0.54} & {0.36}\\
    \hline
    \end{tabular}
    \caption{Mean error and standard deviation of map reconstruction to reference mesh, and Chamfer distance.}
    \label{tab:eval:errors:map}
\end{table}

\begin{table}[b]
    \centering
    \begin{tabular}{|c|c||c|c|c|c|}
    \hline
    \multicolumn{2}{|c||}{Sequence} & \textit{QS} & \textit{TT}  & \textit{CS} & \textit{OS} \\
    \hline
    \hline
    \multirow{4}{*}{INS} & $APE_{RMS}$ [m] & 0.87 &  1.21 &  3.68 & 1.00 \\
                          & $APE_{STD}$ [m] & 0.425 &  0.51 & 1.59 & 0.60 \\
                          \cline{2-6}
                          & $APE_{RMS,align}$ [m] & 0.53 &  0.40 &  1.85 & 0.63 \\
                          & $APE_{STD,align}$ [m] & 0.20 & 0.18 & 0.87 & 0.39 \\
    \hline
    \hline
    \multirow{4}{*}{ROLLER} & $APE_{RMS}$ [m] & \textbf{0.24}  & \textbf{0.59} & \textbf{0.79} & \textbf{0.17} \\
                          & $APE_{STD}$ [m] & \textbf{0.10}  & \textbf{0.27} & \textbf{0.44} & \textbf{0.09} \\
                          \cline{2-6}
                          & $APE_{RMS,align}$ [m] & \textbf{0.11} & \textbf{0.029}  & \textbf{0.21} & \textbf{0.15} \\
                          & $APE_{STD,align}$ [m] & \textbf{0.06} & \textbf{0.012} & \textbf{0.10} & \textbf{0.08} \\
    \hline
    \hline
    \multirow{4}{*}{{\shortstack{StereoSonar\\+\\InsSo3D}}} & {$APE_{RMS}$ [m]} & {N/A}  & {N/A} & {4.47} & {0.37} \\
                          & {$APE_{STD}$ [m]} & {N/A}  & {N/A} & {2.52} & {0.20}\\
                          \cline{2-6}
                          & {$APE_{RMS,align}$ [m]} & {N/A} & {N/A}  & {2.79} & {0.34} \\
                          & {$APE_{STD,align}$ [m]} & {N/A} & {N/A} & {1.48} & {0.16} \\
    \hline
    \end{tabular}
    \caption{Error and standard deviation of INS and ROLLER {and the StereoSonar + InsSo3D baseline} for trajectory (smallest in bold).}
    \label{tab:eval:errors:traj}
\end{table}

The largest map error is that of the \textit{Full test tank (FTT)} scenario. This is due to the Tank environment that is prone to sonar multipath effects and lacks usable geometric features for GICP registration.
{It is interesting to note that, in the \textit{(OS)} scenario, the StereoSonar produces a lower $e_{map}$ than ROLLER; however, as shown in Fig. \ref{fig:eval:map:os}, certain parts of the structure have not been reconstructed, even though they are at the centre of the FOV. This is reflected in the higher Chamfer distance of the StereoSonar reconstruction compared with ROLLER, which indicates that the overall map is less complete than ROLLER's.}

Trajectories are given in Fig. \ref{fig:traj}, with errors plotted in Fig. \ref{fig:traj-eval} , and Table~\ref{tab:eval:errors:traj} reports RMS and STD.
In all experiments, ROLLER reduced position drift and standard deviation compared to INS, even during long missions and long travelled distances: the unaligned $APE_{RMS}$, ROLLER's absolute localisation accuracy, is 2 to 6 times lower than the INS baseline in every scenario (e.g. from $1.21$m to $0.59$m in \textit{TT}, and from $3.68$m to $0.79$m in \textit{CS}). In addition, Table \ref{tab:eval:errors:traj} shows that $APE_{RMS,align}$ is lower than $APE_{RMS}$ for all scenarios maintaining a very low $APE_{STD,align}$, meaning that the trajectories are even more accurate locally, with respect to the scene, than they are with respect to the vehicle starting point. Fig.~\ref{fig:traj-eval} shows that, unlike the INS error, ROLLER's error does not grow over time, demonstrating the importance of loop closures in maintaining a consistent map and trajectory. Moreover, during the \textit{Test tank (TT)} scenario, the INS has a significant drift of nearly 40 degrees on yaw due to magnetic interference from the reinforced concrete structure of the tank, which disturbs the compass. Even in these situations, ROLLER is still able to correct its trajectory and keep the yaw error low. The initial bias between the compass and the \textit{Qualisys} system cannot be corrected and generates a visible drift in $x$ and $y$ trajectories (Fig. \ref{fig:traj-eval}b). When using Umeyama alignment, this bias is estimated as shown in Table \ref{tab:eval:errors:traj} and in Fig. \ref{fig:traj}b, resulting in a small $APE_{RMS,align}$.
{As shown in Figs.~\ref{fig:traj}, \ref{fig:traj-eval} and Table \ref{tab:eval:errors:traj}, the StereoSonar’s trajectory deviates significantly from the ground truth for the \textit{(CS)} scenario, mainly due to the small feature size. For the OS scenario, the StereoSonar’s trajectory is close to the ground truth, although ROLLER’s APE is twice as low with lower STD.}

\input{figures/error_graph}

In all scenarios, ROLLER's $APE_{RMS}$ remains small compared to the motion and mapped object scales, which appears adequate for safe navigation. $APE_{RMS}$ and $e_{map}$ also have a similar order of magnitude in simulation and field tests, indicating a reasonable sim-to-real gap for the scenarios studied.

\subsubsection{Impact Of Voxel Size On SLAM Performance}
The voxel size obviously has a significant impact on SLAM quality. We estimate the impact of this parameter using the \textit{Quarry short range (QS)} scenario, following the same procedure as in the previous section. ROLLER was run with different voxel size values; the trajectory errors are reported in Table \ref{tab:eval:errors:voxel:traj}, while map errors are reported in Table \ref{tab:eval:errors:voxel:map}. As for a single sub-map, both map and trajectory errors increase with the voxel size. Furthermore, increasing the size of the voxels results in a sparser map, further increasing map errors.

\begin{table}[t]
    \centering

    \begin{tabular}{|c||c|c|c|c|c|}
        \hline
        Voxel Size [m] & $0.02$ & $0.04$ & $0.06$ & $0.08$ & $0.1$ \\
        \hline
        \hline
        $APE_{RMS}$ & $0.235$ & $0.254$ & $0.292$ & $0.291$ & $0.33$ \\
        $APE_{STD}$ & $0.113$ & $0.14$ & $0.195$ & $0.164$ & $0.18$ \\
        \hline
        $APE_{RMS,align}$ & $0.13$ & $0.174$ & $0.224$ & $0.214$ & $0.24$ \\
        $APE_{STD,align}$ & $0.065$ & $0.09$ & $0.124$ & $0.115$ & $0.126$\\
        \hline
    \end{tabular}

    \caption{Error and standard deviation of ROLLER trajectory for \textit{Quarry short range (QS)} depending on voxel size.}
    \label{tab:eval:errors:voxel:traj}
\end{table}

\begin{table}[t]
    \centering

    \begin{tabular}{|c||c|c|c|c|c|}
    \hline
         Voxel Size [m]&  $0.02$ & $0.04$ & $0.06$ & $0.08$ & $0.1$ \\
    \hline
    \hline
         Mean Distance [m]& $0.085$ & $0.107$ & $0.144$ & $0.166$ & $0.178$\\
         Distance STD [m] & $0.065$ & $0.097$ & $0.135$ & $0.127$ & $0.146$\\
    \hline
         Chamfer Distance [m]& $0.096$ & $0.121$ & $0.162$ & $0.186$ & $0.208$\\
    \hline
    \end{tabular}

    \caption{Mean Distance to reference mesh and Chamfer distance for \textit{Quarry short range (QS)} depending on voxel size.}
    \label{tab:eval:errors:voxel:map}
\end{table}

\subsubsection{Runtime Evaluation}

\begin{table*}[]
    \centering
    \footnotesize
    \setlength{\tabcolsep}{3pt}
    \begin{tabular}{|c||c|c|c|c|c|c|}
    \hline
        Sequence & \textit{QS} & \textit{QL} & \textit{TT} & \textit{FTT} & \textit{CS} & \textit{OS} \\
        \hline
        \hline
        Image preprocessing & $186.85{\pm}23.94$ & $229.89{\pm}45.86$ & $208.61{\pm}47.50$ & $209.69{\pm}60.78$ & $70.31{\pm}38.60$ & $66.12{\pm}33.21$ \\
        Back-projection & $583.14{\pm}40.51$ & $760.62{\pm}78.55$ & $695.22{\pm}13.57$ & $973.54{\pm}40.71$ & $1376.21{\pm}142.78$ & $1195.94{\pm}201.19$ \\
        Pseudo-front-view & $10.56{\pm}2.35$ & $21.82{\pm}7.13$ & $17.52{\pm}2.19$ & $24.46{\pm}0.66$ & $27.05{\pm}11.49$ & $60.12{\pm}11.14$ \\
        CFEAR & $6.78{\pm}2.25$ & $19.65{\pm}21.05$ & $6.04{\pm}1.33$ & $4.08{\pm}0.95$ & $0.62{\pm}0.78$ & $33.35{\pm}9.38$ \\
        Sub-map TSDF & $52.23{\pm}9.02$ & $138.05{\pm}40.93$ & $68.69{\pm}9.42$ & $86.00{\pm}8.19$ & $155.53{\pm}48.09$ & $192.10{\pm}43.60$ \\
        Registration & $2.04{\pm}2.92$ & $8.84{\pm}7.25$ & $3.86{\pm}1.24$ & $3.41{\pm}2.19$ & $32.47{\pm}37.16$ & $6.86{\pm}3.73$ \\
        Loop-closure & $268.21{\pm}342.12$ & $587.68{\pm}1948.69$ & $76.59{\pm}68.16$ & $38.00{\pm}49.87$ & $1205.05{\pm}827.62$ & $654.66{\pm}2673.71$ \\
        Graph optimisation & $189.90{\pm}250.84$ & $123.85{\pm}102.99$ & $5.91{\pm}3.32$ & $2.50{\pm}1.00$ & $334.17{\pm}261.91$ & $44.76{\pm}39.53$ \\
        \hline
        \textbf{Total} & $\mathbf{1300.13{\pm}515.18}$ & $\mathbf{1884.19{\pm}1987.30}$ & $\mathbf{1082.82{\pm}76.33}$ & $\mathbf{1329.75{\pm}68.37}$ & $\mathbf{3201.50{\pm}1028.46}$ & $\mathbf{2258.89{\pm}2727.86}$ \\
        \hline
        \hline
        Global map TSDF & $1132.71{\pm}1471.96$ & $2336.20{\pm}5033.96$ & $536.78{\pm}212.62$ & $593.38{\pm}384.79$ & $4232.56{\pm}4953.86$ & $2990.78{\pm}4009.52$ \\
        \hline
    \end{tabular}

    \caption{Runtime of each component in ms (mean $\pm$ STD) for the different experiments. The global map TSDF is not included in the total, highlighted in bold, because it runs in parallel and is not necessary for the SLAM to operate.}
    \label{tab:eval:runtime}
\end{table*}

Table~\ref{tab:eval:runtime} reports the processing time of each ROLLER component for every experiment, with back-projection and volumetric filtering reported together as they are tightly coupled. Image pre-processing, back-projection, pseudo-front-view generation and both TSDF integrations run on the GPU using CUDA, as they are resource-intensive and highly parallelisable. The total processing time is always below 3.3~s, with an average of 1.84~s. Back-projection is the slowest component (0.93~s on average); its cost grows with the number of voxels, and therefore with the sonar range and FOV, and decreases as the voxel size increases. Loop-closure detection is second (0.47~s on average) and depends on the overlap between sub-maps. In all cases, the total remains well below the 15~s sonar rotation needed to acquire 90 images per sub-map.

\section{CONCLUSIONS}

This work focuses on underwater online localisation and 3D mapping using a forward-looking, wide-aperture imaging sonar combined with the vehicle's INS.
{We developed ROLLER, an algorithmic pipeline for turning ambiguous 2D FLS images into globally consistent 3D maps. ROLLER first exploits the complementary elevation constraints generated by rolling the sonar, together with motion-compensated filtered back-projection, to reconstruct local 3D sub-maps. It then applies projection-angle consistency filtering, pseudo-front-view extraction, and graph-based drift correction to obtain a globally consistent map.}
Our comprehensive evaluation, in both simulation and extensive field experiments, demonstrates that ROLLER significantly reduces navigation drift while generating high-fidelity 3D maps. Comparison with ground truth trajectories and maps shows that ROLLER is able to achieve trajectory accuracies of at most $11cm$ after alignment, and below $0.6$m in absolute terms, in our field experiments and successfully reconstruct quality maps.
These results establish ROLLER's effectiveness for real-time, acoustic SLAM in challenging underwater conditions. ROLLER can be used in real-world deployment for initial map generation in poor visibility conditions, as well as safe motion planning for additional closer inspection. This requires surveying natural surfaces or artificial structures that offer sufficient geometric detail and overlap for sub-map registration. Reliable operation also requires water conditions that permit station-keeping, with DVL bottom lock maintained and INS odometry compensating residual motion. Because each sub-map combines observations from a 15-second sweep, the scene must remain static during acquisition, as scene motion can introduce inconsistencies.

Within these conditions, we tested sonar ranges of 4--7~m in real-world trials and up to 15~m in simulation. At greater distances, coarser spatial sampling reduces geometric detail and can weaken registration, particularly on smooth, repetitive or symmetric surfaces. Acoustic conditions further bound the usable range, as the tank experiments illustrate: multipath and weak returns degrade reconstruction, while insufficient geometric features hinder registration.
Future work will investigate capturing sub-maps while in motion using frame-by-frame sonar alignment. We will also explore iterative reconstruction algorithms that could improve the 3D reconstruction from the results of the back-projection as a prior, together with a more complete acoustic image formation model accounting for incidence-angle-dependent backscatter and multipath.

\section*{ACKNOWLEDGMENT}
This work was funded as part of the AWARE project by NZTC contract SPARK-2660, and by the EPSRC project UNderwater IntervenTion for offshore renewable Energies (UNITE) Reference Number EP/X024806/1.

\bibliographystyle{IEEEtran}
\bibliography{IEEEabrv,biblio}

\newcommand{\bioPhoto}[1]{{\includegraphics[width=1in,height=1.25in,clip,keepaspectratio]{figures/authors_photo/#1}}}

\begin{IEEEbiography}[\bioPhoto{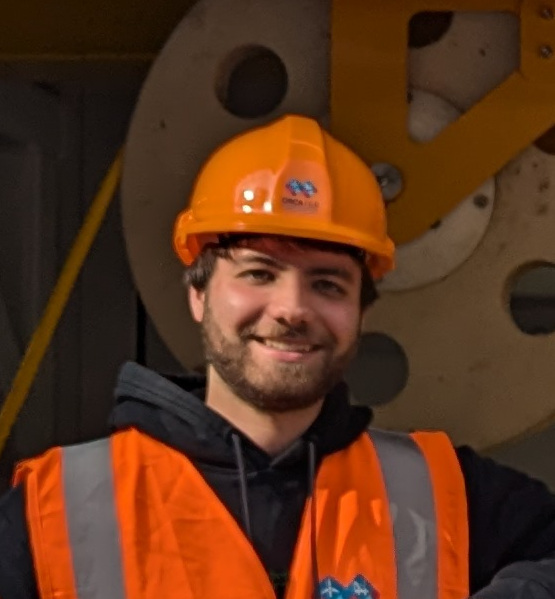}]{Simon Archieri}
received the Dipl\^ome d'Ing\'enieur (M.Eng.) degree from IMT Nord Europe, France, in 2024. He was a Research Assistant with Heriot-Watt University, Edinburgh, U.K., where he worked on 3D sonar simultaneous localisation and mapping (SLAM) and carried out the work presented in this article. He is now with Frontier Robotics, Edinburgh, U.K., working on sonar-based SLAM. His research interests include underwater robotics, sonar-based perception, 3D reconstruction, and SLAM for underwater vehicles in low-visibility environments.
\end{IEEEbiography}

\begin{IEEEbiography}[\bioPhoto{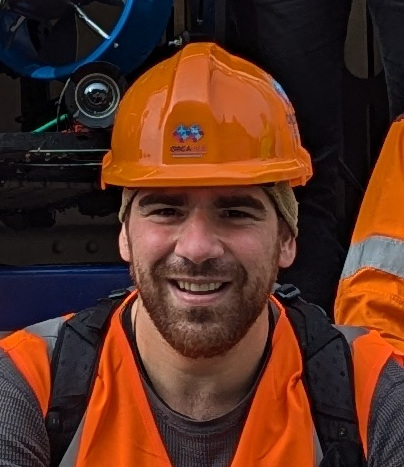}]{Ahmet F. Cinar}
received the B.Sc. degree in mathematics and the M.Sc. degree in financial mathematics and computation from the University of Leicester, U.K., and the Ph.D. degree from the University of Sheffield, U.K. He is a Senior Perception Engineer with Ocean Infinity, and previously held positions with the Universities of Oxford and Bristol, Createc, and Frontier Robotics. His work focuses on robotic perception for nuclear inspection and underwater robotics, including 3D reconstruction, stereo vision, sonar-based SLAM, and sensor fusion.
\end{IEEEbiography}

\begin{IEEEbiography}[\bioPhoto{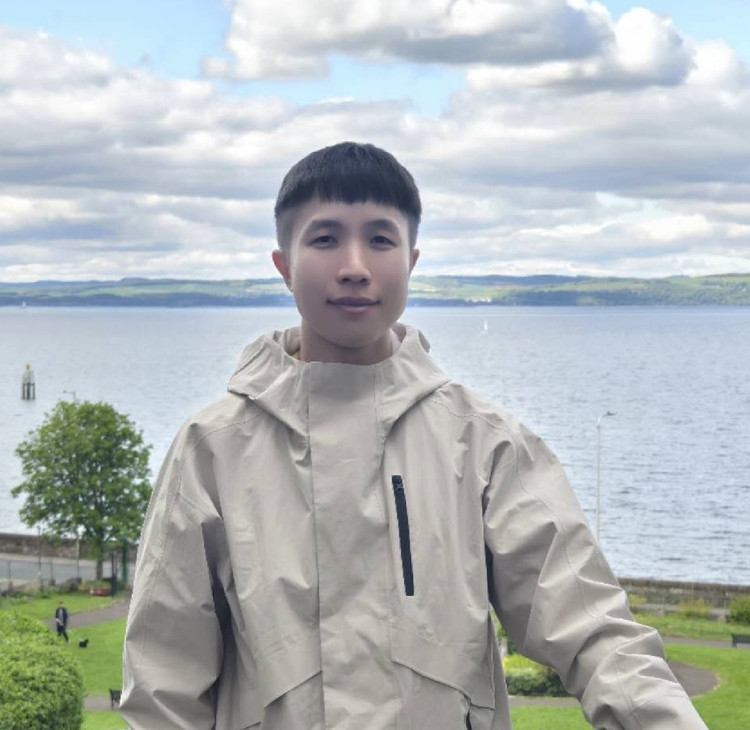}]{Shu Pan}
received the B.S. degree in electronic information science and technology from Hainan Tropical Marine Institute, Hainan, China, in 2018, and the M.S. degree in electronic information from South China Normal University, Guangdong, China, in 2023. He is currently pursuing the Ph.D. degree with Heriot-Watt University, Edinburgh, U.K. His research interests include underwater robot localisation and mapping.
\end{IEEEbiography}

\begin{IEEEbiography}[\bioPhoto{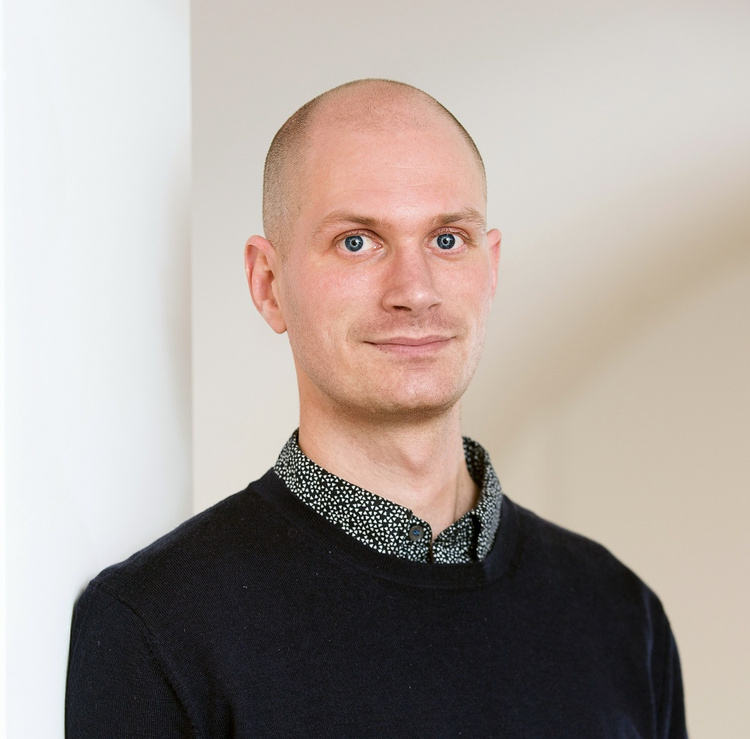}]{Jonatan Scharff Willners}
received the Ph.D. degree from Heriot-Watt University, Edinburgh, U.K., where his research focused on cooperative autonomous navigation and localisation for marine robots. He then joined the ORCA Hub project as a Postdoctoral Researcher, working on subsea SLAM and autonomous robotic systems. He subsequently joined the National Robotarium as a Senior Engineer before being awarded a Royal Academy of Engineering Enterprise Fellowship to commercialise his research. This fellowship supported the spin-out of Frontier Robotics, where he is the Founder and CEO.
\end{IEEEbiography}

\begin{IEEEbiography}[\bioPhoto{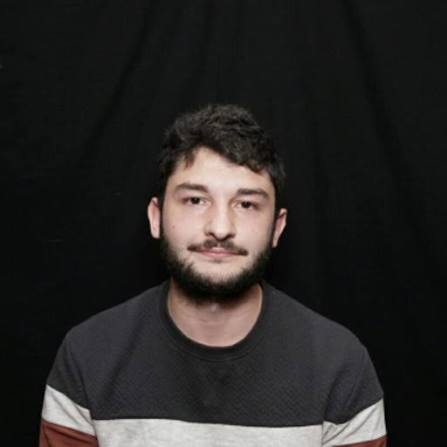}]{Michele Grimaldi}
is currently pursuing the Ph.D. degree in underwater robotics with Heriot-Watt University, Edinburgh, U.K. His research focuses on underwater perception, localisation, 3D reconstruction, and robotic manipulation, combining visual and multi-sensor SLAM, learning-based perception, and physics-based simulation. He has conducted research at GEOMAR, Germany, the University of Girona, Spain, UNAM, Mexico, and JAMSTEC, Japan. His work received the IROS 2026 Best Paper Award on Safety, Security, and Rescue Robotics and the 2026 EPS Postgraduate Research 2nd Year Prize at Heriot-Watt University.
\end{IEEEbiography}

\begin{IEEEbiography}[\bioPhoto{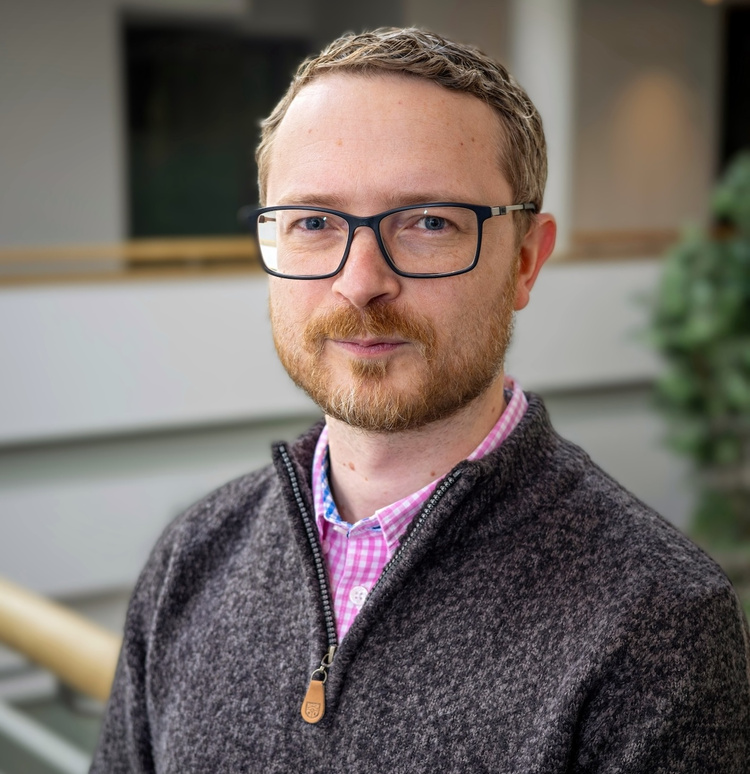}]{Ignacio Carlucho}
received the Ph.D. degree in robotics from the National University of Central Buenos Aires, Argentina, in 2019. From 2020 to 2021, he was a Postdoctoral Researcher with Louisiana State University, Baton Rouge, LA, USA, and from 2021 to 2023 with the University of Edinburgh, Edinburgh, U.K. He is currently a Lecturer in Robotics, Computer Vision and Autonomous Systems with Heriot-Watt University, Edinburgh, U.K. His research focuses on intelligent robots that can perform complex tasks in real-world environments, particularly robots that cooperate with other agents.
\end{IEEEbiography}

\begin{IEEEbiography}[\bioPhoto{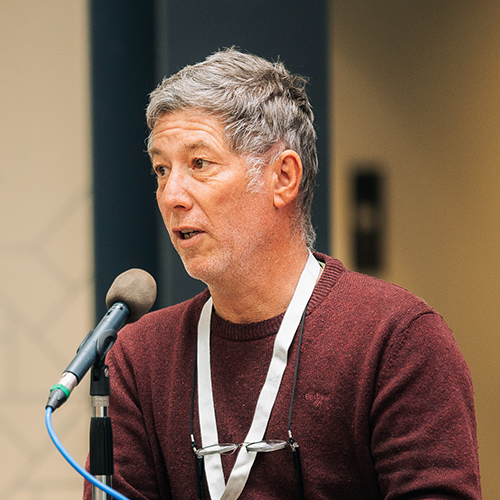}]{Yvan R. Petillot}
received the Ph.D. degree in image processing and optics from IMT Atlantique, Brest, France, in 1996. He is a Professor of Robotics and Autonomous Systems with Heriot-Watt University, Edinburgh, U.K., Co-Academic Lead of the National Robotarium, and Chair of the Robotics theme of the Scottish Research Partnership in Engineering. Over 20 years, he has made major contributions to underwater robot perception, navigation, and planning, and has created several EU robotics competitions. He was a Royal Society Industry Fellow and co-founded SeeByte, Ltd. His research interests include robot teams operating in hazardous marine environments with remote human operators.
\end{IEEEbiography}

\end{document}